\documentclass[10pt,letterpaper,twocolumn]{article}
\usepackage[textwidth=6.78in,textheight=9in,columnsep=.26in,centering]{geometry}
\usepackage{times}
\usepackage{microtype,graphicx,booktabs}
\usepackage{amsmath,amssymb,amsthm}
\usepackage[round,authoryear]{natbib}
\usepackage{titlesec}
\usepackage{balance}
\usepackage[font=small,labelfont=bf]{caption}
\usepackage[hidelinks]{hyperref}
\hypersetup{
  pdftitle={Latent Ring Inference Across Small-World Network Models},
  pdfauthor={Marios Papamichalis and Regina Ruane},
  pdfkeywords={small-world networks, latent space models, likelihood, Markov chain Monte Carlo, variational inference}
}
\titleformat{\section}{\large\bfseries}{\thesection.}{.45em}{}
\titleformat{\subsection}{\normalsize\bfseries}{\thesubsection.}{.45em}{}
\titlespacing*{\section}{0pt}{1.6ex plus .3ex}{.6ex}
\titlespacing*{\subsection}{0pt}{1.4ex plus .3ex}{.4ex}
\titlespacing*{\paragraph}{0pt}{1.1ex plus .2ex}{.45em}
\theoremstyle{definition}
\newtheorem{theorem}{Theorem}
\newtheorem{proposition}[theorem]{Proposition}

\newtheorem*{profilecorollary}{Computational corollary}

\title{\bfseries Latent Ring Inference Across Small-World Network Models}
\author{%
  \begin{tabular}[t]{c}
    Marios Papamichalis\\[-1pt]
    {\small Yale University}\\[-1pt]
    {\small\href{mailto:marios.papamichalis@yale.edu}{\texttt{marios.papamichalis@yale.edu}}}
  \end{tabular}
  \hspace{1.8em}
  \begin{tabular}[t]{c}
    Regina Ruane\\[-1pt]
    {\small Temple University}
  \end{tabular}%
}
\date{}
\begin{document}
\maketitle

\begin{abstract}
One growing small-world graph can reveal how edge probability falls with distance even when the original neighbors remain uncertain. For a smooth latent ring we give conditions under which density, decay, and the distance-independent floor are consistently estimable, yet every estimated ring recovers a vanishing fraction of original neighbor pairs in expectation. We derive observed-graph likelihoods for four mechanisms and compare what Markov chain Monte Carlo (MCMC), variational inference, and expectation--maximization on small graphs recover. A check based on the adjacency spectrum and triangle count makes the reported smooth-ring parameter estimates consistent under the same separation and growth conditions. Across 200 fresh smooth rings, MCMC estimated the distance profile with error 6.3\% of mean edge probability, versus 13.5\% for a spectral order and 26.7\% after likelihood refinement, using identical priors and posterior means. A separate finite-budget audit at 384 vertices bounded the population mean absolute error from the exact posterior mean curve by .00981 under a specified prior-predictive distribution (95\% confidence). For a preserved ring, using the two-backbone-edges-per-vertex constraint reduced inspections spent on original edges by 24\% against a classifier given feasibility and degree information at the higher tested shortcut density. On 288 shortcut-addition graphs, retaining dependence between width and shortcut rate raised nominal 95\% interval coverage from 197 to 275 graphs.
\end{abstract}
\section{Introduction}
\begin{figure*}[t]
\centering
\includegraphics[width=\textwidth]{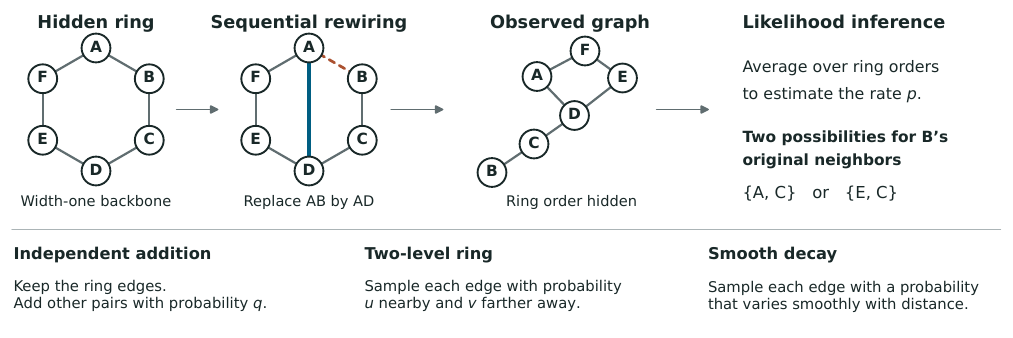}
\caption{One possible history of an observed graph. Starting from the cycle $ABCDEF$, replacing $AB$ by $AD$ gives the displayed edges. Starting from $EBCDAF$ and replacing $EB$ by $ED$ gives the same edges. Exchanging $A$ and $E$ preserves the observed graph, so the two cycles receive equal posterior weight under the uniform ring prior at any interior rewiring rate. The lower row describes the other three observation laws.}
\label{fig:ringprocess}
\end{figure*}

Suppose nearby vertices on a circle were more likely to connect, and only the final edge list survives. Can that graph reveal how fast connection probability fell with distance? Can it reveal which vertices originally sat side by side? In the smooth ring model, one growing graph permits consistent estimation of the connection rule even as every estimator recovers a vanishing fraction of immediate-neighbor pairs in expectation (Theorem~\ref{th:softrecovery}). Moving a vertex a few slots can change its immediate neighbors while barely altering its edge probabilities. We give a polynomial-time check and replacement rule for a sampled parameter estimate. Figure~\ref{fig:ringprocess} illustrates how two starting neighborhoods can produce the same edges.

Our objective is likelihood-based inference for the parameters of four models on the same latent ring. Sequential rewiring replaces edges of a starting lattice. Independent shortcut addition preserves those edges. A two-level ring assigns separate rates to near and distant pairs, and a smooth ring has density, decay, and a distance-independent floor. We derive each likelihood by averaging over the circular order and, for sequential rewiring, over requests and endpoint choices. The same edge count gives starting width under replacement and counts extra links under addition at known width.

Section~\ref{sec:identnew} establishes what each graph law identifies and when its parameters can be estimated from a single growing graph. For smooth rings the parameter result holds on compact separated ranges at fixed positive density and, under the scaling in Appendix~\ref{app:identnew}, when expected degree grows faster than $\log n$. Bounded decay and nonsaturated probabilities suffice for vanishing exact-neighbor recall. In the addition model a bounded mean degree can already suffice to estimate width and rate. Even distinct sequential request rates such as $.60$ and $.80$ can coincide in law on a four-vertex width-one ring with its order hidden.

Small sequential graphs permit exact checks of expectation--maximization (EM); at 10,001 vertices the sequential fit uses a calibrated likelihood for two summaries. For smooth rings, Markov chain Monte Carlo (MCMC) fits the connection curve at fixed density while most immediate neighbors remain unknown (Figure~\ref{fig:scaling}). We test how much accuracy is gained by integrating over rings, using the same prior and parameter estimator on 200 fresh graphs spanning five shapes. We also evaluate a decision in which order uncertainty matters directly: choosing a limited number of observed links to inspect for shortcuts.

Keeping dependence between width and rate in the addition likelihood raises nominal 95\% interval coverage from 197 to 275 of 288 graphs. In sparse graphs with 2,048 vertices the count alone can give two widths nearly equal odds; recording minimum degree distinguishes them on all 24 graphs with true width one. The information retained about the original graph therefore affects both interval calibration and subsequent decisions.

\paragraph{Related work.}
\label{sec:unified-prior}

\citet{watts1998} introduced sequential rewiring of a ring lattice. A successful replacement keeps the number of edges fixed and changes which endpoints are available at subsequent steps. \citet{newman1999} kept the lattice and gave each original bond one chance to add a random shortcut. Their construction allows loops and repeated bonds. Our addition channel uses the simple-graph convention of \citet{komjathy2016}, with an independent trial at each eligible pair. These constructions assign different probabilities to the same edge list. A fitted rate therefore depends on whether a trial acts on an original bond or on a pair eligible for a new edge.

\citet{song2014} used separate probabilities for nearby and distant ring pairs. \citet{cai2017} studied hidden-ring structural recovery with independent pair observations. Mercator estimates angular positions, degree parameters and global parameters in a geometric network model \citep{garcia2019}. BIGUE samples a joint posterior over embeddings and parameters \citep{lizotte2025}. Here the latent slots are equally spaced and the observation law varies across four mechanisms.

\section{Latent Ring Likelihood and Inference}
\label{sec:model}
Let $G$ be a simple undirected graph on $n$ labeled vertices, including any isolates. A uniformly random permutation $o$ assigns labels to equally spaced positions $0,\ldots,n-1$ on a circle. Let $d_o(i,j)$ be the shorter circular distance between their positions, in slots. Write $R_h(o)$ for all dyads at distance at most $h$. For $1\le h<n/2$ this backbone has $nh$ edges and initial degree $k=2h$. Let $M=\binom n2$ and let $E$ count observed edges. The observation model $K$ determines how the ring produces $G$. For its parameters $\theta$, the common observed likelihood is
\begin{equation}
 L_K(\theta;G)=\frac1{n!}\sum_o P_K(G\mid o,\theta).
 \label{eq:common}
\end{equation}
With model prior probabilities $\omega_K$ and parameter priors $\Pi_K$, the posterior model odds are the prior odds multiplied by the ratio of integrated likelihoods
\[
 Z_K(G)=\int L_K(\theta;G)\,d\Pi_K(\theta).
\]
A joint posterior draw consists of a mechanism, a parameter value for that mechanism and a compatible order. We integrate this joint posterior exactly for a finite set of alternatives in Section~\ref{sec:mechanismexact}. In the larger recovery experiments we condition on one specified mechanism. Inference uses only the observed graph and the specified model and priors. A sequential channel integrates out a history of visits. In a dyad channel, conditional independence gives a product over unordered vertex pairs. In either case, interest can lie in $\theta$, the original neighbors, or the choice of $K$. Those targets can have different resolutions on the same graph.

\paragraph{Sequential replacement.}
For each offset from one to $h$, visit all sources of the ring in slot order and process their original clockwise edge at that offset. Each visit independently requests a replacement with probability $p$. Draw a new endpoint uniformly from the source's current nonneighbors, excluding the source, before deleting the original edge. A saturated source keeps its edge. This specifies the sequential Watts--Strogatz law used throughout. Let $C_{o,b}(G)$ sum the products of endpoint-choice probabilities over all histories ending at $G$ with $b$ requests. Blocked requests count toward $b$. Then
\[
 P_{\rm WS}(G\mid o,p)=\sum_{b=0}^{nh} C_{o,b}(G)p^b(1-p)^{nh-b}.
\]
The observed edge count fixes $h=E/n$ and hence $k=2E/n$ under this model. A probability for one rooted, directed schedule can change under a rotation or reversal, because earlier replacements change later choices. Equation~\eqref{eq:common} integrates over all schedules, including those with the same physical ring.

\paragraph{Addition to a preserved ring.}
Keep every backbone edge. Add each of the $M-nh$ other dyads independently with probability $q$. The likelihood is zero if any mandatory edge is missing. Otherwise it is
\[
 P_{\rm add}(G\mid o,h,q)=q^{E-nh}(1-q)^{M-E}.
\]
In this simple-graph variant of shortcut addition a positive probability parameter applies to each eligible pair. Knowing $h$ and counting $E$ suffices for the rate even if the data admit many rings. If $h$ is unknown, the number of compatible orders at each candidate width enters its posterior.

\paragraph{Independent edges on a soft ring.}
Set $D=\lfloor n/2\rfloor$, $z_d=(d-1)/(D-1)$ and $w_d=\exp(-\eta z_d)$ for $D\ge2$. Let $m_d$ count pairs at distance $d$ and $\bar w=M^{-1}\sum_d m_dw_d$. Each dyad at distance $d$ is present independently with probability
\begin{equation}
 q_d=\rho\left[f+(1-f)w_d/\bar w\right].
 \label{eq:soft}
\end{equation}
Here $\rho$ is expected edge density, $\eta$ controls decay across the circle and $\rho f$ is the constant additive contribution. We restrict parameters to $0\le q_d\le1$. The probability at the largest distance can exceed $\rho f$. A second dyad kernel uses probability $u$ inside $R_h(o)$ and $v$ outside it. This two-level specification can retain substantial local clustering at bounded mean degree by holding $h\ge2$ and $u>0$ fixed and taking $v=O(1/n)$. Taking $u=1$ gives the addition law exactly. Conditional dyad products are invariant under rotations and reflections. For these channels we may average over the $(n-1)!/2$ physical rings.

\paragraph{Evaluating the dyad likelihood.}
Write $A_{ij}$ for the observed adjacency entry and $q_{ij}=q_{d_o(i,j)}$ for either distance law. Conditional independence gives the full probability of the labeled adjacency,
\[
 P_K(G\mid o,\theta)=\prod_{i<j}q_{ij}^{A_{ij}}(1-q_{ij})^{1-A_{ij}}.
\]
For interior probabilities we can evaluate its logarithm as
\[
 \sum_d m_d\log(1-q_d)+
 \sum_{\{i,j\}\in E(G)}\log\frac{q_{d_o(i,j)}}{1-q_{d_o(i,j)}} .
\]
The first term is the same at every order, since relabeling preserves the number of dyads at each distance. After computing inverse positions and the distance weights, a proposed order can be scored in one pass over the observed edges. Averaging this score's exponential over orders remains a separate computational problem. In the addition channel the mandatory edges must be checked explicitly, and the formula with interior log odds does not apply to them.

\paragraph{Which variational approximation?}
For observed data $Y$ and latent quantities $Z$, VI maximizes $\mathbb E_Q[\log P_K(Y,Z)-\log Q(Z)]$ over its chosen family. The full-graph sequential fit uses a separate rooted-schedule distribution in each of eight rate intervals. The large-graph fit uses a scalar logit-normal family or a variational histogram for the two-summary likelihood. For addition, the count-only structured fit retains the beta conditional at each radius. Full-graph particle VI searches compatible rings. Two-level VI retains the conditional parameter law on each searched ring.

For smooth rings the variational family depends on the experiment. The original grid fit weights selected orders individually and groups the rest under a uniform distribution. The particle grid refit uses a variational sequential Monte Carlo bound (Appendix~\ref{app:refits}). The continuous fit in Figure~\ref{fig:scaling} shuffles labels within blocks of a spectral order. Its parameter factor retains dependence among $\rho,\eta,f$ and is independent of the order (Appendix~\ref{app:scaling}). A further conditional-block fit lets the preferred partition depend on the parameter triple, coupling the order and parameter distributions.

\paragraph{Sampling and maximum likelihood.}
MCMC approximates the posterior over the parameters and retained latent quantities. EM maximizes the observed likelihood by alternating conditional expectations and parameter updates \citep{dempster1977}. For sequential replacement, $p_{t+1}=\mathbb E_{p_t}[B\mid G]/(nh)$, where $B$ counts all requests, including blocked ones. We check the update against enumeration on small graphs.

\section{What Can One Graph Identify?}
\label{sec:theory}

Fix the number of vertices. Write $M=\binom n2$ for the number of dyads and $E=|E(G)|$ for the observed edge count. Identifiability concerns equality of distributions over graphs. A single observed value of $E$ can occur under several such distributions.

\paragraph{Distinguishing the mechanisms in population.}
In the sequential model $E=nh$ with probability one. In the addition model, $E-nh$ is binomial with $M-nh$ trials and shortcut probability $q$. In the soft ring the edge-count generating polynomial is
\begin{equation}
 \mathbb E[z^E]=\prod_d(1-q_d+q_dz)^{m_d},
 \label{eq:ring-pgf}
\end{equation}
where $q_d$ is the edge probability at distance $d$ and $m_d$ counts dyads at that distance. This polynomial is invariant to the hidden order. If all $q_d$ are interior, every edge count from zero to $M$ has positive probability. The addition law with $1\le h$ and $nh<M$ has support $nh,\ldots,M$ when $0<q<1$. These supports distinguish the three model classes at their interior parameters, even when two classes have the same expected density.

In the soft model the roots of~\eqref{eq:ring-pgf} recover the multiset of probabilities. Strict decay assigns them to distances. At three or more distinct radii, the exponential kernel then identifies mean density $\rho$, decay $\eta$ and floor fraction $f$ for $\eta>0$ and $f<1$ (Appendix~\ref{app:theory}). This result uses the distribution of edge counts across graphs. It gives no precision guarantee for one graph. At $f=1$ all decay parameters give the same graph law. At $\eta=0$ all floor fractions give the same law. Population separation from the addition model can also be arbitrarily weak (Proposition~\ref{prop:crossclosure}).

\paragraph{How much information survives the hidden ring?}
Let $H$ include the labeled starting order and any latent rewiring events. For a smooth parameter direction, write $U$ for the score of the complete data $(H,G)$ and $S(G)$ for any observed statistic. On finite support at an interior parameter, its score is $\mathbb E[U\mid S]$, and its Fisher information is $\operatorname{Var}(\mathbb E[U\mid S])$ \citep{louis1982}. In Watts--Strogatz, $U=(B-nhp)/(p(1-p))$, where $B$ counts all requests, including blocked requests. Hiding the requests removes the expected conditional variance of this score. In the addition model at known $h$, $E-nh$ gives the shortcut count exactly. Consequently the final graph retains all $(M-nh)/(q(1-q))$ units of information about $q$ even if many starting rings remain plausible. Conditioning on $E$ removes this information entirely. Conditional on $E=e$ and an order, each subset of $e-nh$ nonring dyads has the same probability for every interior $q$.

\paragraph{The price of hiding a weak geometric signal.}
Fix $0<\rho<1$ and a nonconstant profile $a_d$ with $\sum_d m_da_d=0$. Given a uniform ring order, draw independent dyads with probabilities $\rho+t a_d$. Write $P_t$ for the resulting graph law, $P_t^o$ for the law at a known order, and $P_0$ for the homogeneous graph law. Then, for fixed $n$ as $t\to0$,
\begin{align}
 D_{\rm KL}(P_t^o\Vert P_0)&=\Theta(t^2),&
 D_{\rm KL}(P_t\Vert P_0)&=\Theta(t^4).\label{eq:weak-order}
\end{align}
The soft ring satisfies the hypothesis at fixed $\eta>0$ with $t=1-f$. A two-tier ring also satisfies it when the near and far probabilities approach a common value at fixed mean density. Averaging over orders cancels the linear change in the likelihood for every observed graph. The probability of an empty graph changes quadratically, so some information survives. With independent graphs and a new uniform order for each graph, fixed-error testing requires order $t^{-4}$ observations in the hidden-order experiment and $t^{-2}$ with known orders. The constants depend on $n$, $\rho$ and the profile. The result gives no uniform rate as network size grows.

We checked~\eqref{eq:weak-order} by enumerating every labeled graph and every physical ring on six vertices at $\rho=.25$, $\eta=2$. Reducing $1-f$ from .16 to .08 reduced known-order divergence from .02477 to .00620 nats, a factor of four. Hidden-order divergence fell from $2.754\times10^{-5}$ to $1.718\times10^{-6}$ nats, a factor of sixteen. A known-order comparison can therefore substantially overstate the evidence available for weak geometry in an anonymous network.

\subsection{Parameter Recovery Depends on the Observation Law}
\label{sec:identnew}
We call a parameter identifiable when different values give different distributions of the labeled, observed graph, after integrating the hidden order. Consistency from one graph refers to a sequence of experiments in which the number of vertices grows. In particular, a population parameter can be identifiable at every size and still admit no consistent estimator from one graph.

For graph laws $P,Q$, the smallest equal-prior testing error is $\tfrac12\sum_g\min\{P(g),Q(g)\}$. The two laws can be distinguished consistently exactly when this sum tends to zero. For a fixed finite list the same criterion applies pairwise, by a union bound over competitors of the maximum likelihood rule. One finite graph determines a candidate exactly only if all other candidates assign it zero probability.

\begin{theorem}[Sequential replacement]\label{th:wsrecovery}
For a fully observed sequential Watts--Strogatz graph, $h=E/n$. At fixed $h\ge1$, the fraction of vertices of degree $h$ converges in probability to $p^h e^{-hp}$ as $n$ grows. Thus one sparse graph consistently estimates $p$ on $[0,1]$. At fixed $n$, global identifiability depends on the design. With four vertices and $h=1$, $p=.60$ and $.80$ give exactly the same hidden-order graph law.
\end{theorem}
At four vertices the final graph is either a cycle or a triangle with a pendant edge. The graph with the pendant edge has probability $528/625$ at either rate. With equal prior probabilities, the best possible error rate is one half. Exact enumeration gives error .411 with the physical starting ring supplied and .372 with the entire rooted schedule supplied. With a fresh independent hidden ring for every graph, replicating this four-vertex design cannot separate the rates. A complete starting graph blocks every request, so its final edges carry no information about $p$. Even then, the fraction of visits that request replacement estimates $p$ if blocked requests are logged. Appendix~\ref{app:identnew} gives an exact polynomial test for any finite size and width, global certificates for the three nonsaturated enumeration designs, and the proof of sparse consistency. Our dense sequential experiments measure accuracy at specified designs; a general consistency rate for $p$ when $h$ grows proportionally to $n$ remains open.

\begin{theorem}[Independent additions and two-level rings]\label{th:indeprecovery}
Assume both local and distant pairs exist. For independent additions the graph law identifies $h,q$ at $q<1$. For a two-level ring it identifies $h,u,v$ at $u>v$.

\emph{Fixed widths.} Let $h$ belong to a fixed finite set. For independent additions with $q=c/n$ and fixed $c>0$, minimum degree recovers $h$ with probability tending to one and the shortcut count estimates $q$ with vanishing relative error. At fixed $0<q<1$, edge density estimates $q$ with RMSE $O(1/n)$ and the error of distinguishing two widths is bounded away from zero. For two-level rings with $v=c/n$, bounded $c$ and $u$ bounded away from zero, degrees consistently estimate $h,u,c$. At fixed $0<v<1$, edge density estimates $v$ with RMSE $O(1/n)$ and testing distinct fixed assortative local effects retains positive error.

\emph{Growing widths.} For a two-level ring with $nh/M\in[\gamma,1-\gamma]$ and $u-v\ge\gamma$ for fixed $\gamma>0$, one graph consistently estimates $h/n,u,v$.
\end{theorem}
In the sparse addition model, vertices that receive no shortcuts reveal the starting degree $2h$ through the minimum degree. When $0<q<1$ is fixed, shortcuts can obscure the width even as edge density estimates $q$ accurately. At $q=1$ every width gives the complete graph. Recording the starting edge count $E_0$ determines $h=E_0/n$ in each case and gives the shortcut rate estimate $(E-E_0)/(M-E_0)$ whenever eligible pairs remain.

For a sparse two-level ring the limiting degree is the sum of independent $\mathrm{Binomial}(2h,u)$ and $\mathrm{Poisson}(c)$ variables. These local and distant contributions allow recovery of both rates and the width. With a dense background and fixed width, recording the order allows the edge frequency at each distance to reveal the change from $u$ to $v$. If $u=v$, every width has the same graph law. The generator's list of pairs designated local then reveals the width. Appendix~\ref{app:identnew} also treats an unknown sign of $u-v$.

\begin{theorem}[Smooth distance decay]\label{th:softrecovery}
At positive density with at least three distances, $\eta>0$ and $f<1$, the graph law identifies $\rho,\eta,f$. Relative density error vanishes if $M\rho\to\infty$. Write $\rho_n=s_n r$ with known $0<s_n\le1$. On a compact admissible parameter set with $r$ and $\eta$ bounded away from zero and $f$ bounded away from one, a hidden-order graph consistently estimates $r,\eta,f$ if $ns_n/\log n\to\infty$. Under a uniform order, bounded $\eta$ and $\max_d q_d\le1-\delta$ for fixed $\delta>0$, every estimated cycle recovers a vanishing fraction of original neighbor pairs in expectation, even given the true parameters.
\end{theorem}
\citet{decastro2019} estimate smooth radial connection functions spectrally on compact spaces with random latent positions. \citet{giraud2023} bound maximum position error on a circle. \citet{ding2020} give recovery thresholds for hidden nearest-neighbor graphs with two edge laws. Theorem~\ref{th:softrecovery} pairs consistent estimation of an exponential connection rule on equally spaced slots with a limit on exact neighbor recall for every estimator. The likelihood proof in Appendix~\ref{app:identnew} searches up to $n!$ orders. A check on the observed graph gives a polynomial-time estimator for the same parameters.

\begin{profilecorollary}
Under the parameter separation and growth conditions of Theorem~\ref{th:softrecovery}, a sampler estimate checked against the graph's first, second, and fourth largest adjacency eigenvalues and its triangle count has vanishing relative density error and consistently estimates decay and floor fraction for any initialization and any number of steps. A polynomial sampler budget gives a polynomial-time point estimator.
\end{profilecorollary}
The eigenvalues are unchanged by relabeling. When the candidate misses the acceptance region, we estimate decay from the ratio of two eigenvalues, then recover the floor from the size of the leading distance-dependent component. The region contains the true parameters with probability at least $1-\alpha$. This certifies the large-graph point estimator. Appendix~\ref{app:spectral-guard} gives the construction and proof.

With only two distances, the graph identifies a single contrast in addition to density. At positive contrast, independent calibration of either shape parameter or a second design with three distances and shared shape separates decay from floor. At $\eta=0$ or $f=1$, every distance has the same edge probability. Distinguishing the causes of flatness requires additional information, such as a design that sets one component to a known value while preserving the other. Even with the order supplied, weak decay can leave a positive floor hard to detect (Section~\ref{sec:floor}). Appendix~\ref{app:measurements} gives worked examples for all four models.

\subsection{Can Slow Decay Imitate a Floor?}
\label{sec:floor}
For weak decay, the first-order distance contrast in~\eqref{eq:soft} depends on $(1-f)\eta$. A zero floor with slope $\eta'=(1-f)\eta$ agrees to first order at every distance. The testing error can remain near chance even when the ring is supplied. At $n=128$, $\eta=.4$, $f=.6$ and expected degree four, a floor-free slope near .160 gives an equal-prior error lower bound above 49.4\%. At 20\% density the bound exceeds 48.3\%. Both comparisons use continuous alternatives at matched density (Figure~\ref{fig:floor} and Appendix~\ref{app:affinitydetail}).

\section{Parameter Recovery and External Validation}
\label{sec:recoveryfits}
We hide the generating order by randomly relabeling the vertices, then compare parameter estimates with the values used to generate each graph. We also measure how much of the ring a fit recovers. Neighbor recall is the expected fraction of planted adjacent pairs shared with a ring drawn from the fitted distribution. A uniformly random ring has expected recall $2/(n-1)$.

\paragraph{Sequential replacement.}
The edge count determines the starting width. At seven and eight vertices, enumeration gives two benchmarks for the remaining parameter $p$: its posterior mean for MCMC and VI, and its maximum likelihood estimate for EM. On the largest graphs, up to 10,001 vertices, we instead fit $p$ from degree variance and transitivity, conditional on size and initial degree. Numerical integration gives a reference posterior for this two-summary fit. The summaries carry no vertex labels from which to reconstruct the ring (Section~\ref{sec:unifiedws}).

\paragraph{Independent additions.}
The full adjacency informs the width $h$ through the number of starting rings compatible with the observed edges. Exhaustive search gave the true width the highest posterior probability on 95 of 96 ten-vertex graphs. At 64 vertices and expected degree five, particle MCMC and VI recovered every immediate neighbor on all eight width-two graphs. On the eight width-one graphs, neither search found a compatible ring, although the planted ring exists in each. For up to 2,048 vertices we can compute the exact joint posterior for width and shortcut rate from the edge count alone. We also test what recording minimum degree adds to that count (Appendix~\ref{app:refits}).

\paragraph{Two-level rings.}
We estimate the width and the near and distant edge probabilities $u,v$ from the adjacency matrix. We checked the posterior by enumeration at eight vertices. At 48 vertices, the revised MCMC fit recovered the width on 8 of 12 sparse and 11 of 12 dense graphs. VI recovered it on 4 and 10, respectively. All 24 MCMC fits failed at least one rate convergence check, and nominal 95\% VI intervals covered $u$ on only 2 sparse and 3 dense graphs out of 12 each.

\paragraph{Smooth decay.}
MCMC and VI estimate density, decay, and floor fraction from the adjacency matrix. On a parameter grid, enumeration provides a reference at eight vertices. At 128 vertices, MCMC and VI selected all three true grid values on all 12 dense graphs with sharp decay and zero floor. At a positive floor the revised VI decay intervals covered the entire grid on all eight dense sharp-decay confirmation graphs. For continuous parameters we compare averaging over rings with fitting one spectral order, before and after refining that order by likelihood. A separate fit receives the planted order so that we can measure the cost of having to infer it.

\subsection{Estimating a Smooth Connection Rule as the Ring Grows}
\label{sec:scaling}
\begin{figure*}[t]
\centering
\includegraphics[width=.98\textwidth]{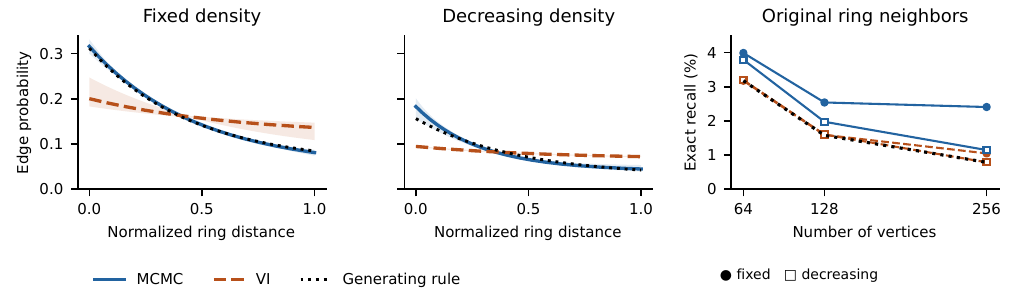}

\smallskip\scriptsize
\begin{tabular}{lrrrr}
\toprule
& \multicolumn{2}{c}{Profile RMSE (\% of density)} & \multicolumn{2}{c}{Decay RMSE}\\
At $n=256$ & MCMC & Spectral MLE & MCMC & Spectral MLE \\
Fixed density & 3.03 & 4.96 & .413 & .564\\
Decreasing density & 11.70 & 10.98 & 1.409 & .217\\
\bottomrule
\end{tabular}
\caption{Learning connection probabilities from a hidden ring. Left and middle: fitted curves at 256 vertices, averaged over 16 graphs with pointwise 10th--90th percentiles. Right: exact-neighbor recall (circles: fixed density; squares: decreasing density; dotted: uniform rings). The numerical comparison below the plots uses a continuous posterior mean for MCMC and a conditional maximum likelihood estimate on the spectral order. Table~\ref{tab:matchedmain} compares common priors and posterior means on fresh graphs.}
\label{fig:scaling}\label{fig:scalingprofile}
\end{figure*}

At $n=64,128,256$ we generated 16 independent graphs per size and density schedule with $\eta=2.2$, $f=.35$. We fixed $\rho=.16$ or decreased it as $1.28/\sqrt n$. The schedules coincide at 64; at 256 their expected degrees are 40.8 and 20.4. At fixed density, MCMC estimated the nearest and farthest probabilities as .316 and .081 at 256 vertices (truth .312 and .084), while recovering 2.4\% of original neighbors (Figure~\ref{fig:scaling}). Its profile error was 39\% below that of fitting a single spectral order by maximum likelihood (paired 95\% interval for the absolute gain 1.35--2.43 percentage points). At decreasing density the two profile errors were similar, and the spectral fit estimated decay more accurately. Original block VI gave all orders equal weight on 94/96 graphs. Fixed-density MCMC floor intervals covered 11/16 at $n=256$ at a nominal 90\%. Appendix~\ref{app:scaling} reports the complete scaling panel.

\paragraph{Is integrating over rings worth the computation?}
We generated 200 independent graphs at 256 and 384 vertices, under both density schedules and five decay--floor settings. The weakest had $(\eta,f)=(.7,.35)$ and the most clustered had $(5,.1)$. All fits used the same continuous prior, posterior-mean parameter estimate and Bernoulli likelihood. We compared averaging over orders by MCMC with fixing the unrefined spectral order, a likelihood-refined order, or the true ring supplied as a reference. Table~\ref{tab:matchedmain} reports profile errors and single-thread elapsed times.
\begin{table}[t]
\centering\small\setlength{\tabcolsep}{2.8pt}
\caption{Profile RMSE as a percentage of density on fresh graphs, weighting shapes equally. S, R and CV use the spectral order, likelihood-refined order, and a validation choice between them. The last column gives median single-thread wall seconds for MCMC/R/CV.}
\label{tab:matchedmain}
\begin{tabular}{rlrrrrc}\toprule
$n$ & Density & MCMC & S & R & CV & Seconds \\\midrule
256 & Fixed & 4.3 & 10.5 & 19.4 & 10.6 & 4.7/0.4/1.0 \\
256 & Falling & 8.7 & 17.8 & 36.0 & 17.8 & 3.5/0.4/0.9 \\
384 & Fixed & 4.2 & 7.4 & 13.4 & 7.4 & 9.6/0.5/1.3 \\
384 & Falling & 6.6 & 15.8 & 31.5 & 15.9 & 5.7/0.4/1.1 \\
\bottomrule\end{tabular}
\end{table}

Across size, density and shape cells weighted equally, profile RMSE was 6.26\% for MCMC, 13.53\% for the plain spectral order, 26.66\% for the refined order, and 2.86\% given the true ring. The reduction relative to plain spectral was 7.26 percentage points (paired 95\% bootstrap interval 6.85--7.67). MCMC beat refinement on 196/200 graphs and plain spectral on 173/200. Refinement can fit fluctuations in the same graph as a steep decay. At $n=256$ and fixed density with true $\eta=.7$, $f=.35$, its mean estimated decay was 7.93 (upper prior bound 8). Choosing between plain and refined orders by held-out dyad log loss gave pooled profile error 13.59\%.

At $n=384$, $\eta=5$, $f=.1$, plain spectral and MCMC errors were 3.37\% and 3.41\% at fixed density, and 2.92\% and 3.90\% at decreasing density. Median runtimes were 4.82 seconds for MCMC, .31 for plain spectral, .42 for refinement and 1.03 for validation selection. Nominal 90\% MCMC intervals for decay and floor each covered 186/200 graphs. At weak decay and fixed density with 256 vertices the decay interval spanned 6.97 units on the prior range $(0,8)$. Of the primary runs, 183/200 passed the parameter convergence check. Appendix~\ref{app:matched} gives all designs.

The 95\% spectral and triangle check retained all 200 estimates in a median .004 seconds per graph. Using the Fourier replacement on every graph gave 41.63\% profile error. On 128 new graphs of 1,024 and 2,048 vertices the check detected every deliberately interchanged weak and strong shape. Separately, on 256 fresh graphs of 384 vertices, four chains with 600 warm-up and 900 sampling sweeps each took a median .87 seconds. For graphs drawn from the model prior in two observed-density ranges, the one-sided 95\% upper bound on the population mean absolute error from the exact posterior mean curve was .00981 in edge probability. This fit caps the dyad-average prediction, a safeguard that changed none of the 256 fits (Appendix~\ref{app:sampler-audit}).

\subsection{Sequential Rewiring}
\label{sec:unifiedws}
On 108 nonsaturated seven- and eight-vertex graphs, MCMC and VI posterior means differed from the enumerated means by .0019 and .0026 in mean absolute error. Both had RMSE .263 for the generating rate. Best-of-three EM attained the global likelihood maximum on all 108 with RMSE .343. On 36 complete controls the likelihood was flat (Appendix~\ref{app:unifiedws}).

For 448 independent graphs up to 10,001 vertices, both methods fitted the same calibrated likelihood for degree variance and transitivity (Table~\ref{tab:unifiedws}). At 2,001 vertices and 20\% density both attained rate RMSE .0010 at $p=.47$, between calibration grid points. At 10,001 vertices, degree eight and $p=.88$, both attained .0052. Full-graph inference at 32 vertices gave disagreement between dispersed chains ($\widehat R=2.46$). Thus the large-network evidence concerns rate inference from two summaries.

\subsection{Which Inference Failures Can Be Fixed?}
\paragraph{Independent additions.}
Of 288 shortcut-rate intervals, 197 covered the truth under factorized count-only VI. Retaining the conditional beta law at each width gives the exact count posterior; structured VI and revised MCMC each covered 275/288. At $n=2{,}048$ and true width one, the count gave nearly equal odds to widths one and two. Recording one more statistic, minimum degree, ruled out width two on all 24 sparse graphs. Rate RMSE fell from .000477 to .000026 and coverage rose from 23/24 to 24/24.

\paragraph{Other likelihoods.}
At $n=2{,}001$, initial degree 400 and $p=.88$, a variational histogram for the sequential summary likelihood raised coverage from 21/32 to 32/32 and reduced rate RMSE from .0551 to .0365. The numerical posterior gave the same rounded results. At 48 vertices, two full-graph sequential fits with $p=.12$ estimated .340 and .226; neither passed the convergence checks. For the smooth ring, the particle grid refit reduced mean total variation error against the eight-vertex parameter posterior from .0554 to .0084. On eight dense positive-floor graphs its decay intervals expanded to the full grid. Appendix~\ref{app:refits} gives the matched refits and two-level results.

At fixed width $h=2$, increasing $n$ from 129 to 8,193 reduced degree-based sequential rate RMSE from .075 to .008 at $p=.15$. For two-level rings at $n=768$ and $h=\lfloor .1n\rfloor$, the spectral fit recovered normalized width with RMSE .0025 but the exact integer width on only 1/24 graphs.

\subsection{Which Links Should Be Inspected?}

Suppose an auditor of a preserved width-one ring can inspect four observed links to learn which were added. The full likelihood gives each compatible ring equal weight. Ranking a link by the fraction of these rings that exclude it maximizes expected discoveries. On 512 fresh, 16- and 20-vertex graphs, the exact rule found 3.71 additions per four inspections, versus 3.54 for a classifier supplied with every logically certain shortcut, 3.17 for the classifier alone, and 2.98 for a single compatible ring. Against the strongest comparator, this saves 36\% of inspections spent on original edges (paired 95\% interval 26--45\%; Appendix~\ref{app:shortcut-audit}).

When the cycle search exhausts its budget we pass messages enforcing two backbone edges per vertex. At 128 vertices and mean added degree 2.5, search exhausted its budget on all 96 fresh graphs. The new rule found 28.90 added links per 32 inspections, versus 27.00 for a classifier with the same feasibility certificates and 27.90 after supplying residual degree features. The gain over the latter was .99 links (paired 95\% interval .64--1.36), or 24\% fewer inspections of original edges. At 256 vertices the gain was 1.95 per 64 inspections (1.43--2.49). When the classifier also received our message scores it found 28.84 and 57.52 links, compared with our 28.90 and 57.82. Appendix~\ref{app:degree-audit} gives both tested densities and costs.

For an auditor who wants protection against every compatible ring, a linear program gives a lottery over exactly 32 inspections. On 64 additional graphs ($n=128$, mean added degree 2.5), the mean guaranteed yield was 27.00 versus 25.81 for a greedy rule that groups incident edges and 18.57 for ordinary degree-based ranking. Explicit adverse rings placed the latter ranking's mean worst-case yield below 18.66. Against the planted ring the three rules found 27.20, 26.52, and 28.73 respectively in expectation (Appendix~\ref{app:protectedyield}).

\begin{figure}[htbp]
\centering
\includegraphics[width=.98\linewidth]{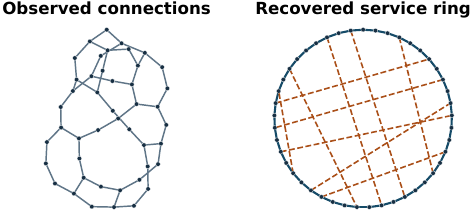}
\caption{Beijing route 10. The graph at left connects consecutive ring stations on any single route, allowing intermediate non-ring stops. Its unique spanning cycle at right recovers the 45-station service. Dashed chords are the ten other connections. Neither map coordinates nor route labels enter the reconstruction.}
\label{fig:metro-ring}
\end{figure}

\paragraph{Recovering a measured service ring.}
Across 62 metro systems \citep{chengmetro}, ten circular services in nine cities met the prespecified criteria. We hid their route labels. Each station graph had a unique cycle visiting every station once, matching the recorded service and identifying all 68 other through-service links (Figure~\ref{fig:metro-ring}). Inspections of four connections per ring found all 38 attainable off-ring links, versus 26.5 for graph features alone with random tie-breaking. Supplying the classifier with the same feasibility certificates also gave 38. Here the requirement that the service form one cycle provided the gain (Appendix~\ref{app:metro}).

\paragraph{Predicting omitted links.}
In smooth-ring simulations MCMC found 24.61 links per 100 nominations for an independent redraw on the same ring, versus 23.21 for the refined order (gain 1.41, paired 95\% interval 1.04--1.76). On 128 fresh masks of four observed networks, adding the ring posterior to a validation-selected structural predictor gained .04 recorded links per ten inspections (interval $[-.05,.13]$; Appendix~\ref{app:observed}).

Matching the observation model also mattered for the metro networks. On 320 new masks, a sampler allowing omissions from a preserved service ring retrieved 1.47 links per ten nominations, compared with .66 for a single fitted ring and .06 for smooth-ring MCMC. A model allowing several disjoint cycles retrieved 1.42 (paired difference .054, interval $[-.031,.139]$).

\paragraph{Scope of the results.}
The smooth-ring point estimator and its posterior-computation audit answer different questions. The first recovers the generating parameters asymptotically on separated ranges. The second bounds average error from the posterior mean in specified simulation designs. Graph-specific rapid mixing of the original sampler remains open. For observed networks the applicable likelihood depends on whether the original ring persists and how links can go missing.

\label{endmain}
\clearpage
\nobalance
\linespread{1}\selectfont
\section*{Impact Statement}
Interpreting a shortcut probability in a social or biological network requires evidence that its edge-formation and observation processes match the proposed model. The same final adjacency can support several mechanisms. Reporting the alternative explanations and the assumed treatment of missing vertices or edges affects how an estimated rate can be used.
\section*{AI Disclosure Statement}
OpenAI's ChatGPT and Codex assisted with the literature review, model formulation, proofs, experiment design, simulation and inference code, analysis, figures and manuscript. The graph generators, sampling and variational programs, numerical checks and evaluation tables are supplied in the replication archive. Checks include exact enumeration at small sizes, posterior comparisons on the same observations, tests of a model-closure bound and independent simulation of topology at the fitted designs.
\bibliographystyle{plainnat}
\bibliography{refs,newrefs}
\clearpage
\appendix
\onecolumn
\section{Proofs and Experimental Details}
\subsection{Proofs for the Three Observation Laws}
\label{app:theory}

\paragraph{Edge count and population parameters.}
Let $D=\lfloor n/2\rfloor$. For $d<n/2$ each vertex has two neighbors at distance $d$, so $m_d=n$. For even $n$ the antipodal radius has $m_D=n/2$. In either case $\sum_dm_d=M$. Conditional on a labeled order, the edge-count probability-generating function of independent Bernoulli dyads is the product in~\eqref{eq:ring-pgf}. The product has the same value at every order, so averaging over orders changes nothing. A finite root $z_d=-(1-q_d)/q_d$ gives $q_d=1/(1-z_d)$. Positive interior probabilities yield exactly $M$ roots counting multiplicity. Distinct decaying probabilities can be sorted in decreasing order, beginning at distance one. The normalized kernel gives $\rho=\sum_dm_dq_d/M$. Write $x=\exp(-\eta/(D-1))$ and $\bar w=M^{-1}\sum_dm_dx^{d-1}$. Then $q_d=\rho[f+(1-f)x^{d-1}/\bar w]$. For $D\ge3$, $x=(q_2-q_3)/(q_1-q_2)$, followed by $\eta=-(D-1)\log x$ and $f=1-(q_1-q_2)\bar w/\{\rho(1-x)\}$. This proves injectivity in the stated interior. It recovers parameters of the graph law. Vertex labels in that law remain exchangeable.

The support minimum identifies $h$ in the addition law at $0<q<1$ when $nh<M$. Its mean identifies $q$ at that $h$. In the sequential law any single complete observation gives $h=E/n$. Edge counts carry no information about its request probability $p$. At $p=0$ and $q=0$, sequential rewiring and addition at the same $h$ both return a uniform relabeling of the starting graph. More generally, if $\Lambda$ denotes that labeled-graph law, the sequential and addition laws contain mixtures with respective $\Lambda$ weights at least $(1-p)^{nh}$ and $(1-q)^{M-nh}$. With equal prior probabilities any test between them must incur error at least $\frac12\min\{(1-p)^{nh},(1-q)^{M-nh}\}$. This follows by summing the smaller of the two graph probabilities at each possible observation. Conditioning the addition law on $E=nh$ gives $\Lambda$ for every $q<1$.

\paragraph{Complete and observed scores.}
For a smooth family of masses $P_\theta(g,H)$ with common finite support, differentiate $P_\theta(S=s)=\sum_{g,H:S(g)=s}P_\theta(g,H)$. Division by $P_\theta(S=s)>0$ yields the conditional expectation of the joint score. Its mean is zero, so the information lost upon observing $S$ is $\mathbb E\operatorname{Var}(U\mid S)$ in a scalar direction. The same calculation gives the corresponding conditional covariance matrix for vector parameters. If a direction of interest has score $U_1$ and nuisance directions have vector score $U_2$, its observed efficient information is
\[
  \inf_b\ \mathbb E\!\left[
    \big(\mathbb E[U_1\mid S]-b^\top\mathbb E[U_2\mid S]\big)^2\right].
\]
This projection includes possible linear dependence of the observed nuisance scores. In the addition law, the complete shortcut score is $[E-nh-(M-nh)q]/[q(1-q)]$, which is observable when $h$ is fixed. In the sequential law all dependence on $p$ in a complete history is through $p^B(1-p)^{nh-B}$. At a complete starting graph, all requests are blocked, and the final graph contains zero information about $p$.

\paragraph{Hiding the order at a homogeneous graph.}
Let $A_e^o=a_{d_o(e)}$ for labeled dyad $e$ and order $o$. At the homogeneous law define $Z_e=(G_e-\rho)/[\rho(1-\rho)]$. The conditional likelihood ratio is exactly $R_o=\prod_e(1+t A_e^o Z_e)$. For every fixed $e$, uniform order gives $\mathbb E_o A_e^o=M^{-1}\sum_d m_da_d=0$. Thus $R=\mathbb E_o R_o=1+O(t^2)$ at every graph. For fixed $n$ the graph set is finite and $P_0$ is positive throughout. The bound $D_{\rm KL}(P_t\Vert P_0)\le\chi^2(P_t,P_0)=\mathbb E_0[(R-1)^2]$ gives the quartic upper bound. An exact finite expression for this second moment is
\[
 1+\chi^2(P_t,P_0)=
 \mathbb E_{o,o'}\prod_e\left(1+\frac{t^2A_e^o A_e^{o'}}{\rho(1-\rho)}\right),
\]
where $o,o'$ are independent uniform orders. To see the lower bound, take the empty-graph event. Its probability at any order is
\[
 (1-\rho)^M\left(1-
 \frac{t^2}{2(1-\rho)^2}\sum_d m_da_d^2 + O(t^3)\right).
\]
The linear term vanishes by centering. The quadratic coefficient is strictly negative. Total variation is at least the absolute change in this probability, and Pinsker's inequality yields the matching quartic lower bound. With known order, adding the Bernoulli divergences over dyads gives $t^2\sum_d m_da_d^2/[2\rho(1-\rho)]+O(t^3)$.

For $r$ independent graphs the divergence to the homogeneous law multiplies by $r$. Under equal prior probabilities, a forced-choice error bounded by any fixed $\alpha<1/2$ requires total variation at least $1-2\alpha$. Pinsker's inequality gives the stated necessary sample orders. For the hidden-order upper bound, count empty graphs across independent draws and classify by the midpoint between the two known event probabilities. Their gap is of order $t^2$, hence $O(t^{-4})$ draws suffice by the bounded variance of a Bernoulli indicator. With known orders use any dyad at a distance for which $a_d\ne0$ and a midpoint threshold for its empirical frequency. The probability gap is of order $t$. These constructions establish orders for the two simple hypotheses at fixed $n$ and known $\rho,a$. They depend on independent latent orders when the orders are hidden.

\paragraph{A sparse regime without persistent clustering.}
For bounded $\eta$ and $\rho=O(1/n)$ the normalized soft probabilities are uniformly $O(1/n)$. Independence conditional on the order then bounds the expected number of triangles by $\binom n3\max_d q_d^3=O(1)$. In particular the expected fraction of vertices belonging to any triangle tends to zero by the bound $3\,\mathbb E[\#\text{triangles}]/n$. A model with these scalings has no guarantee of strong local clustering. A kernel concentrated on a bounded number of lattice radii defines a different large-$n$ regime.

\paragraph{An ambiguous pair of initial rings under sequential replacement.}
Even an exact algorithm can assign positive posterior probability to conflicting original neighborhoods. For $n\ge5$, $k=2$ and $0<p<1$, consider the circular orders $C=(1,2,3,4,\ldots,n)$ and $C'=(1,3,2,4,\ldots,n)$. In the clockwise orientation of $C$, let the only request replace $1\to2$ by $1\to3$. In the reverse orientation of $C'$, let the only request replace $4\to2$ by $4\to3$. Both new endpoints are eligible, and the final undirected edge list is identical. Given either physical ring, the required orientation has probability $1/2$ and the specified one-request history has probability $p(1-p)^{n-1}/(n-3)$ in that orientation, independently of root. With equal prior probabilities for these two rings, the error of choosing the original ring is therefore at least $p(1-p)^{n-1}/[4(n-3)]$, from this single shared graph alone. This is a counterexample to certain recovery on every observation. The bound is small and makes no claim about typical neighbor recall at $k=4$.

\subsection{Parameter Identification and One-Graph Recovery}
\label{app:identnew}
\paragraph{Finite sequential identification.}
Let $m=nh>0$ and $k=2h$. The edge count gives $k=2E/n$ exactly. If $k=n-1$, every request is blocked and $p$ has a constant likelihood. For $k<n-1$, put $B$ equal to the number of requests and let $A_{g,b}=\Pr(G=g\mid B=b)$, with the schedule and endpoints integrated out. These rational coefficients are independent of $p$. Set $a_b(p)=\binom mb p^b(1-p)^{m-b}$, with the usual endpoint convention. The full graph law is $Aa(p)$. A necessary and sufficient finite algebraic condition for identifiability on any specified interval $I\subseteq[0,1]$ is that the polynomial
\[
 H(x,y)=\sum_g\left(\sum_{b=0}^m A_{g,b}\frac{a_b(x)-a_b(y)}{x-y}\right)^2
\]
have no zero with $x<y$ in $I$. Polynomial division cancels the diagonal factor exactly. Graph isomorphism classes suffice in the rows of $A$ by exchangeability. A real polynomial feasibility calculation on a rational interval decides this condition in principle. When the rule is used only at a particular $p$, set $x=p$ or $y=p$ and test for a distinct partner. The identity follows by setting each squared difference to zero. The test can be prohibitively large.

The nonsaturation condition alone is insufficient. At $(n,k)=(4,2)$ the only possible unlabeled graphs are a four-cycle and a triangle with a pendant vertex. For the latter event the conditional probabilities given $B=0,1,2,3,4$ are respectively $0,1,1,5/8,1$, obtained by enumerating the four visits. Its unconditional probability is
\[
 4p-6p^2+\tfrac52p^3+\tfrac12p^4.
\]
At both $p=3/5$ and $p=4/5$ this equals $528/625$. Uniform relabeling gives equal probabilities to graphs in the same isomorphism class, so the two rates agree on every labeled adjacency and on any number of independent graphs with independently hidden orders. With the original ring recorded, the probability of observing the unchanged starting cycle is $16/625$ versus $1/625$, respectively. The archive verifies the probabilities by enumerating histories and all 24 relabelings using rational arithmetic.

A cheaper sufficient condition is an observable statistic $T$ for which the conditional means $t_b=\mathbb E[T\mid B=b]$ are nondecreasing, with at least one strict increase. The derivative of its mean is $m\,\mathbb E[t_{R+1}-t_R]$, $R\sim\mathrm{Binomial}(m-1,p)$, by differentiation of the Bernstein basis. This is positive on $(0,1)$, proving injectivity on $[0,1]$. For each of the nonsaturated exact designs $(n,k)=(8,2),(7,4),(8,6)$ we constructed an invariant integer-valued statistic from degrees and triangles that meets this condition. At $(8,2)$ one may take $T=N_1+N_3-3\Delta$, where $N_j$ counts degree-$j$ vertices and $\Delta$ counts triangles. All consecutive conditional increments were strictly positive by integer arithmetic; the minimum exceeded $.000143$ for this example. The other two certificates use separate linear combinations with tabled integer coefficients. The archive supplies the weighted sums for every request count and the exact enumeration that verifies them. This establishes finite population identifiability of $p$ at all three tested designs, including their rate endpoints, despite appreciable one-graph error.

For every nonsaturated admissible design, an explicit interval admits a simpler proof. Set $S=\sum_v(d_v-k)^2$ and $s_b=\mathbb E[S\mid B=b]$. A first replacement is always legal, so $s_0=0$ and $s_1=2$. Each actual replacement changes two degrees by $+1,-1$; the triangle inequality gives $s_b\le2b^2$. Therefore the derivative of $\mathbb E_p S$ is at least $2m[(1-p)^{m-1}-\mathbb E R^2]$. For $(m-1)p\le1/4$, the two terms in brackets are respectively at least $3/4$ and at most $5/16$, so the derivative is at least $7m/8$. The model restricted to this interval identifies $p$ globally. On the full interval it is locally identifiable wherever this degree-at-most-$(m-1)$ derivative is nonzero, including a one-sided neighborhood of zero. It has at most $m-1$ distinct zeros because its value at zero is $2m$. A zero is inconclusive; a local result alone does not exclude collisions between distant rates. If a zero-width initial ring is allowed, its empty graph is independent of $p$.

\paragraph{Preserved backbone with independent shortcuts.}
Put $M=\binom n2$ and $D_h=M-nh$, with $1\le h<n/2$.
If $D_h>0$ and $q<1$, the support minimum of the edge count identifies $nh$, including at $q=0$. Given $h$, $\mathbb E E=nh+D_hq$ identifies $q$. The complete graph law is the entire exception: $q=1$ produces it at every width, and $D_h=0$ produces it at every rate. Thus, if saturated widths are excluded, that law identifies $q=1$ and leaves all permitted widths possible.

\begin{proposition}[Width under independent additions]\label{prop:add-ident}
For a known nonsaturated width, the estimator $(E-nh)/D_h$ is unbiased with variance $q(1-q)/D_h$. Suppose the hidden width belongs to a fixed finite set. Along a sparse sequence with $q\to0$ and $n(1-q)^{n-1-2h}\to\infty$, the observed minimum degree equals $2h$ with probability tending to one. In particular, if $q=c/n$ for fixed $c>0$, one graph consistently recovers the width and estimates $q$ with relative error $O_P(n^{-1/2})$. At fixed $q\in(0,1)$, $E/M$ estimates $q$ with root mean squared error $O(n^{-1})$. For two distinct fixed widths at the same fixed $q$, the optimal equal-prior decision error based on the entire graph stays bounded away from zero as $n$ grows.
\end{proposition}

\emph{Proof.} The shortcut count is binomial. For the sparse assertion, let $X$ count vertices incident to no added edge and $s=(1-q)^{n-1-2h}$. Then $\mathbb E X=ns$. For two vertices the corresponding indicators are independent at backbone edges and have joint mean $s^2/(1-q)$ otherwise. Hence $\operatorname{Var}(X)/(ns)^2\le (ns)^{-1}+q/(1-q)$. If $X>0$ the minimum degree gives $2h$. Substituting its integer half into the known-width estimator therefore preserves its probability rate. At fixed $q$, the bias of $E/M$ is $(1-q)nh/M$ and its variance is $D_h q(1-q)/M^2$.

For the dense lower bound, take the independent-edge law $P_0=G(n,q)$ as a reference. Given the planted backbone $R$, the full-graph likelihood ratio is $q^{-nh}\mathbf1\{R\subseteq G\}$. The unknown-order ratio $L_h$ averages this expression over $R$. It is increasing in the observed edge set, has $P_0$-mean one, and has second moment $\mathbb E[q^{-J}]$ where $J$ is the number of edges shared by two independently relabeled backbones. Fix one backbone and partition its edges into $C\le 4h-1$ matchings by greedy edge coloring. For one matching let $J_i$ count edges whose images lie in the other backbone. For $r$ disjoint edges, exposing the endpoints one pair at a time gives
\[
 \mathbb E\binom{J_i}{r}
 \le \binom{\lfloor n/2\rfloor}{r}
 \prod_{j=0}^{r-1}\frac{2h}{n-2j-1}\le\frac{(2h)^r}{r!}.
\]
Consequently $\mathbb E[t^{J_i}]\le\exp(2h(t-1))$ for $t\ge1$. H\"older's inequality over the matchings gives $\mathbb E_0 L_h^2\le H_h=\exp(2h(q^{-(4h-1)}-1))$, independent of $n$. Paley--Zygmund gives $P_0(L_h\ge1/2)\ge1/(4H_h)$. Increasing events are positively associated under independent Bernoulli edges. Thus for two widths $h,h'$ the error $\frac12\mathbb E_0\min(L_h,L_{h'})$ is at least $1/(64H_hH_{h'})$. This constant proves a limit on consistent recovery and can be numerically small. \hfill$\square$

\paragraph{Two-level neighborhood probabilities and radius.}
Write $M=\binom n2$ and $K_h=nh$ for $1\le h<n/2$. Suppose both $K_h$ and $M-K_h$ are positive. If $u>v$, the graph law identifies the ordered triple $(h,u,v)$, including boundary values $u=1$ or $v=0$. If $u=v=r$, every width gives the same homogeneous Bernoulli graph of rate $r$. If both orderings of the probabilities are allowed and $u\ne v$, the only possible distinct equivalent triple is $(h',v,u)$ with $n$ odd, $h+h'=(n-1)/2$ and $\min(h,h')=1$, provided both widths are admissible. When $K_h=M$ or $K_h=0$, the probability assigned to the empty class drops out and the observed law is homogeneous. Homogeneous parameters across these cases are observationally equivalent whenever their observable rates agree.

To prove this claim, the generating polynomial of the edge count factors as
$(1-u+uz)^{K_h}(1-v+vz)^{M-K_h}$. The finite roots give the positive probabilities with multiplicities, including probability one via a root at zero. The degree deficit relative to $M$ gives the multiplicity of probability zero. For $u>v$ the multiplicity of the larger probability equals $nh$. Without this ordering a swap requires $nh'=M-nh$, hence odd $n$. Moreover the graph law recovers the orbit of the pairs carrying either chosen probability: for every set $S$ of labeled pairs, the expectation of $\prod_{e\in S}[(A_e-v)/(u-v)]$ equals the probability all pairs of $S$ belong to the randomly relabeled $u$-class, by conditional independence. Inclusion--exclusion determines its complete law. Thus swapping values requires the width-$h$ ring power to be isomorphic to the complement of the width-$h'$ power. This condition is also sufficient.

Let $s=\min(h,h')$ and $t=(n-1)/2-s$. When $s=1$, the complement of the width-$t$ power uses just the steps $\pm(n-1)/2$, which generate a Hamiltonian cycle since this step is coprime to $n$. For $s\ge2$, $n\ge4s+1$ and the width-$s$ power has $n\binom{s}{2}$ triangles: each triangle has a unique first vertex from which the other two occur within the next $s$ clockwise slots. In the complement of the width-$t$ power each of a triangle's three cyclic gaps must be at least $a=t+1$. If $3a>n$ there are no triangles. Otherwise there are at most $(n/3)\binom{n-3a+2}{2}$, by counting triples of nonnegative excess gaps and dividing by three possible starting vertices. Since $n-3a\le s-2$, this is strictly less than $n\binom{s}{2}$. The two graphs cannot be isomorphic.

\paragraph{One dense graph with a macroscopic neighborhood.}
Consider an increasing sequence with $K_h/M\in[\gamma,1-\gamma]$, $u-v\ge\gamma$ for a fixed $\gamma>0$. There is an estimator based on a single graph that consistently estimates $h/n,u,v$ even when the order is hidden. To see this, fit by least squares over orders, widths and probabilities $u'\ge v'$ on a mesh of width $1/M$ in $[0,1]$. Write $P$ for the true array of upper-triangle edge probabilities and $\widehat P$ for the fitted array. There are at most $L=n! n(M+1)^2$ candidates. Conditional on the order, Hoeffding's inequality and a union bound give
\[
 \sup_Q M^{-1}|\langle A-P,Q\rangle|
 \le \sqrt{\log(2L/\delta)/(2M)}
\]
with probability $1-\delta$. Comparing the fitted squared loss with that of the true order and width at the nearest grid values gives $M^{-1}\|\widehat P-P\|^2\le M^{-2}+4\sqrt{\log(2L/\delta)/(2M)}$. This tends to zero, for example at $\delta=n^{-1}$. Matching entries by dyad couples the empirical distributions of the fitted and true probabilities with vanishing mean squared discrepancy. The two true support points are separated and each carries mass at least $\gamma$, so each must have a fitted point within $o_p(1)$ and the fitted masses converge to the corresponding true masses. Ordering the probabilities gives consistency of $u,v$ and of $K_h/M=2h/(n-1)$. The conclusion gives relative precision for width; exact recovery of the integer $h$ or every vertex position requires additional arguments. The exhaustive estimator provides a statistical existence result.

\paragraph{A sparse Watts--Strogatz graph identifies its request rate asymptotically.}
Fix $h\ge1$, let $n\to\infty$, and let $T_n$ be the fraction of vertices of degree $h$. Then
\[
 T_n\ \xrightarrow{P}\ g_h(p)=p^h e^{-hp},\qquad 0\le p\le1.
\]
Taking $h=E/n$ and inverting $g_h$ on its range (clipping an empirical value to the range first) gives a consistent estimator from one graph with its order hidden. This uses the minimum-degree mass of the classical limiting degree distribution \citep{barrat2000}. Its derivative goes to zero at $p=1$, and the degree-$h$ event can also be rare at small $p$ or large $h$.

Here is a coupling for the precise exclusion convention of Section~\ref{sec:model}. Give every slot an independent request coin and an independent uniform first-choice label. In an auxiliary directed multigraph each requested slot takes that label, even if it is forbidden in the simple graph. Count a loop twice in its undirected degree. In the actual graph reject forbidden endpoints before deleting the original edge, and keep it when the source is saturated. Both outputs are sums of the final per-slot edges: an original edge awaiting its own visit is present throughout and cannot be chosen by an earlier request. A slot differs only if the first candidate is forbidden on that request. The sum of the pre-visit source degrees over all $nh$ visits is at most $2h(nh)+h(nh)$ pathwise: each successful update raises the degree of just one new endpoint, which has at most $h$ later visits. Hence the expected number of differing slots is at most $p h(1+3h)$, uniformly in $n$. Changing a slot's endpoint affects at most two vertex degree indicators. In the auxiliary graph every vertex has $h$ source incidences. To have no target incidences, its $h$ originally incoming slots must request and avoid it, and every other slot must avoid redirecting to it. Its degree-$h$ probability is $[p(1-1/n)]^h(1-p/n)^{nh-h}$. The auxiliary fraction concentrates about this probability by bounded differences, since changing one of the $nh$ independent slot outcomes changes the fraction by at most $2/n$. The coupling proves the claimed limit. The map $g_h$ is strictly increasing on $[0,1]$ including its endpoints.

\paragraph{All three two-level parameters in the sparse fixed-width regime.}
Suppose $h$ lies in a fixed finite set of positive integers, $u\in[u_0,1]$ with $u_0>0$, and $v=c/n$ for bounded $c\ge0$. There is a consistent estimator of $(h,u,c)$ from one anonymous graph. In particular it recovers the integer $h$ exactly with probability tending to one. Given any ring, the marginal degree of each vertex is a sum of independent binomials with sizes $2h$ and $n-1-2h$ and probabilities $u$ and $c/n$. Its limiting probability-generating function is
\[
 H(z)=(1-u+uz)^{2h}\exp\{c(z-1)\}.
\]
The real zero and its multiplicity identify $u$ and $h$, including $u=1$. The mean then identifies $c$. Equality on any interval identifies the entire function by analytic continuation. For $0\le z\le1$, the empirical mean of $z^{d_i}$ has variance $O(1/n)$ uniformly: at fixed ring, two degrees share just one Bernoulli edge, and the covariance of the two bounded functions is at most that edge's variance. Summing these over all dyads costs $O(n)$ in this regime. All conditional means are order invariant. Integrating the mean squared error over $z\in[0,1]$ gives convergence of the empirical function in squared integral to $H$. Continuity, compactness and injectivity give consistency of the minimum integrated-distance fit. This result uses a nonvanishing probability on the fixed local band; it does not apply when near and far probabilities both scale as $1/n$.

\paragraph{Fixed-width effects in a dense two-level graph.}
Fix $0<v<1$ and bound $h$ independently of $n$. Then $E/M$ estimates $v$ with root mean squared error $O(1/n)$: the $nh$ local pairs contribute $O(n)$ bias to the edge total, whose variance is $O(n^2)$. In contrast, any two distinct fixed assortative specifications $(h,u)$ and $(h',u')$ at the same $v$, $u,u'\ge v$, have optimal equal-prior decision error bounded away from zero uniformly in $n$ (the constant depends on both specifications). To see this let $P_0=G(n,v)$ and let $L$ be the likelihood relative to $P_0$, averaged over physical rings. Each local dyad contributes the increasing weight $(u/v)^{A_e}[(1-u)/(1-v)]^{1-A_e}$, interpreted by its two Bernoulli likelihood values at endpoints. Thus $L$ is increasing. Its second moment under $P_0$ equals $\mathbb E[s^J]$ for $s=1+(u-v)^2/[v(1-v)]$, where $J$ is the overlap of two independently permuted backbone edge sets. The matching argument in Proposition~\ref{prop:add-ident} bounds this moment uniformly for every finite $s$. Paley--Zygmund bounds $P_0(L\ge1/2)$ below by a positive constant for each specification, and positive association of the two increasing events bounds their intersection below. Integrating half the smaller likelihood on that intersection proves the assertion. For two disassortative alternatives, both likelihoods are decreasing and the same positive-association argument applies. The bound precludes consistent recovery on both alternatives of any coordinate on which they differ. The proposition for a macroscopic neighborhood width uses a different scaling.

\paragraph{Smooth-ring identification, including the boundary.}
Assume finite $\eta\ge0$, $0\le f\le1$, and admissible probabilities in~\eqref{eq:soft}. Two parameters give the same graph law if and only if their ordered probability profiles $(q_1,\ldots,q_D)$ agree. Indeed, the degree of the edge-count polynomial in~\eqref{eq:ring-pgf} counts positive dyad probabilities, its zero root counts unit probabilities, and every other root $z$ gives $q=1/(1-z)$ with its multiplicity. Sorting this multiset and using the known $m_d$ gives the monotone profile. The converse follows by conditioning on the same ring. Density $\rho$ is always identified. At $\rho>0$, $D\ge3$ and strict decay ($\eta>0$, $f<1$), the ratio $(q_2-q_3)/(q_1-q_2)$ identifies $\exp[-\eta/(D-1)]$ and $q_1-q_2$ identifies $f$, even if $q_1=1$ or $f=0$. A constant positive profile arises exactly when $f=1$ or $\eta=0$; all such pairs with the same $\rho$ give the same law. At $\rho=0$ every shape gives the empty graph, and $\rho=1$ requires the constant unit profile. With just two radii, $\rho$ and the contrast $q_1-q_2$ exhaust the information. Writing $x=e^{-\eta}$ gives $(q_1-q_2)/\rho=(1-f)(1-x)/\bar w$. At positive contrast decreasing $x$ and increasing $f$ preserves this value; hence no strictly decreasing two-radius profile determines both shape parameters in the unrestricted model. For one radius the normalized single-distance extension gives only $q_1=\rho$.

\paragraph{A sufficient one-graph condition with the order hidden.}
Write $\rho_n=s_n r$ with known scale $0<s_n\le1$ and unknown $r$ in a compact interval bounded away from zero. Restrict $(r,\eta,f)$ to a compact admissible set with $\eta$ bounded above and separated from zero and $f$ bounded away from one. If $ns_n/\log n\to\infty$, one graph admits a consistent estimator of $(r,\eta,f)$. This includes dense graphs and sparse sequences above the stated degree scale. The result concerns existence; direct order search can be factorial.

For a proof take a polynomial-size $n^{-3}$-net of the parameter set and minimize $\sum_{i<j}(A_{ij}-Q_{ij})^2$ over that net and possible hidden orders. With true probability matrix $P$, an alternative $Q$ has expected excess loss $S=\sum_{i<j}(Q_{ij}-P_{ij})^2$. Pairing the sorted entries minimizes $S$ by rearrangement, and a common ring attains this pairing. For parameters at distance at least $\epsilon$ from the truth, $S\ge c_\epsilon M s_n^2$ at large $n$. Indeed the normalized profiles $q_d/s_n$ converge uniformly to the corresponding continuous functions of $z_d$ by uniform Riemann sums. Distinct limiting profiles have different integrals $r$ or different exponential shapes (the ratio of successive differences at three equally spaced arguments determines their exponent). Compactness gives a positive minimum integrated squared separation. Conditional on the true order, the centered excess loss is $2\sum_{i<j}(P_{ij}-Q_{ij})(A_{ij}-P_{ij})$, with variance $O(s_nS)$ and independent summands bounded by $O(s_n)$. Bernstein's inequality bounds the probability of excess loss below $S/2$ by $\exp(-c_\epsilon M s_n)$. The nearest net element at the true order has excess loss $O(Ms_n n^{-3})=o(Ms_n^2)$ deterministically by uniform Lipschitz continuity. A union bound over polynomially many candidates and at most $n!$ orders finishes the proof. This degree condition is sufficient; its failure gives no converse.

\paragraph{What can remain unresolved in one sparse or dense graph?}
The density estimate $E/M$ has variance at most $\rho_n(1-\rho_n)/M$ by conditional independence, Jensen's inequality, and the same conditional mean for every ring. Relative error therefore vanishes whenever $M\rho_n\to\infty$, including bounded positive expected degree. At $n=128$ the relative root mean squared error is at most 6.16\% at expected degree four, and at most 2.22\% at density .20. There is no analogous uniform conclusion for separating a floor from slow decay. Compare fixed $f\in(0,1)$ at slope $\eta_n\to0$ with zero floor at slope $(1-f)\eta_n$ and the same $\rho_n\le1-\delta$. The normalized profiles agree to first order uniformly in distance and $n$, hence $\max_d|q_d-q'_d|=O(\rho_n\eta_n^2)$. The Bernoulli divergence bound $(q-q')^2/[q'(1-q')]$ gives total divergence at most $C M\rho_n\eta_n^4$, even with the true ring supplied. When this tends to zero, optimal equal-prior decision error tends to one half by Pinsker's inequality. This gives a shrinking-slope ambiguity at both density scalings. Section~\ref{sec:floor} gives a finite-sample certificate at the actual parameters of the simulation.

\paragraph{Recovering an immediate neighbor on a smooth ring.}
Suppose $\eta$ is uniformly bounded and $\max_d q_d\le1-\delta$ for a fixed $\delta>0$. Under a uniform order, any estimated cycle has expected planted immediate-neighbor recall tending to zero as $n$ grows, even with the true parameters supplied. This applies at fixed nonsaturated density as well as at bounded mean degree. The target is exact adjacency in the original circular order. Coarse localization can be easier.

To prove this claim, root the circle at any fixed labeled vertex. Reveal the order everywhere except for a cyclic shift of the $L$ consecutive labels immediately clockwise from this root. Conditional on what was revealed, the $L$ shifts are equiprobable, and each gives the root a different clockwise neighbor. Relative to any such shift, another shift moves at most $L$ vertices by at most $L$ slots each. At most $nL$ dyads change probability, each by $O(\rho_n L/n)$ since the normalized profile has bounded derivative. The probabilities are at least $c\rho_n$ by bounded decay. Summing Bernoulli divergences thus bounds all pairwise KL divergences by $C\rho_n L^3/n$ (the zero-density case is immediate). If an estimator names two neighbors, replacing each observation law by the law of shift zero changes its success probability by at most $\sqrt{C\rho_n L^3/(2n)}$. Under this common law the average probability that its two names include the true clockwise neighbor is at most $2/L$. Taking $L=\lfloor n^{1/4}\rfloor$ makes both bounds vanish. Applying the same argument counterclockwise and averaging over roots proves the recall claim.
A finite-$n$ bound replaces the square-root term by $L^{-1}\sum_s\sqrt{1-A_{0s}^2}$, where $A_{0s}$ is the product of the Bernoulli affinities over all dyads for shifts zero and $s$. This is an upper bound on the probability that the estimated pair of neighbors includes the true clockwise neighbor. Reflection gives the identical bound for the counterclockwise neighbor; their mean is the expected fraction of both immediate neighbors recovered at the root. Averaging over roots is exactly the expected fraction of cycle edges recovered, since each undirected edge is counted twice. At $n=128$, $\eta=.4$, $f=.6$, this bound on expected recall is .1800 at expected degree four ($L=19$) and .2736 at density .20 ($L=12$), rounding upward. The numbers use the full graph and even allow both the true parameters and the oracle's additional order information.

\paragraph{An estimation lower bound for the floor.}
For two simple laws $P_0,P_1$ with floor fractions $f_0,f_1$ differing by $\Delta$, let $e_*$ denote optimal equal-prior decision error. At each graph $g$, the average of the two squared losses at any reported $\hat f(g)$ is at least $\Delta^2/4$. Integrating against the smaller of $P_0(g),P_1(g)$, whose total mass is $2e_*$, gives
\[
  \max_{j=0,1}\mathbb E_j[(\hat f-f_j)^2]\ \ge\ \Delta^2 e_*/2.
\]
At the two 128-vertex designs of Section~\ref{sec:floor}, $\Delta=.6$ and the certified testing errors exceed .494 and .483. Therefore every estimator's worst-case RMSE over each pair exceeds .298 in the sparse design and .294 in the dense design, even if the order and both candidate settings are given. These lower bounds describe the actual floor fraction in the model, with the alternative slopes specified in that comparison.

\subsection{Polynomial-time recovery with a spectral check on the sampler}
\label{app:spectral-guard}
The posterior mean in the continuous experiments can be checked against three statistics of the observed adjacency. This check also gives a consistent rule for replacing a poor estimate without searching over circular orders. Write $\lambda_j(B)$ for the $j$th largest algebraic eigenvalue of a symmetric matrix and $F(B)=(\lambda_1(B),\lambda_2(B),\lambda_4(B))$. For a candidate $\theta=(\rho,\eta,f)$ let $P_\theta$ be the expected adjacency in slot order, with zero diagonal and row entries from~\eqref{eq:soft}. Its spectrum is independent of the hidden labeling. A discrete Fourier transform of one row gives $F(P_\theta)$.

\paragraph{A simultaneous finite-sample confidence region.}
For $n\ge4$, fix $0<\alpha<1$, $M=\binom n2$, $\hat\rho=E/M$, $u=\sqrt{\log(2/\alpha)/(2M)}$ and $t=\log(4n/\alpha)$. Set
\[
 U=\min\{1,(\sqrt{\hat\rho+u^2}+u)^2\},\qquad
 b=\sqrt{2(n-1)Ut}+2t/3.
\]
The region $\mathcal C=\{\theta:\|F(A)-F(P_\theta)\|_\infty\le b\}$ over admissible parameters contains the true parameter with probability at least $1-\alpha$. Indeed, condition on any order. The Bernoulli lower-tail inequality gives $\hat\rho\ge\rho-2u\sqrt\rho$ with failure probability at most $\alpha/2$, so $U\ge\rho$ on that event. Each independent centered dyad contributes a symmetric matrix of norm at most one. The variance matrix is diagonal and its largest entry is at most the common expected degree $(n-1)\rho$. Applying the two-sided matrix Bernstein inequality \citep{tropp2012guard} gives
$\|A-P\|_{\rm op}\le\sqrt{2(n-1)\rho t}+2t/3$ except on an event of probability at most $2n e^{-t}=\alpha/2$, where $P$ is the relabeling of $P_{\theta}$ at the true parameter. A union bound and Weyl's inequality prove the claim. It holds simultaneously for comparisons with all candidates, including a candidate chosen using $A$. In particular, with probability at least $1-\alpha$, every retained candidate has population spectral discrepancy at most $2b$ from the truth by the triangle inequality. If this radius is too wide to separate two shapes, acceptance supplies correspondingly little finite-sample information about their difference.

\paragraph{A check and a replacement estimate.}
Fix a finite upper bound $H$ on decay. Retain the proposed parameter estimate if it is admissible, has $0\le\eta\le H$ and belongs to $\mathcal C$. Otherwise estimate density by $\hat\rho$. Define
\[
 a_1(x)=\frac{x^2\coth(x/2)}{x^2+\pi^2},\quad
 h(x)=\max\!\left\{\tanh(x/2)\frac{x^2+\pi^2}{x^2+4\pi^2},
                           \frac{x^2+\pi^2}{x^2+9\pi^2}\right\}.
\]
Extend both continuously to zero. Clip $\lambda_4(A)/\lambda_2(A)$ to $[h(0),h(H)]$ and invert $h$ on that interval for $\hat\eta$. Estimate $f$ by $1-\lambda_2(A)/(n\hat\rho a_1(\hat\eta))$, clipping to the interval in $[0,1]$ for which the profile at $\hat\rho,\hat\eta$ is admissible. Set the replacement shape to $(0,1)$ if $\hat\rho=0$, $\lambda_2(A)\le0$ or $\hat\eta=0$.

\paragraph{Consistency.}
Under the compact separation and sparsity assumptions of Theorem~\ref{th:softrecovery}, take $H$ at least as large as the maximum true decay. For any proposed estimate, including a posterior mean from any starting state and any number of sampler steps, the retained or replacement estimate satisfies $\hat\rho_{\rm out}/\rho\to1$, $\hat\eta_{\rm out}-\eta\to0$ and $\hat f_{\rm out}-f\to0$ in probability. Its maximum shell-probability error divided by $\rho$ also tends to zero. This statement concerns the point estimate after the spectral check. The finite-sample coverage statement concerns $\mathcal C$.

To prove consistency, normalize $P_\theta$ by $n\rho$. The limiting Fourier coefficients of its radial component, for integer $k\ge1$, are
\[
 a_k(\eta)=\frac{\int_0^1e^{-\eta z}\cos(\pi kz)\,dz}
                 {\int_0^1e^{-\eta z}\,dz}
  =\frac{\eta^2}{\eta^2+\pi^2 k^2}
       \frac{1-(-1)^k e^{-\eta}}{1-e^{-\eta}} .
\]
For bounded $\eta$ these coefficients are uniformly $O((1+k^2)^{-1})$. Sampling the even, periodic, normalized exponential generates the alias sums $\sum_{j\in\mathbb Z}a_{|k+jn|}$, with the convention $a_0=1$. For $1\le k\le n/2$ the alias terms with $j\ne0$ sum to $O(n^{-2})$. Scaling slot distances by $(d-1)/(\lfloor n/2\rfloor-1)$ instead of $2d/n$, removing the diagonal and using the finite normalization each change a normalized Fourier coefficient by $O(n^{-1})$, uniformly on the bounded shape range. The uniform component has vanishing nonconstant coefficients. The constant eigenvalue is exactly $(n-1)\rho$ before normalization. The leading nonconstant coefficient is $(1-f)a_1$, occurring at frequencies $1$ and $n-1$. Coefficients decrease within each parity, so the next largest is $(1-f)\max(a_2,a_3)$. Both $a_2/a_1$ and $a_3/a_1$ increase strictly with $\eta>0$. Their maximum is $h(\eta)$. Thus the second and fourth eigenvalues have limits $(1-f)a_1(\eta)$ and $(1-f)a_1(\eta)h(\eta)$ after normalization, even when the second and third harmonics cross.

Since $n\rho/\log n\to\infty$, the observed density has vanishing relative error and $b/(n\rho)\to0$ in probability. Matrix Bernstein also yields $\|A-P\|_{\rm op}/(n\rho)\to0$ in probability. For instance, take $t=3\log n$ in the tail bound. Separation bounds the true second normalized eigenvalue away from zero. The inverse ratio and amplitude therefore consistently recover decay and floor, respectively. Clipping to admissible probabilities preserves the limit by continuity at the separated true shape. For a retained candidate, the first eigenvalue gives vanishing relative density error. The second and fourth normalized eigenvalues approach the true ones by the triangle inequality. Compactness, strict monotonicity of $h$, and the nonzero amplitude force the candidate shape to approach the same $\eta,f$. These two arguments cover any sequence of accept/reject outcomes. Continuity of the normalized distance profile on the compact range gives the uniform profile conclusion. The check computes four extreme adjacency eigenvalues, a row transform and at most one scalar inversion. Dense eigendecomposition costs $O(n^3)$ operations. A fixed or polynomial sampler budget therefore suffices for the resulting point estimator.

\paragraph{Adding a triangle-count check.}
A second check uses $T$, the number of triangles. For each candidate let $P=P_\theta$, $Q_{ij}=P_{ij}^2$, and write $P^2,Q^2$ for ordinary matrix products. Conditional on the order,
\begin{align*}
 \mu_T&=\operatorname{tr}(P^3)/6,\\
 V_T&=\operatorname{tr}(P^3-Q^3)/6\\
 &\quad+\sum_{i<j}P_{ij}(1-P_{ij})
       \bigl[((P^2)_{ij})^2-(Q^2)_{ij}\bigr].
\end{align*}
The first variance term sums the individual triangle variances. Distinct triangle indicators can covary only when they share an edge $ij$. Summing twice their covariances gives the second term. Since both matrices are circulant in slot order, row transforms give these moments in $O(n\log n)$ time. Direct enumeration checks the formulas on every labeled graph at four and five vertices for three parameter settings per size. Use error budget $\alpha/2$ for the eigenvalue check and accept a candidate only if $|T-\mu_T|\le\sqrt{2V_T/\alpha}$ as well. Chebyshev's inequality and a union bound give joint coverage at least $1-\alpha$. Further rejections send a candidate to the same consistent replacement, so the point-estimation guarantee continues to hold.

\paragraph{Performance and finite-sample power.}
On the 200 matched graphs the combined 95\% check retained all 200 MCMC fits and included all 200 generating settings. Median additional elapsed time was .004 seconds. Pooled profile RMSE was 6.26\% of density for the checked posterior means versus 41.63\% for direct inversion alone, giving the checked fit smaller error on 198/200 graphs. At these sizes the fourth empirical eigenvalue can contain substantial noise.

We also tested whether the check detects a deliberately poor estimate. On an initial 128 fresh graphs at 1,024 and 2,048 vertices, we interchanged the weak $(\eta,f)=(.7,.35)$ and clustered $(5,.1)$ shapes and supplied the observed density. The spectral check rejected all 64 fixed-density swaps and none of the 64 falling-density swaps. We then added the triangle check above and froze the joint rule before generating 128 independent graphs at the same settings, 16 per cell. It rejected all 128 swapped proposals and accepted all 128 generating settings. Across these eight cells the replacement reduced relative profile RMSE from 99.94\% to 26.10\%. At 2,048 vertices the corrected errors were 1.34\% and 11.30\% for clustered fixed- and falling-density graphs, and 15.64\% and 42.12\% for weak shapes. These swaps test detection of a specified error. They do not measure the frequency of that error in routine MCMC.

\subsection{Finite-budget accuracy of the smooth-ring sampler}
\label{app:sampler-audit}
The question here is how close a fit from a specified number of sweeps comes to the exact posterior mean. The target curve is $m_d(G)=\mathbb E[q_d(\theta)\mid G]$. We measure distance between curves by $\|v\|_m=M^{-1}\sum_d m_d^{\rm pairs}|v_d|$, where $m_d^{\rm pairs}$ is the number of dyads in shell $d$. Errors are in absolute edge probability. We use $m(G)$ below for the vector or scalar posterior mean being estimated.

\paragraph{A stationary reference.}
Prior-predictive simulation is a standard way to check Bayesian computation \citep{geweke2004joint,talts2018sbc}. Draw the parameters and order jointly from the study prior and then draw $G$ from its likelihood. We may retain a graph according to its observed density. Conditional on $G$, the generating state has exactly the posterior law, including the hidden order, since selection uses only $G$. Initialize a separate reference chain there. Every elementary Metropolis update preserves the posterior, so averaging any number of its iterates gives a conditionally unbiased estimate $R$ of $m(G)$. No independence between iterates or convergence diagnostic is required. The fitted chain uses independent random numbers and receives only $G$. The generating state is withheld from every practical fit.

\begin{proposition}[A finite-sample certificate for posterior mean error]
Let $F$ be any randomized estimate computed from $G$ independently of the reference chain given $G$. Suppose $\mathbb E[R\mid G]=m(G)$ and $X=\|F-R\|\le B$ almost surely. Generate $N$ independent audits with the same distribution of graphs and algorithm randomness. For any fixed $0<\lambda\le1$ and $0<\alpha<1$, with probability at least $1-\alpha$ over the audit,
\[
 \mathbb E\|F-m(G)\|\ \le\ U
 =\frac B\lambda\left[1-
 \left\{\alpha\prod_{i=1}^{N}(1-\lambda X_i/B)\right\}^{1/N}\right].
\]
The expectation on the left is for an independent graph and run from the specified population. Each such audit can be scored with a finite reference chain.
\end{proposition}
\begin{proof}
Conditional Jensen's inequality gives $\|F-m(G)\|\le\mathbb E[\|F-R\|\mid F,G]$. Write $\mu=\mathbb E X$. By independence the product of $(1-\lambda X_i/B)/(1-\lambda\mu/B)$ is nonnegative with expectation one, whenever its denominator is positive. Markov's inequality and rearrangement give the claim. If the denominator is zero, every $X_i=B$ almost surely and the displayed bound is $B$.
\end{proof}

\paragraph{Graph distribution and budgets.}
Each independent graph first receives one of two observed-density windows, $[.055,.095]$ and $[.14,.18]$, with equal probability. We simulate graphs under the original uniform admissible continuous parameter prior and uniform order until one falls in that window. Both the four-chain blind sampler and its spectral initialization are those of Appendix~\ref{app:scaling}. Its reported curve plugs the three marginal posterior mean estimates into the connection rule and truncates predictions to $[0,1]$ if necessary. The reference averages the individual parameter-specific curves. At 256 vertices we evaluated 144 independent graphs with the matched budget of 3,600 burn-in and 9,000 sampling sweeps per chain. The reference took 1,800 sweeps from the generating state. We set $B=1$, $\lambda=1/2$, and $\alpha=.05$ for the curve. For the three scalar parameters we used $\alpha=.05/3$ each and divided decay by its support width eight before applying the bound.

\paragraph{A graph-specific check for the density estimate.}
For density alone, a separate bound requires no reference runs. Let $d(G)=E/M$ and $m_\rho(G)=\mathbb E[\rho\mid G]$. Conditional on a generating state the empirical density averages $M$ independent Bernoulli observations whose success probabilities average to $\rho$. Hoeffding's exponential-moment bound gives $\mathbb E\exp\{s(\rho-d(G))\}\le\exp\{s^2/(8M)\}$ for every real $s$. Conditional Jensen gives the same bound after replacing $\rho$ by $m_\rho(G)$. Thus, under the original prior-predictive distribution, with probability at least $1-\alpha$ every reported density estimate $u$ simultaneously satisfies
\[
 |u-m_\rho(G)|\le |u-d(G)|+\sqrt{\log(2/\alpha)/(2M)}.
\]
The first term is observable even for a short run. Under selection on $S$, replace $\alpha$ inside the logarithm by $\alpha P(S)$, using a lower bound for $P(S)$ if necessary. This check is specific to the density. A corresponding direct count is unavailable for the decay or floor.

\paragraph{A shorter-budget confirmation at 384 vertices.}
We froze this second design separately and used a fresh seed. Across 256 independent graphs the blind sampler used 600 warm-up and 900 sampling sweeps per chain. To obtain a smaller known range, for observed-density upper endpoint $H$ we rescale a reported curve by $\min\{1,(H+.02)/\bar q\}$, where $\bar q$ is its dyad average. Use the same rule on each reference curve before averaging the 1,800 sweeps. The discrepancy for these curves is bounded by $B=2(.18+.02)=.40$. We used $\lambda=1$ and $\alpha=.05$.

The target is still the exact, unrestricted posterior mean curve. To account for rescaling in the reference, let $S$ denote the selected window $[L,H]$. Conditional on a generating state the empirical edge density is an average of $M$ independent, bounded random variables with mean $\rho$. Its lower-tail probability at $\rho-.02$ is at most $\exp[-2M(.02)^2]$. At this size the shell-weighted mean of $\exp(-8z_d)$ exceeds $.1$. The prior rectangle $\rho\in[L+.01,H-.01]$, $f>.8$, $0<\eta<8$ is therefore admissible and has at least $.004$ prior mass. Two-sided concentration in this rectangle gives $P(S)\ge .004\{1-2\exp[-2M(.01)^2]\}$. The population mean absolute mass removed from any reference curve is at most
\[
 P(\rho>H+.02\mid S)
 \le \frac{\exp[-2M(.02)^2]}
 {.004\{1-2\exp[-2M(.01)^2]\}}.
\]
This is below $10^{-22}$ for $n=384$. Stationarity gives the same expectation at every reference sweep. Add it to the certificate by the triangle inequality. These guarantees concern the population mean absolute profile error over the stated graphs. They do not bound conditional total variation for an arbitrary large observed graph, or imply recovery of every individual decay and floor.

\paragraph{Results.}
At 256 vertices, 73 of 144 draws fell in the higher-density band. The mean observed discrepancy for the curve was $.00523$, and its one-sided 95\% upper bound against the exact mean curve was $.04631$. For density, decay, and floor, the simultaneous 95\% upper bounds on population mean absolute posterior-computation error were $.0562$, $.769$, and $.0883$, respectively, in their original units. The corresponding observed reference discrepancies were $.000069$, $.324$, and $.0327$. At 384 vertices, 125 of 256 draws fell in the higher band. The mean observed curve discrepancy was $.00516$. The one-sided 95\% upper bound on the population mean absolute error from the exact posterior mean curve was $.00981$, including the rescaling correction. Clipping and rescaling changed no practical fit on these graphs. Median single-thread fitting times were 4.01 and .87 seconds, respectively. Independent stationary reference runs added .15 and .27 seconds at the medians. The two bounds use different budgets and bounding ranges, so their difference does not measure a size effect.

\paragraph{Exact joint draws as a small-graph reference.}
A second construction gives a graph-conditional guarantee on the full joint posterior. Write $a=q_1$, $w_d=e^{-\eta z_d}$, $b=M^{-1}\sum_d m_d^{\rm pairs}w_d$, $H=1-\lambda(1-b)$ and
\[
 q_d=a[1-\lambda(1-w_d)],\qquad \rho=aH,\qquad f=(1-\lambda)/H.
\]
For $0<a,\lambda<1$, $0<\eta<8$ this parameterizes the original admissible prior, with Jacobian $J=b/H$. Partition this box into cells $C$ of volume $V_C$. Because $q_d$ increases with $a$ and decreases with $\eta$ and $\lambda$, its cellwise extrema $q_d^-,q_d^+$ are obtained at corners. The same holds for $J$ (it increases in $\lambda$ and $b$). For vertex degrees $k_i$ set $c_0=0$ and $c_j=\lfloor\sum_i\min\{k_i,2j,n-1\}/2\rfloor$. For any ring, the count of observed edges in the first $j$ shells is at most $c_j$. Put $h_d=c_d-c_{d-1}$, $m_d=m_d^{\rm pairs}$, and $t=E/M$. An upper bound for the joint density (relative to uniform orders and Lebesgue measure in the box), and a lower bound for its average over uniform orders, are respectively
\begin{align*}
 U_C&=J^+\prod_d(q_d^+)^{h_d}(1-q_d^-)^{m_d-h_d},\\
 D_C&=J^-\prod_d(q_d^-)^{t m_d}(1-q_d^+)^{(1-t)m_d}.
\end{align*}
For the upper bound write the product as a common factor times the product of edge weights $q_d^+/(1-q_d^-)$. Their logarithms decrease with distance, so summation by parts maximizes the upper bound by filling the first shells to their cumulative caps. For the lower bound average the log likelihood over a uniform order, which assigns each edge to shell $d$ with probability $m_d/M$, and apply Jensen's inequality. Endpoint powers use $0^0=1$.

Choose $C$ with probability proportional to $V_C U_C$, choose parameters uniformly in $C$ and a uniform order, then accept with probability $J L(G\mid\theta,\pi)/U_C$. Every accepted state has the exact joint posterior law in ideal arithmetic. Independent proposals have acceptance probability at least $p_*=\sum_C V_CD_C/\sum_C V_CU_C$. If a budget of $T$ proposals is exhausted and the method returns an ordinary-chain fallback, the resulting total-variation error is at most $(1-p_*)^T$. Further posterior-invariant sweeps preserve this bound. This statement concerns the guarded sampler. The original runs used ordinary Metropolis updates.

On six fresh eight-vertex graphs spanning two generating shapes, 750,000 proposals per graph produced 230--51,086 independent draws. Enumeration of the 2,520 physical rings and continuous quadrature put all 18 parameter means within 1.61 estimated Monte Carlo standard errors. The degree-based envelope becomes uninformative quickly: a separate panel produced no acceptances in 30,000 attempts on each of six 16-vertex graphs. The replication files report bounds, timings, larger-size stress tests and the implementation.

\begin{figure}[t]
\centering
\includegraphics[width=.52\linewidth]{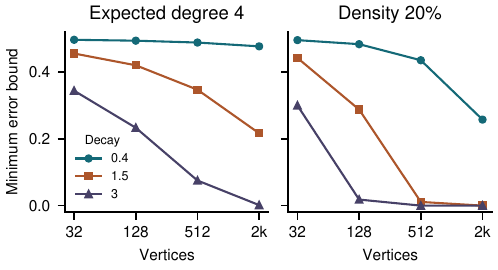}
\caption{Lower bound on the error of distinguishing a 60\% floor fraction from zero floor with a slower fitted decay. Both candidates have the same density. Even with the original order supplied, error approaches chance at weak decay.}
\label{fig:floor}
\end{figure}
\paragraph{Known-order testing bound for a positive floor.}
\phantomsection\label{app:affinitydetail}
Writing $\bar z$ for the dyad average of $z_d$, the expansion in Section~\ref{sec:floor} is $q_d/\rho=1-(1-f)\eta(z_d-\bar z)+O(\eta^2)$.
For any specified alternative let $q_d'$ denote its edge probabilities. At a known order the affinity, the sum of square roots of products of the two graph masses, factors as
\[
 A=\prod_d\left(\sqrt{q_dq_d'}+\sqrt{(1-q_d)(1-q_d')}\right)^{m_d}.
\]
With equal prior odds any forced-choice decision has error at least $(1-\sqrt{1-A^2})/2$. This follows from Cauchy--Schwarz applied to the square roots of the two mass functions. Hiding the order cannot improve the optimal decision. We chose the floor-free decay maximizing this explicit affinity numerically at the same density. Evaluating the bound at any one candidate suffices.

\paragraph{Cost of the archived verifications.}
\phantomsection\label{app:costextra}
Relative to triangles alone, the 38 extra verifications cost .181 additional CPU-seconds across the panel. If each abstention costs $a$, the 38 extra decisions save $38a$ before accounting for that computation. Prospective operator costs remain unmeasured.

\subsection{Which Additional Observations Separate the Alternatives?}
\label{app:measurements}
The recovery results assume that we observe the final graph on all vertices, including isolates. Several values can give the observed graph positive probability. An exact equivalence requires equal likelihoods for \emph{every} graph. Report those values together \citep{gustafson2010}. For weak separation, plot the likelihood across candidate values, averaging over orders by~\eqref{eq:common} and profiling over other unknown parameters \citep{raue2009}. Simulated annealing can aid the search over orders. An exact equivalence persists under any optimizer and any number of independent replicates of the same hidden-order design. The measurements below separate candidates at the level of their distributions. A single observed outcome can still support both.

\paragraph{Request counts in sequential replacement.}
At $(n,h)=(4,1)$, $p=.60$ and $.80$ give the same probability to every final graph. If the starting ring is recorded, the probability of finishing with that same ring is $16/625$ at $.60$ and $1/625$ at $.80$. An unchanged ring thus favors $.60$ by 16 to one. In every design with $nh>0$, the total request count $B$ has distribution $\mathrm{Binomial}(nh,p)$, so $B/(nh)$ estimates $p$ with variance $p(1-p)/(nh)$. Even at a complete starting ring, where every request is blocked, the request log measures $p$. At zero width, if allowed, a new design must supply request opportunities. Appendix~\ref{app:identnew} gives the exact equivalence test for any finite sequential design. A general one-graph consistency result for $p$ at proportional width remains open.

\paragraph{The starting edge count under independent additions.}
A count $E_0$ of original edges gives $h=E_0/n$ exactly. Conditional on it, $E-E_0\sim\mathrm{Binomial}(M-E_0,q)$, so the final count alone estimates $q$ whenever $E_0<M$. For example, consider a ten-vertex graph with 25 edges that contains a width-two ring. Both widths one and two are compatible. A starting count of 10 gives a fitted rate of $15/35$, whereas a starting count of 20 gives $5/25$. If only the cyclic order is available, choose the largest candidate width whose mandatory pairs are all present. Under true fixed $h$ and fixed $q<1$, all mandatory shells are present and overestimating $h$ requires every pair in the next shell to have received a shortcut. Its probability is at most $q^{m_{h+1}}$ when a larger width is allowed, and hence vanishes. Thus order information resolves the dense fixed-width ambiguity in Theorem~\ref{th:indeprecovery}. The complete-graph \emph{law} arises precisely from $q=1$ at any width or from $E_0=M$ at any $q$. A single complete graph also has positive probability at $0<q<1$. The baseline count resolves its width. A saturated design requires new eligible pairs with the same $q$ to learn the rate.

\paragraph{Distance information for two-level probabilities.}
With both bands present and $u>v$, the graph law identifies $(h,u,v)$. For fixed $h$ and dense background $v$, one hidden-order graph may still leave distinct $(h,u)$ unresolved. Given the cyclic order, the edge fraction at each fixed distance averages $n$ independent trials for large $n$. For finitely many candidate widths and fixed separated $u,v$, these fractions locate the change from $u$ to $v$ consistently. When $u=v$, even a known order has no such change. The generator's local eligibility list reveals $h$ through its size $nh$. If a band is empty, the probability assigned to it requires trials in that band in another design.

If the sign of $u-v$ is unrestricted and both bands are present, the only distinct exact swap has the form $(h,u,v)$ and $(h',v,u)$ with odd $n$, $h+h'=(n-1)/2$ and $\min(h,h')=1$. At $n=5$, for example, the five sides and five diagonals of a pentagon each form a cycle. Thus $(1,.8,.2)$ and $(1,.2,.8)$ yield the same hidden-order graph law. Independently certifying a pair as immediate neighbors gives its edge probability $.8$ under the first candidate and $.2$ under the second. Observing an edge on that pair then favors the first by four to one. An externally established restriction $u>v$ also resolves the labeling when scientifically warranted.

\paragraph{Distance and calibration data for smooth decay.}
Let $D=\lfloor n/2\rfloor$. With $D\ge3$, $\rho>0$, $\eta>0$ and $f<1$, the ordered probabilities identify both shape parameters because $(q_2-q_3)/(q_1-q_2)=e^{-\eta/(D-1)}$. At $D=2$, only $\rho$ and $q_1-q_2$ are identified. For example, on five vertices with $\rho=.30$, both $(\eta,f)=(\log 2,0)$ and $(\log 5,1/2)$ give $(q_1,q_2)=(.40,.20)$. Even a recorded order and repeated observations at those two distances give identical laws. A second design with at least three distances and shared shape parameters identifies the two candidates, as does independent calibration of either shape parameter at positive contrast. With one distance, every shape gives $q_1=\rho$.

At positive density and $D\ge2$, all pairs with $\eta=0$ or $f=1$ give the same constant profile at a given $\rho$. At $\rho=0$ every shape gives the empty graph. A density of $\rho=1$ requires a constant unit profile. A controlled design can distinguish the causes of flatness. At an interior density and with at least three distances, set $f=0$ while preserving the original $\eta$ to measure decay. To measure the original $f$, impose a known positive decay while preserving that floor fraction. Each intervention requires an admissible profile and the stated parameter sharing. A known order alone preserves every exact profile equivalence. Near a flat profile, the two distinct slopes in Section~\ref{sec:floor} can remain hard to distinguish even with the order supplied. Conversely, consistently estimating the shape can coexist with poor neighbor recovery. Under the bounded-decay and nonsaturation conditions of Theorem~\ref{th:softrecovery}, expected exact neighbor recall vanishes. Observing the physical order supplies those neighbor labels directly.

\paragraph{When the mechanism itself is unknown.}
Independent addition at $(h,q)$ and the two-level ring at $(h,u,v)=(h,1,q)$ assign exactly the same probability to each dyad conditional on the same ring. Sequential replacement at $p=0$, addition at $q=0$, and the two-level ring at $(u,v)=(1,0)$ all return the starting backbone at the same $h$. A homogeneous two-level ring and a constant smooth profile at the same density give the same Bernoulli graph. With only two distances, every smooth profile $(q_1,q_2)$ is also the two-level law $(1,q_1,q_2)$. In these overlaps, an implementation record can identify which rule was used. A changed design is informative only if the two rules give different predictions there, as strict smooth decay and a two-level rule do at three distances. Proposition~\ref{prop:crossclosure} shows that a steep but finite smooth decay can approximate width-one addition arbitrarily closely. Independent replicates can separate two fixed, distinct laws, however close they are. At an exact overlap the likelihood ratio remains one.

A separate ambiguity concerns the ring's orientation. For all three independent-edge models, a rotation or reflection preserves every dyad probability. To orient a known physical ring, record the vertex in slot zero and its clockwise neighbor. For sequential replacement this also fixes the update schedule (Theorem~\ref{th:wsrecovery} and the calculation following it).

\subsection{Can One Mechanism Imitate Another?}
\label{sec:mechanismexact}

\begin{proposition}[A soft ring can approximate shortcut addition]
\label{prop:crossclosure}
Let $n\ge4$, $D=\lfloor n/2\rfloor$ and $0<q<1$. Give the addition model two mandatory neighbors per vertex and shortcut probability $q$. Put $\alpha=2/(n-1)$, $\rho=\alpha+(1-\alpha)q$ and $f=q/\rho$ in the soft ring. The total variation distance between their hidden-order graph laws satisfies
\[
 \mathrm{TV}(P_{\rm add},P_{\rm soft})
 \le \min\{1,2n(1-q)e^{-\eta/(D-1)}\}.
\]
\end{proposition}

Both models have the same expected density. In the soft ring, increasing decay moves edge probability from longer distances to the two closest neighbors. Coupling their orders and dyad draws proves the bound (Appendix~\ref{app:cross}). The complete graph observation consequently permits arbitrarily poor discrimination in both sparse and dense sequences if decay can grow with size. On seven vertices at $q=.5$, increasing $\eta$ from 2 to 8 raised exact equal-prior decision error from .395 to .490. At $\eta=16$ the error was .4998.

\paragraph{What does edge count contribute?}
We compared three pairs at seven vertices, all with 14 expected edges. The sequential ring had initial degree four and $p=.35$. Addition used two mandatory neighbors and $q=.5$. The soft ring used $\rho=2/3$, $f=.55$ and $\eta=1.6$. We computed optimal equal-prior error from all $2^{21}$ labeled graphs with the order hidden. We then conditioned each mechanism on exactly 14 edges and repeated the calculation under equal model odds. For sequential rewiring versus addition, whole-graph error was .105 in the original experiment and .462 in the fixed-count experiment. The respective errors were .097 and .461 for sequential versus soft, and .426 and .442 for addition versus soft. In the first pair, edge count alone attained the original whole-graph optimum. These are pairwise errors with the parameter values supplied to the classifier.

We also hid the parameter values from the classifier. Give the three mechanisms equal prior probabilities. Within each one choose its scalar setting with equal probability: $p=.35$ or $.85$, $q=.35$ or $.65$, or $\eta=.4$ or $1.6$ at $\rho=2/3,f=.55$. Each mechanism again produces 14 edges on average. Summing the exact joint posterior over its two settings gives the model probability. Across draws from these priors, the optimal decision identified the mechanism on 70.8\% of graphs. When each mechanism's prior predictive law was conditioned on 14 edges before assigning equal model odds, accuracy fell to 39.2\%, against 33.3\% for a uniform guess. Only 0.85\% of graphs in this matched-count experiment gave any mechanism posterior probability of at least .8. These values depend on the six specified alternatives and their prior probabilities.

\begin{figure}[ht]
\centering
\includegraphics[width=.47\textwidth]{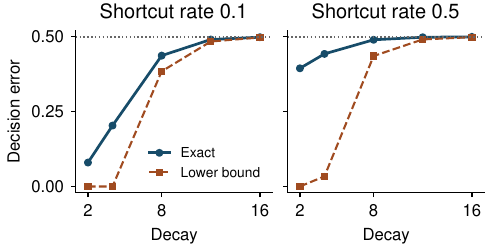}
\caption{Optimal equal-prior decision error for a preserved ring with independent shortcuts against a soft ring matched on density. Points use the full distribution on seven vertices.}
\label{fig:closure}
\end{figure}
\subsection{Cross-Mechanism Discrimination}
\label{app:cross}

\paragraph{Proof of Proposition~\ref{prop:crossclosure}.}
Write $r=\exp\{-\eta/(D-1)\}$, let $w_d=r^{d-1}$, and let $\bar w$ be the average over dyads. Couple both graph laws by using the same random order and the same independent uniform draw for each dyad. Under the parameter choices in the proposition the soft edge probabilities are $q_d=q+\alpha(1-q)w_d/\bar w$. The probability at distance one is below one and the other probabilities are above $q$. The sum of the deficits on the $n$ nearest-neighbor dyads equals the total excess on the other dyads, since the total expected edge counts agree. The probability of any disagreement is at most the sum of all dyad probability differences, namely $2n(1-q)(1-\alpha/\bar w)$. Every distance shell has at most $n$ dyads, and exactly $n$ have distance one. Thus $\bar w/\alpha\le\sum_{j=0}^{D-1}r^j\le(1-r)^{-1}$ and $1-\alpha/\bar w\le r$. The coupling inequality gives the stated total variation bound. For example, take $\eta/(D-1)=\log n+c_n$ with $c_n\to\infty$. The two graph laws approach each other both at $q_n=1/n$ and at fixed $q_n=.5$, even though their mean degrees are respectively bounded and linear in $n$. An upper bound exceeding one gives no discrimination guarantee. The construction uses a sequence of soft decay parameters and leaves fixed-decay regimes open.

\paragraph{Finite calculation.}
We enumerated all $2^{21}$ labeled graphs on seven vertices and grouped them under all $7!$ permutations into 1,044 isomorphism classes. Uniform hidden orders give equal probability to each labeling within a class. A fixed canonical order therefore suffices to calculate the class mass under each mechanism. For sequential rewiring a dynamic program follows each scheduled visit, merging histories with the same adjacency. Class probabilities at $p=.35$ and $.85$ agreed with a separate polynomial-coefficient recursion to within $1.3\times10^{-16}$. For the independent dyad laws we summed products of Bernoulli probabilities over each class. All resulting distributions sum to one, and their computed expected edge counts match the design values. The shortcut closure calculation uses this same enumeration for two shortcut probabilities and five decay settings.

For laws $P,Q$, equal-prior decision error is $\tfrac12\sum_g\min\{P(g),Q(g)\}$. The fixed-count experiment replaces each mass by its own conditional probability given $E=14$ before assigning equal priors. This asks how well the residual topology distinguishes designs when their graph samples are matched on edge count. An analyst who first assigns equal priors and then observes 14 edges updates the model odds with the count probabilities. Those probabilities were 1 for sequential rewiring, .20947 for addition and .19775 for the soft ring at $f=.55,\eta=1.6$. Among the 65 isomorphism classes with 14 edges, some have zero probability under individual mechanisms. All enter the overlap sum.

\subsection{Sequential Rewiring Experiments}
\label{app:unifiedws}

\paragraph{Full-graph posterior.}
The experiment crossed $(n,k)=(8,2),(7,4),(8,6),(7,6)$ with $p=.10,.50,.90$ and generated twelve independent labeled graphs per cell. Every existing edge is observed and every vertex is retained. A fresh uniform permutation hides the generating order. The exact conditional likelihood for order $o$ is $\sum_{r=0}^{m} C_{o,r}(G)p^r(1-p)^{m-r}$, where $m=nk/2$ and $C_{o,r}$ sums the endpoint-choice probabilities of compatible histories with $r$ requested visits. The generator chooses a uniformly random eligible nonneighbor before deleting the old edge. A request at a saturated source leaves the edge in place. Summing over the $n!$ rooted, oriented schedules preserves the within-sweep order. Root location and orientation can affect the sequential probability of a labeled graph.

The full-data prior is uniform on $p\in[0,1]$ and on the rooted schedules. The exact rate posterior is a finite beta mixture. We run four chains initialized at .05, .30, .70 and .95. The update draws a request count from its conditional law given $p,G$, draws an order given the count and $G$, and draws $p$ from its conditional beta law. Every fourth iteration proposes an additional independent uniform rate update on the schedule-marginalized target. Each chain discards its first 1,000 draws and retains 11,000. The maximum split $\widehat R$ for $p$ was 1.0024 over all 144 fits. Each graph's VI distribution factors into a categorical order law and a rate density within each of eight equal intervals. Coordinate ascent optimizes the evidence lower bound within each interval using 32 Gauss--Legendre nodes. The mixture weights are proportional to interval prior mass times the exponentiated local bound. Both methods sum over compatible histories and receive the observed graph without its generating order or rate.

The planted order enters only when scoring neighbors. The score for a proposed cycle is the proportion of the planted cycle's edges that it contains, invariant under rotation and reflection. Our posterior-draw recall averages this score over the fitted distribution. A uniform cycle has expected recall $2/(n-1)$. The complete graph at $(7,6)$ gives a constant likelihood in $p$ and $o$. Both methods were run on the 36 complete controls. The exact rate mean remains .5 for every generating rate. The tiny fixed-degree designs give a finite-sample check of the joint posterior.

At $(8,6)$ and true $p=.90$, the MCMC posterior mean averaged .530, and the central 95\% interval had mean width .880. At $(8,2)$ posterior order draws recovered on average 70.6\% of immediate ring neighbors at $p=.10$, compared with 27.3\% at $p=.90$ and a random-order expectation of 28.6\%. The best of three exact EM starts attained the global likelihood maximum within $2\times10^{-9}$ log likelihood units on every nonsaturated graph. At complete controls the likelihood was flat and EM retained its initial rate.

\begin{table}[t]
\centering
\caption{Request-probability estimates on 32 fresh Watts--Strogatz graphs per row. Each entry gives MCMC followed by VI. Coverage counts central 95\% intervals containing the generating value. All fits use the same two-summary likelihood within a design.}
\label{tab:unifiedws}
\begin{tabular}{@{}rrrrr@{}}
\toprule
$n$ & $k$ & $p$ & RMSE & Covered \\
\midrule
2,001 & 8 & .47 & .0052 / .0052 & 32 / 32 \\
2,001 & 400 & .47 & .0010 / .0010 & 29 / 30 \\
2,001 & 8 & .88 & .0292 / .0267 & 31 / 32 \\
2,001 & 400 & .88 & .0366 / .0551 & 32 / 21 \\
10,001 & 8 & .88 & .0052 / .0052 & 31 / 32 \\
\bottomrule
\end{tabular}
\end{table}

\paragraph{Large-graph marginal inference.}
The fresh study crossed $n=201,801,2001$ with $k=8$ and $k=(n-1)/5$, and included $(10001,8)$. Each design has 32 new test graphs at each of $.47$ and $.88$. A C++ simulator independently permutes vertex labels, performs the sequential sweep, and calculates the degree variance and transitivity on the final graph. The fitter receives only these quantities, $n$ and the edge count. All 448 graphs yielded their initial degree from $2E/n$.

For each size and degree, 96 previously generated calibration graphs at each of 29 rates give a sample mean and covariance for the two summaries. We interpolate means and log standard deviations using piecewise cubic Hermite interpolation and linearly interpolate correlations before shrinking them by .001 toward the identity. The rate $.88$ lies on the calibration grid and $.47$ between grid points. The held-out draws are independent of calibration at both rates. Four random-walk Metropolis chains on $[.01,.99]$ used 1,600 burn-in and 2,400 retained iterations each. Scalar VI maximized the logit-normal evidence lower bound with 48 Gauss--Hermite nodes. A 9,801-point integration grid served as the reference for this working posterior. The maximum split $\widehat R$ for $p$ was below 1.006 across the new graphs. All 448 scalar optimizations met their numerical stopping criterion. At $n=2{,}001$, $k=400$, $p=.88$, the nominal 95\% VI interval contained a median of 68.8\% of the numerical posterior mass and covered the true rate in 21/32 graphs. Neither computation evaluates a large-graph order posterior.

At $(2001,400,.88)$, the observed VI minus MCMC difference in RMSE was .0185. A post hoc paired graph bootstrap with 12,000 resamples gave an interval of $[.0153,.0216]$ conditional on the fitted calibration curves. The corresponding median interval widths were .0851 for VI and .1145 for MCMC. In the archived full-graph development check, four independent ten-temperature ladders at $(32,4,.12)$ gave rate means from .259 to .444 and maximum pairwise neighbor-law total variation .613. These measurements document disagreement in the full-adjacency computation at that setting.

\paragraph{Exact expectation--maximization for sequential rewiring.}
Let $m=nk/2$ and let $B$ count all rewiring requests, including blocked requests. At the current rate $p_t$ the E-step sums over rooted orders and histories to obtain $w_b=\Pr(B=b\mid G,p_t)$. Maximizing $\sum_b w_b[b\log p+(m-b)\log(1-p)]$ gives $p_{t+1}=\sum_b b w_b/m$. This yields a maximum-likelihood point estimate when the global maximum is attained. We used the same 144 anonymized graphs as the exact posterior benchmark. A separate subdivision of the likelihood polynomial in the Bernstein basis bounded its global maximum. On the 108 nonsaturated graphs, the best of starts $.1,.5,.9$ came within $2.0\times 10^{-9}$ log likelihood units of the maximum on all 108. All three reached it to tolerance $10^{-7}$ on only 32. Pooled generating-rate RMSE was $.343$ for multistart EM and $.263$ for both posterior means, with equal weight on each graph. On the 36 complete controls the likelihood was constant over $[0,1]$ and EM returned its starting value.

\paragraph{Exploring alternative sequential histories.}\label{app:neighborfollow}
For a rooted order, each initial directed lattice edge owns one visit. A compatible history assigns each final undirected edge to exactly one visit at an incident source and respects the sequential endpoint exclusions. We integrate a uniform request probability analytically. If $r$ visits change destination and $a$ visits have at least one eligible alternative, then the integrated history weight is
$\mathrm B(1+r,1+a-r)\prod_{t:\,\text{changed}} c_t^{-1}$, where $c_t$ counts eligible endpoints before deletion. The other visits at saturated sources contribute one. We propose reversing a block of two to seven positions or swapping its endpoints, and redraw histories at its sources and their $h$-position collars using a weighted bipartite matching proposal. Keeping all other assignments fixed makes its reverse proposal computable. A second kernel adds jumps around orders fitted to the observed graph by annealing and redraws all assignments after changing the schedule's root or direction. For jumps around a template, cyclically shift it to vertex zero, sample the remaining permutation from a Mallows law with Kendall inversion count, choose its orientation and cut uniformly, and include the forward and reverse order and assignment probabilities in Metropolis--Hastings. Root and orientation remain latent in the sequential likelihood.

Each graph has four independent ladders with ten inverse temperatures from zero to one. The cold starts alternate uninformed permutations and annealed arrangements. Every ladder has two additional annealed starts at intermediate temperatures. We discard the first third of each run, thin by 25, and compare the history-conditional posterior mean $(1+r)/(2+a)$ and the distribution of a uniformly chosen immediate ring edge across ladders. The three diagnostics require folded rank-normalized split $\widehat R\le1.01$, a range of chain means at most .025, and maximum pairwise neighbor-law total variation at most .10. A constant diagnostic trace is recorded as inconclusive. The fitted cycle maximizes expected immediate-neighbor overlap among visited cycles. Its competitors are angular spectral ordering and the annealed candidate with most observed lattice edges among the initializer's 48 candidates. These actions and the diagnostics use the adjacency alone. We reveal the generating circle only to count its undirected immediate-neighbor edges in each fitted action.

The first blocked run used 65,000 iterations per temperature and the expanded run used 250,000. Small controls instead used 40,000 and 80,000 steps. Both fell within .009 of exact posterior-mean rates on both controls. In the 32-vertex development graph the expanded fit reduced the across-ladder range of rate means from .186 in the previously archived fit to .057. Changing both proposals and run length prevents attributing this reduction to either change alone. Four test graphs examined while developing the expanded kernel are retained in the archive. One of those four passed the expanded kernel's diagnostics. The final six graphs were generated after fixing that kernel. In the table, recalls are immediate-neighbor hits, computed separately for each graph with the number of vertices as denominator. Each of the six confirmation fits used 10 million total replica iterations. The wall times for the two 48-vertex fits were 63 and 37 seconds with four ladders running concurrently on the local host.
\begin{center}
\begin{tabular}{rrrrrrr}
\toprule
$n$ & Seed & Sampled cycle & Spectral & Annealed & $\widehat R$ & Neighbor TV\\
\midrule
16&824071&16&13&16&1.001&.0004\\
16&824072&16&14&16&1.001&.0019\\
32&824171&30&21&32&1.413&.1185\\
32&824172&32&22&28&2.562&.4966\\
48&824271&34&18&39&2.106&.4978\\
48&824272&45&10&41&2.827&.4915\\
\bottomrule
\end{tabular}
\end{center}
The two 48-vertex rate means were .269 and .272 at generating $p=.12$. Each set of ladders failed all three checks. High overlap of a single fitted ring with the generating cycle can coexist with poor exploration of the joint posterior and substantial rate error.

\paragraph{Can larger graphs reveal original neighbors?}
We tested a sampler that moves the ring and its rewiring history together. Four independently initialized ten-temperature ladders ran for 250,000 iterations per temperature on each graph. On the difficult 32-vertex development graph, the largest disagreement between ladders' immediate-neighbor distributions fell from .613 to .161. The fitted cycle contained all 32 planted immediate-neighbor edges, which annealing alone also recovered. The rate diagnostic still failed ($\widehat R=2.10$). In six independent confirmation graphs ($k=4$, $p=.12$), the diagnostics passed on both 16-vertex graphs and on none of the four graphs with 32 or 48 vertices. At 48 vertices the fitted cycles recovered 34 and 45 of 48 planted edges. Spectral ordering recovered 18 and 10, and annealing recovered 39 and 41. The chains found useful point estimates but disagreed about neighbor probabilities. Appendix~\ref{app:neighborfollow} gives the diagnostics.

\subsection{Shortcut Addition With an Unknown Ring Radius}
\label{sec:unifadd}
With equal prior mass on $h=1,2$ and a uniform prior on $q$, let $C_h(G)$ count the physical rings of width $h$ compatible with $G$. The full likelihood is proportional to $C_h(G)q^{E-nh}(1-q)^{M-E}$. Given $h$ and $G$, $q$ is beta with shapes $1+E-nh$ and $1+M-E$. Counting compatible rings affects the odds of each radius.

Exhaustive search recovered the true radius as the posterior mode on 95 of 96 ten-vertex graphs. On a separate 64-vertex experiment at expected degree five, particle MCMC and VI found the true radius and immediate neighbors on all eight graphs at $h=2$. At $h=1$ neither search found a compatible ring on any of eight graphs. At density .55, particle MCMC recovered the radius on 7 of 16 graphs, and VI chose the larger radius on all 16. The mean posterior probability assigned to a planted immediate neighbor was about .06 for both methods.

For larger graphs we also fitted the exact count likelihood $E-nh\sim\mathrm{Binomial}(M-nh,q)$. At 2,048 vertices the count posterior probability of $h=2$ was .500245 at either planted radius. At density .55 both methods estimated $q$ with RMSE below .0004. In the sparse setting at true $h=1$, MCMC intervals covered $q$ on 23 of 24 graphs, while factorized VI chose $h=2$ and missed $q$ on all 24. Minimum degree below four ruled out $h=2$ on all 24 full graphs. Even using the count alone, retaining both conditional beta distributions for $q$ gives the exact posterior mixture. Appendix~\ref{app:add-computation} gives search budgets and full results.

\subsection{Density, Decay and the Shortcut Floor}
We tested the independent-edge ring on 144 graphs at $n=32,128$. At each size, we crossed expected degree four and density $.20$ with three settings $(\eta,f)=(3,0),(3,.6),(.4,.6)$, using 12 independent labeled graphs per cell. Here $\eta$ controls exponential decay across the normalized ring distance and $f$ is the share of the expected edge probability assigned to a uniform component. The probability added to each dyad is $\rho f$. A second experiment supplied 24 graphs of size eight with exact parameter posteriors. All three parameters had uniform priors on finite grids. The floor grid assigned probability .25 to zero and the decay grid included 3 as its upper endpoint. Every fit received a randomly relabeled adjacency with the order hidden.

Four Metropolis-within-Gibbs chains proposed transpositions and segment reversals and updated the three parameters jointly. An order-based variational distribution assigned distinct probabilities to a graph-dependent set of candidate rings. All remaining rings shared a uniform conditional order distribution and one parameter distribution. We integrated the expected log likelihood of this complement analytically. Conditional on the chosen set, maximizing the evidence lower bound over the group and parameter weights gives a normalized joint approximation. At eight vertices, mean total variation distance from the exact joint parameter posterior was .006 for MCMC and .055 for variational inference.

At 128 vertices, both methods assigned at least .997 posterior mass to the true density grid point on every graph. In the dense setting with sharp decay and no floor, both selected the true floor and decay as their marginal modes on all 12 graphs. Their mean posterior probabilities of a planted immediate-neighbor relation were .111 and .119, respectively, compared with .016 for uniform order. At the same density with sharp decay and $f=.6$, MCMC gave mean estimates $(1.980,.497)$, and the variational approximation gave $(.554,.870)$. Its central 90\% decay interval missed the truth on all 12 graphs. At fixed expected degree four with $(3,0)$, the corresponding means were $(2.048,.318)$ and $(.967,.720)$. On the extended runs, all three parameter diagnostics passed $\widehat R\le1.05$ on 72 of 72 graphs of size 32 and 48 of 72 of size 128. For dense $(3,.6)$ and sparse $(3,0)$, only 6 and 3 of 12 passed, respectively. All 12 dense $(3,0)$ sets of chains passed the parameter criterion. We report all fits.

\begin{figure}[t]
\centering
\includegraphics[width=\columnwidth]{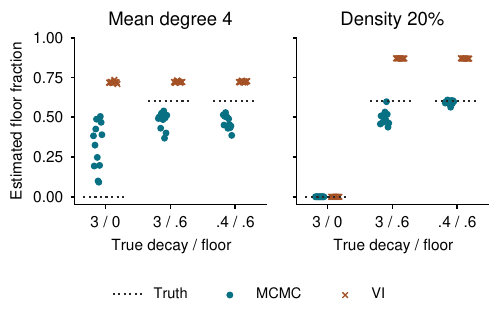}
\caption{Posterior mean floor fraction on twelve independent 128-vertex graphs per setting. The dotted segment marks the generating floor. Both methods selected the true floor and decay as their marginal modes in the dense, sharp-decay, zero-floor design. A positive floor or a sparse graph gave greater disagreement.}
\label{fig:recovery}
\end{figure}
Figure~\ref{fig:recovery} reports the graph-level estimates. At the positive floor and sharp decay in the dense design, an independent sensitivity fit also allowed uncertainty in the orders within contiguous arcs. None of the twelve fits preferred those candidates under the variational objective. Across all designs, allowing permutations within arcs improved the objective only on the twelve dense, sharp-decay, zero-floor graphs. A higher lower bound in those cases left the modal parameter estimates unchanged.

\paragraph{Distinguishing zero from a small floor.}
A coarse prior can make the zero-floor setting appear easier to identify. We repeated the dense 128-vertex fits with positive floor values as small as .05 and decay values neighboring the true slope. We kept the prior probability of zero at .25. On the same twelve sharp, zero-floor graphs, both methods again selected zero as the marginal mode on every graph. Mean posterior mass at zero, previously close to one, fell to .758 for MCMC and .906 for VI. All twelve MCMC central 90\% intervals included .05. Eleven of the twelve MCMC fits passed the parameter diagnostics. These graphs favor zero among the candidate values while allowing a small positive contribution.

\paragraph{Local and distant edge probabilities.}
A strongly local sparse kernel gives a test in which nearby vertices have appreciably higher edge probability than distant ones. We independently sampled graphs with within-radius probability $u=.85$. At 48 vertices the sparse setting had $h=2$ and outside probability $v=2/43$. The denser setting had $h=5$ and $v=.10$. We inferred both probabilities and chose among three widths. Given a width and an order the two edge counts are sufficient. We integrated their independent uniform priors analytically, then used the resulting likelihood to sample or approximate the order posterior.

Four parallel-tempered MCMC runs and a variational distribution on candidate rings received the same relabeled graph. On twelve dense graphs, increasing MCMC from 5,000 to 60,000 iterations per temperature reduced the RMSE of $u$ from .142 to .049. Under the longer budget, MCMC recovered the width on 11 of 12 dense graphs and 3 of 12 sparse graphs. The respective RMSEs for the distant probability were .012 and .006. On the dense graphs the variational fit under the second search seed recovered the width on 5 of 12 and covered $u$ on only one. None of the 24 longer MCMC fits passed both rate diagnostics at a split $\widehat R$ threshold of 1.01. The accuracy of several point estimates improved while agreement between runs remained inadequate for joint uncertainty about the latent ring.

\paragraph{Clustering and short paths.}
The family includes parameter choices that approach an ordinary random graph. To characterize the simulated networks, we compared 1,152 new graphs with independent uniform graphs matched on both vertex and edge counts. We measured transitivity, mean shortest path length over connected pairs and the fraction of vertices in the largest component. At 128 vertices, the two-level sparse ring with $h=2$ had mean transitivity .164 against .042 in the controls, with mean path lengths 3.25 and 3.04. Every ring graph in that cell was connected. The slowly decaying soft kernel at the same size and expected degree four had transitivity .031 against .032 and mean path length 3.58 in both groups. Only five of its 64 graphs were connected. Its inference results describe a weakly geometric regime. Appendix~\ref{app:unified-topology} reports the corresponding comparisons for replacement and addition.

\subsection{Likelihood Evaluation for Added Shortcuts}
\label{app:add-computation}
For a fully observed graph, the radius-$h$ marginal likelihood involves $C_h(G)$, the number of cycles whose $h$th power is a subgraph. We fix a starting label and count a completed cycle once by selecting one of its two orientations. When estimating neighbor probabilities we retain the number of compatible cycles that use each labeled pair. A complete search gives exact reference weights over widths and over immediate neighbors. If the search reaches its cap, the partial count gives no reference distribution. The graph-level tables distinguish this case from a completed search with zero compatible cycles.

The large-graph count likelihood omits $C_h(G)$. For a graph with $E=e$ edges, integration over $q$ yields
\[
 \binom{M-nh}{e-nh}\mathrm B(1+e-nh,1+M-e)
       =\frac{1}{M-nh+1}
\]
for each feasible $h$. The factors come from the number of ways to place extra edges and the integrated probability of a particular placement. The difference between the two conditional beta means has a common scale of order $1/n$ in both density regimes. At fixed expected degree the shortcut probability itself can be of that order. A product variational approximation must then represent two separated beta distributions by one. The experiments report fixed-truth interval coverage for each width so that success at one radius cannot conceal a failure at the other.

The sequential-importance proposal for full graphs extends a path while checking mandatory adjacencies, then checks the closing edges. A completed path is weighted by its inverse proposal probability. A set of weighted proposals estimates the integrated mass, and particle-independent Metropolis uses the resulting likelihood estimate in its acceptance step. Failure to propose a nonzero-weight path is recorded in the results. On sparse 64-vertex graphs at true radius one the allotted searches failed on all eight cases. The observed minimum degree can still exclude radius two without finding any particular Hamiltonian cycle.

\paragraph{Hidden-order computation.}
We generated graphs at matched expected degree five or matched expected density .55 for both radii. The data generator randomly permuted the vertex labels. An adjacency-only search counted compatible cycles until ten million partial paths had been visited. The search finished on 225 of 360 graphs at sizes 10 through 64. At $n=10$ it finished on all 96, and the exact posterior chose the true radius on 95. A four-chain Gibbs calculation alternated $h\mid q,G$ and $q\mid h,G$, averaging compatible orders analytically. Reverse-KL VI fitted a categorical factor on $(h,o)$ and an independent beta factor for $q$. On the 96 graphs, mean absolute differences from the exact posterior mean for $q$ were .00083 for Gibbs and .00157 for VI. Exhaustive permutation on ten additional eight-vertex graphs reproduced all support counts and immediate-neighbor marginals.

On 96 new graphs we sampled orders explicitly. Particle independent Metropolis used batches of sequentially proposed valid paths with inverse proposal weights, integrated over $q$ for its acceptance ratio, and drew $q$ given the sampled radius. VI optimized the same factorization on the distinct compatible rings discovered by the proposals. No proposal used the generating order. On 32 ten-vertex reference graphs, mean absolute differences from exact means were .00209 for particle MCMC and .00447 for VI. At 64 vertices with expected degree five and true $h=2$, both fits selected the true radius on all eight graphs and returned mean $q$ estimates with RMSE .0030. All their sampled or retained orders placed posterior weight one on the true immediate neighbors up to numerical precision. At the same size and expected degree with $h=1$, neither method found a full admissible path on any of eight graphs. At density .55 the variational approximation selected $h=2$ on all 16 graphs. Particle MCMC selected the correct radius on 7 of 16, and no fit had split $\widehat R<1.01$ for $q$. Mean posterior probability assigned to a planted immediate neighbor was about .06 for both methods. Computing a plausible shortcut probability on these dense graphs does not establish recovery of their ring.

\paragraph{Estimating $q$ without reconstructing the ring.}
Let $\mu_h=(1+E-nh)/(2+M-nh)$. The full-graph posterior mean is a weighted average of $\mu_h$ over compatible radii. Even if their weights cannot be computed, its uncertainty from the unknown radius is bounded by
\[
 \mu_1-\mu_2=
 \frac{n(M-E+1)}{(M-n+2)(M-2n+2)}
\]
when both radii are possible. A minimum degree below four rules out $h=2$ exactly. We evaluated the resulting brackets on 288 independent graphs at 128, 512 and 2,048 vertices. At 2,048 vertices the dense posterior means lay in brackets averaging .000441 wide for both radii. At fixed expected degree five and true $h=2$, the mean bracket width was .000978 for $q=.000489$. This upper bound alone gives little relative resolution. At true $h=1$ the minimum-degree condition identified the radius on all 24 sparse graphs at each size, so the exact scalar beta posterior was available even with the order hidden.

\paragraph{MCMC and VI on the large-graph count likelihood.}
The edge count alone has an exact likelihood under this same mechanism:
\[
 E-nh\mid h,q\ \sim\ {\rm Binomial}(M-nh,q).
\]
After integrating the uniform prior on $q$, a feasible $h$ has posterior weight proportional to $1/(M-nh+1)$. Here feasibility for a count means $nh\le E$. The order remains uniform. We ran collapsed Metropolis updates for $h$ and exact conditional beta updates for $q$ on all 288 large graphs. We also fitted an independent categorical radius and beta rate by reverse-KL VI. In a variational family that allows $q$ to depend on $h$, the two conditional beta components give the exact count posterior.

At 2,048 vertices the count posterior probability of $h=2$ was .500245 at either planted radius. For the dense designs, rate RMSE was .000382 and .000296 for MCMC at the two respective radii. VI gave .000383 and .000293. The 95\% intervals covered 47/48 and 45/48 generating values, respectively. For the sparse designs the two conditional beta components separated. MCMC intervals covered 23/24 at each radius. The factorized variational fit concentrated on $h=2$ and covered 0/24 at true $h=1$ and 23/24 at true $h=2$. These comparisons use only the edge count. Passing the minimum degree to the estimator would have identified $h=1$ in every one of the 24 sparse cases where count-only VI missed the rate.

\subsection{Independent-Edge Calculations and Reproduction}
\paragraph{Soft geometric model.}
At 32 and 128 vertices we assigned equal prior mass to each admissible combination of $\eta\in\{.4,1.5,3\}$, $f\in\{0,.3,.6,.9\}$ and density on the union of $\{2,4,6\}/(n-1)$ and $\{.14,.20,.26\}$. The normalized decay in equation~\eqref{eq:soft} changes with ring diameter. Fixed decay at fixed mean degree gives probabilities of order $1/n$ even for nearest neighbors. The sparse two-level kernel uses a fixed local width and a different scaling. For the affinity bound, we minimized minus log affinity over $0\le\eta'\le\eta$ under zero floor. The program also estimates known-order likelihood-ratio error on stratified graph draws using the binomial edge counts at each distance. The analytical lower bound does not depend on these Monte Carlo draws.

\paragraph{Variational sensitivity to uncertainty within arcs.}
On the same 168 independent-edge graphs, we enlarged the variational family to include circular orders grouped into $K$ consecutive blocks. Candidate circular embeddings used the unnormalized graph Laplacian, adjacency spectrum, and degree-normalized adjacency spectrum. Each candidate used a fixed assignment of vertices to contiguous blocks and allowed every permutation within blocks, all rotations and both orientations. We considered $K\in\{3,4,6,8,12,16,24,32\}$ where blocks contained at least two vertices, and at most four offsets of the block boundaries. For block sizes $s_j$ the number of admissible rooted orders is $2n\prod_j s_j!$. When $K\ge3$, the rotations and orientations give disjoint block assignments. Averaging the observed edge log odds for every block pair gives the expected log likelihood under that order law. The optimal parameter weights are proportional to its exponential times the grid prior. We selected the highest lower bound among these candidates and the original variational fit.
The block family increased the lower bound on 12 of 168 graphs. All 12 had 128 vertices, density $.2$, decay 3 and zero floor. The mean increase was 135.6 nats. The marginal parameter modes remained correct, and the mean probability assigned to a planted ring adjacency changed from .119 to .113. Every positive-floor graph retained the original fit. At eight vertices mean total variation from the exact parameter posterior remained .055. A larger computational family can improve its objective without improving the parameter estimates or increasing accuracy on planted neighbors.

\paragraph{Refined parameter support.}
For a sensitivity analysis on the same 36 dense 128-vertex graphs, we split the prior mass at $f=.3$ equally among $.05,.15,.30$, while preserving $P(f=0)=.25$. We split the former mass at $\eta=.4$ equally between $.16,.4$ and the mass at $\eta=3$ among $2.7,3,3.3$. At true $(\eta,f)=(3,.6)$, MCMC mean estimates were $(2.067,.497)$ with three diagnostic passes in twelve fits. VI mean estimates were $(.361,.749)$, and no 90\% decay interval covered the truth. In the zero-floor setting nine VI intervals included $.05$, compared with all twelve for MCMC. The affinity error bound for $(3,0)$ against $(3.3,.05)$ was .166 at the same density.

\paragraph{Two-level full-data inference.}
At candidate half-width $h$, $K=nh$ pairs are local. If $a$ of them are present, independent uniform priors on the two probabilities give the collapsed graph likelihood conditional on the order
\[
 \mathrm{B}(1+a,1+K-a)\,\mathrm{B}(1+E-a,1+M-K-E+a).
\]
We used equal prior weights on three widths and no truncation of the two independent beta priors to $u>v$. The generating laws had $u>v$. At eight and 24 vertices the candidates were 1, 2 and 3. At 48 vertices the same candidates applied in the sparse design and 3, 5 and 7 in the dense design. Across the two eight-vertex controls, 24-vertex low-degree case and both 48-vertex designs, there were 60 independent graphs. At eight vertices both designs are finite controls. In particular $v=2/(n-5)$ is not small there.

Each of four independent ladders used five inverse temperatures (1, .75, .48, .23 and 0) and exchanges every five iterations. The order proposals swap positions, reverse an interval or move an endpoint of an interval to the other end. Conditional distributions of width and edge probabilities were averaged over retained cold-chain samples. Two cold chains started from a circular spectral order, two from random permutations. For VI a separate annealed search from random and spectral starts supplies a set of distinct physical rings. Within that set we weight each order by its collapsed likelihood summed over widths and use the exact parameter conditional given the order. The resulting distribution maximizes the evidence lower bound among laws supported on the selected orders: for a fixed support the reverse KL equals the divergence to the posterior conditional on the support, minus the log posterior mass of the support. Missing posterior mass can be large. Every method was checked against enumeration of all 2,520 physical rings at eight vertices. Longer runs on the same 48-vertex graphs used new random seeds and fresh variational searches. We report diagnostics on the two chain series of conditional means for $u,v$. These diagnostics alone cannot establish agreement on all neighbor probabilities.

\paragraph{Replication.}
The archive contains one directory per mechanism, seed specifications, graph-level outcomes, figure inputs and the exact cross-mechanism experiment. Simulators randomly permute vertex labels. The fitting routines receive the observed adjacency or the specified invariant summaries, never the generating permutation. The exact numerical experiments and simulator-controlled truth concern the stated observation laws, with no missing edges or vertices.

\subsection{Paired Refits and Tests of the Recovery Conditions}
\label{app:refits}
\paragraph{Repairing scalar inference for sequential rewiring.}
We refitted the same two-summary likelihood on all 448 graphs with a variational histogram on 980 equal rate intervals. Under reverse KL, each optimal bin mass is proportional to its width times the exponential of its average log likelihood. A second fit used independence Metropolis with this histogram mixed with a 2\% uniform proposal. At $(n,k,p)=(2001,400,.88)$, logit-normal VI covered the generating rate on 21/32 graphs. Histogram VI and independence Metropolis each covered 32/32, matching numerical integration. Their RMSEs were .0365, against .0551 for logit-normal VI. Across 448 graphs, mean absolute differences from the numerical posterior mean were .000399 for random-walk Metropolis and .000209 for independence Metropolis. In the 10,001-vertex, degree-eight design at $p=.88$, both modifications retained RMSE .0052. These changes address numerical approximation of the scalar working posterior. The dense-design error remaining under numerical integration was .0365.

\paragraph{Can better exchange between temperatures fix the full-data chains?}
On the two 48-vertex graphs we retained ten million replica iterations per graph, doubled the number of temperatures to 20, and supplied graph-informed starts at five intermediate temperatures in each ladder. The minimum adjacent-swap acceptance rose from .000064 on both graphs to .0032 and .0010. Both fits still failed all three agreement checks: the split $\widehat R$ values were 1.91 and 1.86, and the maximum between-ladder discrepancies in immediate-neighbor probabilities (total variation for a uniformly selected cycle edge) were .517 and .354. The pooled rate means were .340 and .226 at true $p=.12$. The two MCMC actions recovered 37 and 48 immediate-neighbor edges; the annealing initializers recovered 36 and 48. Agreement on the rate and edge distributions remains unresolved even where a point action recovers every neighbor.

We also fitted a variational distribution on the distinct rooted schedules and edge assignments visited by the cold chains, using exact conditional beta rate laws and beta-integrated posterior weights on the retained states. Its rate means on those graphs were .276 and .163. On the two enumerable controls ($n=7,6$), this support contained only 75.3\% and 60.8\% of the exact posterior mass. The VI rate means were .294 and .524 against exact .397 and .549. Both new MCMC control fits passed the three diagnostics, and their means were within .005 of enumeration. These controls demonstrate a cost of truncating the histories even when the chains estimate the rate accurately.

\paragraph{Repairing dependence between radius and rate.}
We refitted the same 288 graphs under the count likelihood. At each feasible radius $h$, the structured variational family retains the exact beta conditional for $q$ and weights $h$ by its integrated count likelihood. Its optimum equals the exact count posterior. A new collapsed MCMC move couples successive radii antithetically, with a 5\% independent refresh. Averaging the conditional beta means and distribution functions removes simulation noise from drawing $q$ at each step. The four chains retained the original budget of 1,600 draws in total per graph. Coverage rose from 197/288 for factorized VI to 275/288 for structured VI. The original and revised MCMC fits covered 276/288 and 275/288, respectively. Their mean absolute numerical error against the exact posterior mean fell from $5.72\times10^{-5}$ to $8.98\times10^{-6}$.

At 2,048 vertices in the sparse radius-one design, coverage rose from 0/24 for factorized VI to 23/24 for both revised procedures. The count still gave posterior probability .500245 to radius two. Using the full graph's minimum degree excluded radius two on every one of these 24 graphs, giving rate RMSE .000026 and coverage 24/24 compared with RMSE .000477 for structured count-only VI. Across the three sizes, minimum degree equaled the planted degree on all 144 sparse graphs, as predicted by Proposition~\ref{prop:add-ident}. This equality was an empirical result at true radius two: a minimum degree of four alone cannot exclude radius one.

\paragraph{Updating the order and radius in the two-level model.}
We refitted the same 24 eight-vertex controls and 24 graphs of size 48 with unchanged priors. Four sampling ladders now exchange orders both across temperatures and with three replicas conditioned on individual widths. VI performs an independent search at each width and adds all single-vertex reinsertions around the best order it found for that width. It retains the exact conditional law of the parameters within each retained order. Averaged over the exact eight-vertex controls, width-posterior total variation fell from .0188 to .0105 for MCMC and from .1123 to .0429 for VI. At size 48, the number of correct width estimates out of 12 rose from 3 to 8 (sparse MCMC), 1 to 4 (sparse VI), and 5 to 10 (dense VI). Dense MCMC stayed at 11. For the near probability $u$, VI reduced RMSE from .377 to .250 in the sparse design and from .189 to .116 in the dense design. Its 95\% intervals covered $u$ on only 2 and 3 of 12 graphs, respectively. All 24 modified MCMC fits failed at least one of the two rate diagnostics. These gains refer to point estimates under the allocated search budgets.

\paragraph{Can a richer fit separate decay and floor?}
We repeated full-adjacency inference on the original smooth-ring grid. Variational sequential Monte Carlo averages over populations of orders and parameters. We chose between this approximation and the original variational family using the evidence lower bound. On 24 eight-vertex controls the mean total variation distance from the exact parameter posterior fell from .0554 to .0084. Particle-independent Metropolis reduced the original MCMC distance from .0060 to .0046. We developed the comparison on four 128-vertex graphs per cell, then froze it for the remaining eight per cell.

On the 48 confirmation graphs, the new variational fit selected the correct density on all 48. At 20\% density with true decay $3$ and floor $.6$, decay coverage improved from 0/8 to 8/8. Every new interval spanned the entire decay grid $[.4,3]$ and the mean estimate was .997. At expected degree four, sharp decay and zero floor, floor coverage improved from 2/8 to 8/8, again using the entire grid $[0,.9]$. In dense graphs with sharp decay and zero floor, the original variational family had the higher estimated bound on all eight and retained both correct marginal modes. Four five-temperature MCMC ladders passed the parameter diagnostics on 14/48 confirmation graphs, particle-independent Metropolis on 4/48 and the original sampler on 31/48. Broadening the approximation corrected overconfidence in the tested cases. Reliable separation of a positive floor from the decay slope remained difficult.

\paragraph{Particle and tempered approximations for the smooth ring.}
Let $L(o,\theta)$ be the conditional likelihood and $H(\rho)=\rho^{E}(1-\rho)^{M-E}$ the likelihood of the same adjacency at constant probability $\rho$. At bridge exponent $t$, each order--parameter pair has unnormalized density equal to its prior times $H(\rho)^{1-t}L(o,\theta)^t$. The initial order is uniform and the initial grid weights are proportional to $H(\rho)$. A population has 24 particles. At each of 12 temperatures it undergoes multinomial resampling by the incremental likelihood ratio, an exact conditional parameter update and 16 Metropolis order swaps. The final parameter law averages the exact conditional probabilities given its terminal orders. We choose between two temperature schedules by four pilot populations each. For variational inference the objective is the expectation of the log particle normalizer estimate. Indeed, writing $Q$ for the population simulation law, $\widehat Z$ for its unbiased estimate and $Z$ for the graph evidence, the extended target has density $\widehat Z/Z$ relative to $Q$; Jensen's inequality gives $\mathbb E_Q\log\widehat Z\le\log Z$. A second 12-population batch compares this estimated bound with the original VI bound. The selected particle approximation averages 24 independent populations. An estimated bound carries Monte Carlo error.

Particle-independent Metropolis accepts a newly simulated population with probability $\min(1,\widehat Z_{\rm new}/\widehat Z_{\rm old})$. Four independent chains each ran 60 updates, discarding the first 20. A separate five-temperature MCMC design used inverse temperatures $1,.8,.55,.3,0$, parameter Gibbs updates, random and local order swaps, segment reversals and adjacent temperature exchanges. Two cold chains started from random orders and two from spectral orders. At 128 vertices, 48,000 proposals at each temperature matched the original 240,000 order proposals per chain. The diagnostic was the maximum folded rank-normalized split $\widehat R$ over conditional parameter means, with threshold 1.05. On the exact eight-vertex controls, the five-temperature MCMC distance was .0082 and all three MCMC methods passed. Diagnostic counts at larger sizes are reported without excluding failed chains.

\paragraph{Degree information at bounded expected degree.}
We sampled 48 independent graphs per setting at $n=129,513,2049,8193$. The estimators received only the degree histogram. For sequential rewiring at $h=2$, we inverted the limiting fraction of degree-two vertices, clipping to $[0,1]$. As $n$ increased from 129 to 8,193, rate RMSE fell from .075 to .008 at $p=.15$, from .227 to .023 at $.65$, and from .218 to .083 at $.90$. On 20 of the 48 largest heavily rewired graphs the observed fraction exceeded the largest limiting probability and the estimate was one. The derivative of $p^h e^{-hp}$ vanishes at one, making inversion imprecise near this boundary.

For the two-level ring with $v=2/n$ and $h=2$, we fitted the marginal degree law at $h=1,2,3,4$, choosing $u$ and $nv$ to fit the histogram while matching mean degree. At $u=.85$, the correct width was selected on 28, 42, 45 and 48 of the 48 graphs at the four successive sizes. At $u=.55$ the counts were 7, 10, 25 and 35. At 8,193 vertices the respective RMSEs for $(u,nv)$ were $(.0061,.0275)$ and $(.0641,.2817)$. These point estimates use no ordering information. Scoring the distant rate on the $nv$ scale prevents small absolute error from being a consequence of $v$ approaching zero.

\paragraph{Growing dense neighborhoods on a hidden ring.}
We generated 24 fresh relabeled graphs at each of $n=96,192,384,768$, with $h=\lfloor .1n\rfloor$, $u=.80$ and $v=.15$. A feasible comparison method ordered the vertices by the angles of the second and third leading adjacency eigenvectors, then profiled the Bernoulli likelihood over every nonsaturated width with $u\ge v$. At the four sizes its RMSE for $h/n$ was .0382, .0119, .0055 and .0025. The corresponding exact radius counts were 0, 0, 0 and 1 of 24. From 96 to 768 vertices its RMSE for $u$ fell from .214 to .049 and for $v$ from .0185 to .0086. Profiling on the revealed order recovered the exact radius on all 96 graphs. Thus these tests distinguish increasing precision for fractional width from the harder task of recovering its integer value. The least-squares theorem above concerns an exhaustive estimator; the spectral fit provides a computational comparison.

\subsection{Continuous-Parameter Smooth-Ring Scaling Experiment}
\label{app:scaling}
We fixed the sizes, density schedules, shape parameters, and replicate counts before inspecting fits. For each graph we assigned labels to slots by a uniformly random permutation and drew conditionally independent Bernoulli edges from~\eqref{eq:soft}. We retained the exact numbers of pairs at each distance, including the half-sized antipodal shell. Independent random streams determined the order and edges. Except for the known-order reference fit, estimators received the adjacency and a spectral initial order calculated from it. Generating parameters and neighbor labels were reserved for evaluation.

\paragraph{Likelihood, methods, and reference fits.}
Both posterior methods used a uniform prior on labeled slot permutations and a constant joint prior density on the admissible part of $0<\rho,f<1$, $0<\eta<8$. For shell $d$, let $b_d(\pi)$ be its observed edge count under order $\pi$. The full conditional log likelihood is
\[
\ell(\theta,\pi)=\sum_d \big[b_d(\pi)\log q_d(\theta)+(m_d-b_d(\pi))\log(1-q_d(\theta))\big].
\]
The same prior and likelihood applied at each size and density. Neither method was told the density schedule. Point estimates are marginal posterior or variational means. We report central 90\% marginal intervals for this experiment.

MCMC alternated $n$ symmetric slot-swap proposals with nine random-walk proposals on the continuous parameters, including a joint decay--floor move. One chain started at the spectral order, two at independent perturbations of that order, and one at an independent uniform order. Out-of-support proposals were rejected. We monitored the maximum rank-normalized split $\widehat R$ over the three parameters, using both the original and folded draws. The initial budget was 600 warm-up and 900 retained sweeps per chain. After only 6 of 96 graphs passed $\max\widehat R\le1.05$, we extended all 96 fits uniformly to 3,600 warm-up and 9,000 retained sweeps with unchanged proposals. We use this longer budget for all primary MCMC results and retain every fit. This diagnostic assesses agreement on parameters only.

VI used $Q(\pi)Q(\theta)$, allowing dependence among the three parameters inside $Q(\theta)$. For each candidate block length and offset, $Q(\pi)$ permutes vertices uniformly and independently within consecutive blocks of the spectral order. A single block admits every order uniformly. Expected shell counts under each block partition give $\mathbb E_Q\ell$ exactly. The optimal parameter factor for that partition is proportional to the prior times $\exp\{\mathbb E_{Q(\pi)}\ell(\theta,\pi)\}$. We integrated this density by Gauss--Legendre quadrature and selected the partition maximizing the evidence lower bound. The quadrature nodes approximated integrals under the continuous prior and were chosen without access to the generating shape.

The spectral baseline sorted the angles of the two leading nontrivial eigenvectors of the degree-regularized normalized adjacency. The known-order fit used the planted slot order. Both maximized the full conditional likelihood over the same continuous parameter support, using five initializations. Supplying the ring makes its recall one by construction. The empirical edge density $E/\binom n2$ supplies a direct estimate of $\rho$.

\paragraph{Evaluation.}
Tables~\ref{tab:scaling-scores} and~\ref{tab:scaling-coverage} report graph-level performance aggregated over all 16 independent realizations per cell. Relative density RMSE divides absolute RMSE by the generating density in that cell. Recall averages the fraction of true undirected cycle edges shared with each fitted ring. Each posterior method supplied 400 ring draws per graph. For large-minus-small endpoint differences, we resampled whole graphs within each size and density schedule, retaining the pairing across methods and using independent resamples across sizes. The reported intervals are pointwise 95\% percentile intervals over 10,000 bootstrap resamples.

\paragraph{Changes with size and accuracy of the connection rule.}
At fixed density, the large-minus-small change in MCMC RMSE was $-.990$ for decay (95\% graph-bootstrap interval $[-1.271,-.724]$) and $-.114$ for the floor ($[-.164,-.065]$). At decreasing density these changes were $+.175$ ($[-.153,.482]$) and $-.099$ ($[-.148,-.051]$). To compare entire rules, let $\hat q_d$ be the fitted probability at the posterior mean or maximum likelihood estimate. We averaged $\sum_d m_d(\hat q_d-q_d)^2/(M\rho^2)$ across graphs and took the square root. This scores probabilities by distance. At fixed density this error fell from .151 to .030 for MCMC between 64 and 256 vertices. At decreasing density it was .112 and .117. At $n=256$ its paired difference from the spectral fit was $-.019$ ($[-.024,-.014]$) at fixed density and $+.007$ ($[-.008,.020]$) at decreasing density. In the latter design the known-order fit achieved .032. These simulations used one generating shape. Figure~\ref{fig:scalingprofile} displays the fitted rules. Theorem~\ref{th:softrecovery} establishes existence of a consistent estimator under its conditions. The finite-sample error depends on the inference method.

\begin{figure}[htbp]
\centering\includegraphics[width=.90\linewidth]{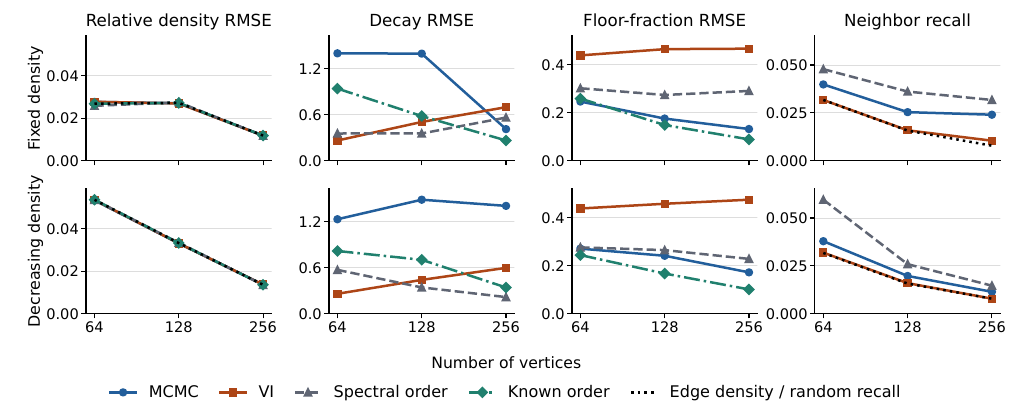}
\caption{The original scaling panel. Sixteen graphs contribute to each point. The known-order fit receives the generating ring. The dotted lines in the outer columns show empirical edge density error and uniform-order recall respectively.}
\label{fig:scalingall}\end{figure}

\paragraph{Intervals, approximation, and computation.}
At 256 vertices the fixed-density MCMC intervals for density, decay, and floor contained the truth on 15, 13, and 11 of 16 graphs respectively. All three covered on 16/16 decreasing-density graphs, where the mean decay interval width was 5.29 on prior support $(0,8)$ and the mean floor interval width was .63 on $(0,1)$. Two of the 16 fixed-density graphs at $n=256$ selected a nonuniform variational order distribution. All other VI fits selected a single block with uniform order, for which expected recall is exactly $2/(n-1)$. At $n=256$, VI floor RMSE was .466 at fixed density and .474 at decreasing density.

Our $\widehat R$ threshold was met on 16, 13, and 16 of 16 fixed-density graphs with increasing $n$, and on 16, 15, and 9 of 16 decreasing-density graphs. At $n=256$ in decreasing density, the short budget gave a decay RMSE of .926, versus 1.409 with the primary budget. All primary estimates include graphs that failed the check. Median single-process fitting times at $n=64,128,256$ were .71, 1.77, and 4.77 seconds for MCMC at fixed density and .69, 1.44, and 3.37 seconds at decreasing density. Corresponding VI medians were .22, .34, and .64 seconds at fixed density and .21, .35, and .62 at decreasing density. Timings exclude the common spectral embedding, input/output, and compilation. We report each method at its own budget.

\paragraph{Independent checks.}
To assess sensitivity where decay error changed most with budget, we reran all 32 largest graphs with an independent seed, 10,000 warm-up and 36,000 retained sweeps per chain. All 32 passed the scalar $\widehat R$ threshold. At fixed density, decay and floor RMSE were .406 and .129, with neighbor recall 2.4\%. At decreasing density the corresponding errors were 1.309 and .160, with recall 1.2\%. Root mean squared profile error relative to density was .030 and .111 in the two designs. Agreement between chains on one rotation- and reflection-invariant measure of alignment with the spectral order passed the same threshold on 16/16 and 15/16 graphs. This diagnostic assesses one feature of an inferred ring.

On a separate seven-vertex graph, summing over every circular order and numerically integrating the parameters gave posterior means $(.417,3.572,.526)$ versus $(.417,3.624,.529)$ for MCMC. The maximum absolute discrepancy in pairwise neighbor-inclusion probability was .0062. At 14 experimental graphs, finer VI quadrature reproduced all selected partitions. The largest changes in posterior means were .000031 for density, .0091 for decay, and .0017 for floor. The VI family assumes that order and the three parameters are independent under the approximation. Its weak shape estimates here describe that particular family.

\begin{table}[t]
\centering
\small
\setlength{\tabcolsep}{3.6pt}
\caption{Single-graph estimation error and original ring-neighbor recall over 16 graphs per row. Density RMSE is relative to true density. Decay and floor RMSE use parameter units. Recall averages over fitted rings.}
\label{tab:scaling-scores}
\begin{tabular}{rlrrrr}
\hline
$n$ & Fit & $\rho$ RMSE & $\eta$ RMSE & $f$ RMSE & Recall \\
\hline
\multicolumn{6}{l}{\textit{Fixed density}} \\
64 & MCMC & 0.028 & 1.403 & 0.246 & 0.040 \\
 & VI & 0.028 & 0.264 & 0.438 & 0.032 \\
128 & MCMC & 0.027 & 1.399 & 0.175 & 0.025 \\
 & VI & 0.027 & 0.506 & 0.464 & 0.016 \\
256 & MCMC & 0.012 & 0.413 & 0.132 & 0.024 \\
 & VI & 0.012 & 0.699 & 0.466 & 0.010 \\
\hline
\multicolumn{6}{l}{\textit{Decreasing density}} \\
64 & MCMC & 0.053 & 1.234 & 0.270 & 0.038 \\
 & VI & 0.053 & 0.260 & 0.437 & 0.032 \\
128 & MCMC & 0.033 & 1.489 & 0.241 & 0.020 \\
 & VI & 0.033 & 0.442 & 0.457 & 0.016 \\
256 & MCMC & 0.014 & 1.409 & 0.172 & 0.011 \\
 & VI & 0.014 & 0.599 & 0.474 & 0.008 \\
\hline
\end{tabular}
\end{table}

\begin{table}[t]
\centering
\small
\setlength{\tabcolsep}{3.6pt}
\caption{Graphs whose marginal 90\% interval includes the generating value, out of 16 per row.}
\label{tab:scaling-coverage}
\begin{tabular}{rlrrr}
\hline
$n$ & Fit & $\rho$ & $\eta$ & $f$ \\
\hline
\multicolumn{5}{l}{\textit{Fixed density}} \\
64 & MCMC & 16 & 16 & 16 \\
 & VI & 16 & 16 & 16 \\
128 & MCMC & 13 & 16 & 16 \\
 & VI & 13 & 16 & 16 \\
256 & MCMC & 15 & 13 & 11 \\
 & VI & 15 & 14 & 14 \\
\hline
\multicolumn{5}{l}{\textit{Decreasing density}} \\
64 & MCMC & 15 & 16 & 16 \\
 & VI & 15 & 16 & 16 \\
128 & MCMC & 14 & 16 & 16 \\
 & VI & 14 & 16 & 16 \\
256 & MCMC & 16 & 16 & 16 \\
 & VI & 16 & 16 & 16 \\
\hline
\end{tabular}
\end{table}

\paragraph{Allowing the distribution of orders to depend on the shape.}
For a menu of spectral block partitions $j$, let $U_j$ shuffle vertices uniformly within blocks. We include all rotations and reflections of each support with equal weight. These transformed supports coincide or are disjoint, so the resulting entropy equals the log of their combined support size. Symmetrizing the original block-permutation VI fit on the previous 96 graphs selected the same block widths throughout, including a uniform order on 94 graphs.

For each parameter triple $\theta$, write $F_j(\theta)=\mathbb E_{U_j}\ell(\theta,\pi)+H(U_j)-\log(n!)$, where $H$ is entropy and $p(\theta)$ is the common admissible prior. The factorized fit selects a single $j$ maximizing $\log\int p(\theta)\exp F_j(\theta)\,d\theta$. The coupled family chooses $j(\theta)\in\arg\max_j F_j(\theta)$ and sets $Q(\pi\mid\theta)=U_{j(\theta)}$. Its optimal marginal is $Q(\theta)\propto p(\theta)\exp(\max_j F_j(\theta))$, as follows by optimizing the evidence lower bound over the parameter density. This permits different orders to favor different decay and floor values. The maximum inside the integral gives an equal or larger bound. Both fits use identical expected shell counts, continuous support, symmetries, and numerical integration.

We first enumerated all 2,520 physical rings per graph on eight independent eight-vertex controls, integrating the three continuous parameters numerically. Mean total variation from the reference parameter marginal fell from .300 to .274. It fell on each graph, with the largest individual decrease from .338 to .169. We then evaluated the first six replicates in each of the ten 256-vertex shape and density cells (60 independent graphs). Pooled root mean squared profile error relative to density was .1574 and .1575 for factorized and coupled VI at fixed density, and .3375 for both at decreasing density. Within every cell the absolute change in profile error was below .001. Thus the increase in representational flexibility improved the small-graph posterior approximation, with little effect on profile estimation in this larger-panel comparison. Finer quadrature on one graph per cell changed the coupled posterior means by at most .000064 in density, .025 in decay, and .0033 in floor fraction. The archive reports every graph, interval, and selected partition summary.

\subsection{Matched comparison of posterior means on fresh graphs}
\label{app:matched}
Each of five shape pairs $(\eta,f)\in\{(.7,.35),(2.2,.35),(5,.1),(5,.55),(2.2,.1)\}$ was crossed with the two density schedules. We generated 12 graphs in each cell at $n=256$ and eight at $n=384$, using new random seeds. All were scored. At $(5,.1)$, average transitivity was 1.63--1.65 times that in vertex- and edge-matched random graphs across the four size and density cells, while mean paths were 1.005--1.048 times as long. At $n=256$ and fixed density, the observed mean transitivity was .261 versus .160 in the controls. This setting therefore also tests an interior shape with excess clustering.

\paragraph{Budgets and validation.}
The prespecified, independent-seed sensitivity ran 10,000 warm-up and 36,000 retained sweeps per chain on replicate zero in all 20 cells. All 20 passed the scalar diagnostic, compared with 18 of those 20 at the primary budget. Mean absolute changes in posterior means were .000010 for density, .0464 for decay and .00667 for floor. All 17 graphs flagged at the primary budget were also rerun at the longer budget and passed the scalar check (maximum 1.026). Restricted to these flagged graphs, relative profile error moved from 9.40\% to 8.65\%. We retained the original primary estimates throughout.

\paragraph{Isolating the treatment of the ring.}
All methods used the prior of Appendix~\ref{app:scaling} and reported the joint parameter posterior's marginal means. The spectral ordering uses only the adjacency. For the refined comparator we started both at this order and at a random perturbation of it. At each start we alternated five-start constrained likelihood maximization and up to four sweeps of improving slot swaps for three rounds. We retained the higher likelihood order. The plain, refined and supplied-ring fits then integrated the three continuous parameters by numerical quadrature conditional on that order. Their marginal intervals condition on the chosen order. The full fit sampled orders and parameters jointly in four chains using 3,600 warm-up and 9,000 sampling sweeps each. The oracle had access only to the extra generating order. No fitted method was told the density schedule or generating parameters.

In a secondary selection experiment we used two random 80/20 partitions of the dyads of each graph. Each fold built the spectral and refined orders using the training portion and evaluated their predictive Bernoulli log losses on the held-out portion. The choice with lower total validation loss was then fitted using all dyads. Validation here targets edge prediction, whereas the primary comparison scores the connection curve by distance. A further control assigns the observed edge density to every distance. Tables~\ref{tab:matchedmain} and~\ref{tab:matchedalt} include these distinctions.

Errors and intervals use the definitions in Appendix~\ref{app:scaling}. We resampled whole graphs within each cell 50,000 times, pairing all methods on each resample. Pooled RMSE first gives every shape--size--density cell equal weight in squared error and then takes the square root. In addition to pointwise percentile intervals, we computed a simultaneous 95\% bootstrap band for the 20 cell contrasts using the maximum absolute standardized deviation. MCMC's point estimate beat refinement in all 20 cells. Eighteen contrasts favored MCMC in the simultaneous comparison; the two remaining cells were the strongly clustered fixed-density designs. Timings use single-thread elapsed time with a common clock, adding the shared embedding cost once per method that needs it and excluding compilation and disk access. The cost of the validation chooser includes the splits and the final full fit. Aggregate run time and the per-cell accuracy comparisons answer different questions.

\begin{table}[htbp]\centering\small\setlength{\tabcolsep}{3.5pt}
\caption{Fresh graph profile RMSE as a percentage of density. A constant rule predicts the observed edge density for all distances. CV chooses between plain and refined orders by held-out dyad log loss. The final column is the pointwise paired 95\% interval for MCMC minus CV in percentage points.}
\label{tab:matchedalt}\begin{tabular}{rlrrrrrrrc}\toprule
$n$ & Density & $\eta$ & $f$ & Constant & Spectral & Refined & CV & MCMC & MCMC minus CV\\\midrule
256 & Fixed & 0.7 & 0.35 & 13.3 & 19.2 & 34.2 & 19.2 & 7.9 & [-12.3,-10.3] \\
256 & Fixed & 2.2 & 0.35 & 39.9 & 4.8 & 20.4 & 4.8 & 2.9 & [-2.6,-1.2] \\
256 & Fixed & 5.0 & 0.10 & 111.8 & 5.2 & 5.1 & 5.3 & 3.4 & [-3.5,-0.3] \\
256 & Fixed & 5.0 & 0.55 & 55.9 & 10.9 & 13.5 & 10.9 & 2.2 & [-9.3,-8.0] \\
256 & Fixed & 2.2 & 0.10 & 55.3 & 3.5 & 9.7 & 4.6 & 2.6 & [-4.0,-0.6] \\
256 & Falling & 0.7 & 0.35 & 13.3 & 34.3 & 54.7 & 34.3 & 12.2 & [-23.8,-20.2] \\
256 & Falling & 2.2 & 0.35 & 40.0 & 11.2 & 37.5 & 11.2 & 11.5 & [-0.8,+1.5] \\
256 & Falling & 5.0 & 0.10 & 111.8 & 3.4 & 13.9 & 3.4 & 3.1 & [-1.0,+0.4] \\
256 & Falling & 5.0 & 0.55 & 55.9 & 14.3 & 22.3 & 14.3 & 6.9 & [-9.7,-5.4] \\
256 & Falling & 2.2 & 0.10 & 55.3 & 8.3 & 37.1 & 8.3 & 6.6 & [-3.3,-0.1] \\
384 & Fixed & 0.7 & 0.35 & 13.1 & 13.0 & 26.3 & 13.0 & 8.3 & [-8.2,-2.0] \\
384 & Fixed & 2.2 & 0.35 & 39.9 & 3.4 & 10.0 & 3.4 & 2.0 & [-1.7,-1.1] \\
384 & Fixed & 5.0 & 0.10 & 111.7 & 3.4 & 3.8 & 4.0 & 3.4 & [-3.0,+0.9] \\
384 & Fixed & 5.0 & 0.55 & 55.8 & 8.5 & 8.2 & 8.2 & 1.8 & [-7.4,-5.6] \\
384 & Fixed & 2.2 & 0.10 & 55.2 & 2.2 & 5.4 & 2.8 & 1.8 & [-2.1,-0.0] \\
384 & Falling & 0.7 & 0.35 & 13.3 & 30.7 & 49.7 & 30.7 & 11.2 & [-21.8,-17.3] \\
384 & Falling & 2.2 & 0.35 & 39.9 & 9.8 & 33.8 & 9.8 & 6.0 & [-4.5,-3.4] \\
384 & Falling & 5.0 & 0.10 & 111.7 & 2.9 & 9.7 & 5.3 & 3.9 & [-4.3,+2.0] \\
384 & Falling & 5.0 & 0.55 & 55.9 & 12.6 & 20.3 & 12.6 & 5.1 & [-8.8,-6.1] \\
384 & Falling & 2.2 & 0.10 & 55.2 & 6.6 & 28.9 & 6.6 & 4.0 & [-3.9,-1.6] \\
\bottomrule\end{tabular}\end{table}

\begin{table}[htbp]
\centering\small\setlength{\tabcolsep}{3pt}
\caption{Matched posterior means by generating shape. Profile errors are percentages of true density. $\Delta$ is the MCMC minus refined-order difference in percentage points. Intervals use a graph-paired bootstrap and are respectively pointwise or simultaneous across the 20 cells. Wins count graphs with lower MCMC profile error. Pass counts MCMC fits with all scalar $\widehat R\le1.05$.}
\label{tab:matchedcontrasts}
\begin{tabular}{rlrrrrrrrcc}\toprule
$n$ & Density & $\eta$ & $f$ & MCMC & Refined & $\Delta$ & 95\% pointwise & 95\% joint & Wins & Pass\\\midrule
256 & Fixed & 0.7 & 0.35 & 7.93 & 34.23 & -26.30 & [-27.39, -25.31] & [-27.89, -24.70] & 12/12 & 12/12 \\
256 & Fixed & 2.2 & 0.10 & 2.56 & 9.68 & -7.12 & [-8.14, -5.95] & [-8.80, -5.44] & 12/12 & 12/12 \\
256 & Fixed & 2.2 & 0.35 & 2.86 & 20.44 & -17.58 & [-18.97, -15.98] & [-19.88, -15.29] & 12/12 & 12/12 \\
256 & Fixed & 5.0 & 0.10 & 3.38 & 5.14 & -1.76 & [-3.37, -0.32] & [-4.10, +0.58] & 10/12 & 11/12 \\
256 & Fixed & 5.0 & 0.55 & 2.25 & 13.46 & -11.21 & [-12.25, -10.10] & [-12.87, -9.55] & 12/12 & 12/12 \\
256 & Falling & 0.7 & 0.35 & 12.16 & 54.73 & -42.57 & [-43.99, -41.10] & [-44.79, -40.36] & 12/12 & 12/12 \\
256 & Falling & 2.2 & 0.10 & 6.63 & 37.07 & -30.44 & [-31.93, -29.16] & [-32.60, -28.29] & 12/12 & 12/12 \\
256 & Falling & 2.2 & 0.35 & 11.54 & 37.54 & -25.99 & [-27.28, -24.73] & [-27.94, -24.05] & 12/12 & 6/12 \\
256 & Falling & 5.0 & 0.10 & 3.14 & 13.91 & -10.77 & [-11.43, -10.13] & [-11.76, -9.78] & 12/12 & 11/12 \\
256 & Falling & 5.0 & 0.55 & 6.86 & 22.31 & -15.45 & [-17.16, -14.22] & [-17.69, -13.20] & 12/12 & 10/12 \\
384 & Fixed & 0.7 & 0.35 & 8.27 & 26.30 & -18.03 & [-21.31, -15.48] & [-22.53, -13.53] & 8/8 & 6/8 \\
384 & Fixed & 2.2 & 0.10 & 1.76 & 5.43 & -3.67 & [-4.58, -2.52] & [-5.25, -2.09] & 8/8 & 8/8 \\
384 & Fixed & 2.2 & 0.35 & 1.96 & 10.04 & -8.07 & [-9.35, -6.56] & [-10.21, -5.94] & 8/8 & 8/8 \\
384 & Fixed & 5.0 & 0.10 & 3.41 & 3.81 & -0.40 & [-2.74, +1.10] & [-3.27, +2.47] & 6/8 & 6/8 \\
384 & Fixed & 5.0 & 0.55 & 1.76 & 8.24 & -6.48 & [-7.43, -5.53] & [-7.93, -5.03] & 8/8 & 8/8 \\
384 & Falling & 0.7 & 0.35 & 11.21 & 49.71 & -38.50 & [-40.60, -36.58] & [-41.61, -35.39] & 8/8 & 8/8 \\
384 & Falling & 2.2 & 0.10 & 4.01 & 28.92 & -24.91 & [-28.07, -21.21] & [-30.17, -19.65] & 8/8 & 8/8 \\
384 & Falling & 2.2 & 0.35 & 5.98 & 33.78 & -27.80 & [-28.48, -27.27] & [-28.73, -26.87] & 8/8 & 6/8 \\
384 & Falling & 5.0 & 0.10 & 3.90 & 9.70 & -5.79 & [-7.60, -4.35] & [-8.29, -3.29] & 8/8 & 7/8 \\
384 & Falling & 5.0 & 0.55 & 5.07 & 20.26 & -15.18 & [-16.25, -14.16] & [-16.79, -13.57] & 8/8 & 8/8 \\
\bottomrule\end{tabular}
\end{table}

\begin{table}[htbp]\centering\small\setlength{\tabcolsep}{3pt}
\caption{Matched fits at $n=256$ and fixed density (12 graphs per row). Profile and density errors are relative RMSEs in percent. Decay and floor RMSEs use parameter units. Coverage gives marginal 90\% interval hit counts for density/decay/floor, followed by mean widths in these units. Time is median end-to-end single-thread wall seconds.}
\begin{tabular}{rrlrrrrccr}\toprule
$\eta$ & $f$ & Order fit & Profile & $\rho$ & $\eta$ & $f$ & Covered & Width $\rho/\eta/f$ & Seconds \\\midrule
0.7 & 0.35 & MCMC & 7.93 & 1.83 & 1.88 & 0.376 & 8/12/12 & 0.007/6.972/0.807 & 4.992 \\
0.7 & 0.35 & Known & 3.06 & 1.83 & 0.51 & 0.176 & 8/12/12 & 0.007/1.628/0.671 & 0.385 \\
0.7 & 0.35 & Refined & 34.23 & 2.08 & 7.22 & 0.399 & 8/0/0 & 0.007/0.224/0.043 & 0.464 \\
0.7 & 0.35 & Spectral & 19.21 & 1.83 & 0.66 & 0.181 & 8/0/5 & 0.007/0.655/0.330 & 0.338 \\
2.2 & 0.10 & MCMC & 2.56 & 1.74 & 0.20 & 0.055 & 9/11/11 & 0.006/0.654/0.201 & 4.642 \\
2.2 & 0.10 & Known & 2.23 & 1.74 & 0.12 & 0.039 & 9/12/12 & 0.006/0.559/0.170 & 0.295 \\
2.2 & 0.10 & Refined & 9.68 & 1.80 & 1.07 & 0.189 & 9/1/2 & 0.006/0.764/0.141 & 0.355 \\
2.2 & 0.10 & Spectral & 3.48 & 1.72 & 0.08 & 0.045 & 9/12/9 & 0.006/0.442/0.124 & 0.276 \\
2.2 & 0.35 & MCMC & 2.86 & 1.11 & 0.34 & 0.095 & 11/11/11 & 0.007/1.411/0.407 & 4.669 \\
2.2 & 0.35 & Known & 2.23 & 1.11 & 0.31 & 0.084 & 11/10/10 & 0.007/0.895/0.250 & 0.315 \\
2.2 & 0.35 & Refined & 20.44 & 1.11 & 4.17 & 0.296 & 12/0/0 & 0.007/1.614/0.080 & 0.453 \\
2.2 & 0.35 & Spectral & 4.83 & 1.11 & 0.44 & 0.230 & 11/2/1 & 0.007/0.567/0.217 & 0.332 \\
5.0 & 0.10 & MCMC & 3.38 & 1.12 & 0.29 & 0.036 & 10/10/9 & 0.006/0.630/0.071 & 4.265 \\
5.0 & 0.10 & Known & 2.58 & 1.10 & 0.16 & 0.018 & 10/11/10 & 0.006/0.462/0.050 & 0.310 \\
5.0 & 0.10 & Refined & 5.14 & 0.98 & 0.40 & 0.028 & 11/3/6 & 0.006/0.494/0.049 & 0.388 \\
5.0 & 0.10 & Spectral & 5.21 & 1.38 & 0.38 & 0.038 & 10/2/4 & 0.006/0.435/0.047 & 0.295 \\
5.0 & 0.55 & MCMC & 2.25 & 1.21 & 0.27 & 0.020 & 11/12/12 & 0.006/1.250/0.081 & 4.704 \\
5.0 & 0.55 & Known & 2.39 & 1.22 & 0.29 & 0.018 & 11/11/11 & 0.006/0.948/0.076 & 0.319 \\
5.0 & 0.55 & Refined & 13.46 & 1.09 & 2.49 & 0.066 & 11/0/0 & 0.006/0.990/0.056 & 0.379 \\
5.0 & 0.55 & Spectral & 10.90 & 1.24 & 2.01 & 0.216 & 11/0/0 & 0.006/0.715/0.131 & 0.333 \\
\bottomrule\end{tabular}
\end{table}

\begin{table}[htbp]\centering\small\setlength{\tabcolsep}{3pt}
\caption{Matched fits at $n=256$ and decreasing density (12 graphs per row). Profile and density errors are relative RMSEs in percent. Decay and floor RMSEs use parameter units. Coverage gives marginal 90\% interval hit counts for density/decay/floor, followed by mean widths in these units. Time is median end-to-end single-thread wall seconds.}
\begin{tabular}{rrlrrrrccr}\toprule
$\eta$ & $f$ & Order fit & Profile & $\rho$ & $\eta$ & $f$ & Covered & Width $\rho/\eta/f$ & Seconds \\\midrule
0.7 & 0.35 & MCMC & 12.16 & 1.96 & 2.14 & 0.338 & 11/12/12 & 0.005/7.016/0.827 & 3.486 \\
0.7 & 0.35 & Known & 5.32 & 1.96 & 1.12 & 0.242 & 11/11/11 & 0.005/2.779/0.682 & 0.364 \\
0.7 & 0.35 & Refined & 54.73 & 1.69 & 7.23 & 0.274 & 11/0/0 & 0.005/0.221/0.058 & 0.323 \\
0.7 & 0.35 & Spectral & 34.32 & 1.97 & 1.33 & 0.204 & 11/0/2 & 0.005/0.795/0.261 & 0.259 \\
2.2 & 0.10 & MCMC & 6.63 & 1.33 & 0.78 & 0.160 & 12/10/10 & 0.005/1.779/0.353 & 3.720 \\
2.2 & 0.10 & Known & 3.34 & 1.34 & 0.23 & 0.069 & 12/12/12 & 0.005/0.772/0.216 & 0.263 \\
2.2 & 0.10 & Refined & 37.07 & 1.68 & 5.46 & 0.447 & 12/0/0 & 0.005/0.793/0.069 & 0.355 \\
2.2 & 0.10 & Spectral & 8.26 & 1.32 & 0.36 & 0.037 & 12/7/12 & 0.005/0.682/0.173 & 0.262 \\
2.2 & 0.35 & MCMC & 11.54 & 2.02 & 1.57 & 0.163 & 11/12/12 & 0.005/5.517/0.628 & 3.365 \\
2.2 & 0.35 & Known & 2.89 & 2.03 & 0.24 & 0.077 & 11/12/12 & 0.005/1.218/0.374 & 0.268 \\
2.2 & 0.35 & Refined & 37.54 & 2.55 & 5.72 & 0.263 & 8/0/0 & 0.005/0.226/0.056 & 0.356 \\
2.2 & 0.35 & Spectral & 11.24 & 2.01 & 0.22 & 0.188 & 11/11/4 & 0.005/0.827/0.247 & 0.262 \\
5.0 & 0.10 & MCMC & 3.14 & 1.78 & 0.22 & 0.023 & 11/11/11 & 0.005/0.903/0.090 & 3.135 \\
5.0 & 0.10 & Known & 3.14 & 1.77 & 0.19 & 0.018 & 11/11/12 & 0.005/0.681/0.067 & 0.294 \\
5.0 & 0.10 & Refined & 13.91 & 1.79 & 1.04 & 0.053 & 9/0/2 & 0.005/0.782/0.064 & 0.387 \\
5.0 & 0.10 & Spectral & 3.44 & 1.83 & 0.23 & 0.040 & 11/9/5 & 0.005/0.613/0.061 & 0.292 \\
5.0 & 0.55 & MCMC & 6.86 & 1.99 & 1.09 & 0.092 & 10/8/11 & 0.005/3.684/0.310 & 3.823 \\
5.0 & 0.55 & Known & 3.45 & 1.99 & 0.36 & 0.025 & 10/12/11 & 0.005/1.476/0.103 & 0.291 \\
5.0 & 0.55 & Refined & 22.31 & 2.14 & 2.90 & 0.029 & 11/0/6 & 0.005/0.286/0.056 & 0.360 \\
5.0 & 0.55 & Spectral & 14.32 & 1.98 & 2.52 & 0.388 & 10/0/0 & 0.005/0.817/0.214 & 0.281 \\
\bottomrule\end{tabular}
\end{table}

\begin{table}[htbp]\centering\small\setlength{\tabcolsep}{3pt}
\caption{Matched fits at $n=384$ and fixed density (8 graphs per row). Profile and density errors are relative RMSEs in percent. Decay and floor RMSEs use parameter units. Coverage gives marginal 90\% interval hit counts for density/decay/floor, followed by mean widths in these units. Time is median end-to-end single-thread wall seconds.}
\begin{tabular}{rrlrrrrccr}\toprule
$\eta$ & $f$ & Order fit & Profile & $\rho$ & $\eta$ & $f$ & Covered & Width $\rho/\eta/f$ & Seconds \\\midrule
0.7 & 0.35 & MCMC & 8.27 & 0.83 & 2.07 & 0.392 & 8/8/8 & 0.004/6.943/0.782 & 10.339 \\
0.7 & 0.35 & Known & 2.26 & 0.83 & 0.31 & 0.132 & 8/8/8 & 0.004/0.998/0.579 & 0.389 \\
0.7 & 0.35 & Refined & 26.30 & 0.87 & 7.26 & 0.445 & 8/0/0 & 0.004/0.133/0.036 & 0.564 \\
0.7 & 0.35 & Spectral & 13.04 & 0.83 & 0.43 & 0.169 & 8/0/5 & 0.004/0.560/0.341 & 0.361 \\
2.2 & 0.10 & MCMC & 1.76 & 0.93 & 0.11 & 0.030 & 6/7/7 & 0.004/0.448/0.153 & 9.346 \\
2.2 & 0.10 & Known & 1.76 & 0.94 & 0.11 & 0.033 & 6/7/7 & 0.004/0.455/0.134 & 0.335 \\
2.2 & 0.10 & Refined & 5.43 & 1.00 & 0.56 & 0.123 & 6/1/1 & 0.004/0.504/0.113 & 0.470 \\
2.2 & 0.10 & Spectral & 2.19 & 0.90 & 0.11 & 0.056 & 6/7/5 & 0.004/0.348/0.096 & 0.374 \\
2.2 & 0.35 & MCMC & 1.96 & 0.90 & 0.28 & 0.091 & 7/7/7 & 0.004/0.875/0.261 & 9.810 \\
2.2 & 0.35 & Known & 1.73 & 0.90 & 0.23 & 0.078 & 7/7/7 & 0.004/0.633/0.180 & 0.358 \\
2.2 & 0.35 & Refined & 10.04 & 0.93 & 1.80 & 0.201 & 7/0/1 & 0.004/0.836/0.088 & 0.512 \\
2.2 & 0.35 & Spectral & 3.41 & 0.90 & 0.47 & 0.211 & 7/0/0 & 0.004/0.490/0.191 & 0.342 \\
5.0 & 0.10 & MCMC & 3.41 & 0.54 & 0.36 & 0.044 & 8/8/7 & 0.004/0.994/0.117 & 9.300 \\
5.0 & 0.10 & Known & 1.01 & 0.54 & 0.06 & 0.009 & 8/8/7 & 0.004/0.354/0.037 & 0.460 \\
5.0 & 0.10 & Refined & 3.81 & 0.74 & 0.22 & 0.011 & 6/2/6 & 0.004/0.358/0.036 & 0.586 \\
5.0 & 0.10 & Spectral & 3.37 & 0.49 & 0.29 & 0.031 & 8/0/0 & 0.004/0.342/0.035 & 0.484 \\
5.0 & 0.55 & MCMC & 1.76 & 0.79 & 0.20 & 0.010 & 7/8/8 & 0.004/0.745/0.050 & 8.955 \\
5.0 & 0.55 & Known & 1.61 & 0.79 & 0.18 & 0.013 & 7/7/8 & 0.004/0.658/0.057 & 0.360 \\
5.0 & 0.55 & Refined & 8.24 & 0.74 & 1.44 & 0.044 & 6/0/0 & 0.004/0.826/0.051 & 0.498 \\
5.0 & 0.55 & Spectral & 8.52 & 0.82 & 1.60 & 0.146 & 7/0/0 & 0.004/0.537/0.079 & 0.401 \\
\bottomrule\end{tabular}
\end{table}

\begin{table}[htbp]\centering\small\setlength{\tabcolsep}{3pt}
\caption{Matched fits at $n=384$ and decreasing density (8 graphs per row). Profile and density errors are relative RMSEs in percent. Decay and floor RMSEs use parameter units. Coverage gives marginal 90\% interval hit counts for density/decay/floor, followed by mean widths in these units. Time is median end-to-end single-thread wall seconds.}
\begin{tabular}{rrlrrrrccr}\toprule
$\eta$ & $f$ & Order fit & Profile & $\rho$ & $\eta$ & $f$ & Covered & Width $\rho/\eta/f$ & Seconds \\\midrule
0.7 & 0.35 & MCMC & 11.21 & 1.92 & 2.10 & 0.356 & 6/8/8 & 0.003/7.037/0.808 & 6.382 \\
0.7 & 0.35 & Known & 3.92 & 1.92 & 0.83 & 0.240 & 6/7/7 & 0.003/2.092/0.642 & 0.428 \\
0.7 & 0.35 & Refined & 49.71 & 2.15 & 7.25 & 0.310 & 5/0/0 & 0.003/0.143/0.048 & 0.437 \\
0.7 & 0.35 & Spectral & 30.69 & 1.91 & 1.11 & 0.205 & 6/0/1 & 0.003/0.666/0.254 & 0.308 \\
2.2 & 0.10 & MCMC & 4.01 & 1.34 & 0.46 & 0.105 & 8/7/7 & 0.003/1.076/0.266 & 5.766 \\
2.2 & 0.10 & Known & 2.39 & 1.34 & 0.19 & 0.055 & 8/7/7 & 0.003/0.606/0.178 & 0.350 \\
2.2 & 0.10 & Refined & 28.92 & 1.47 & 4.23 & 0.401 & 8/0/0 & 0.003/1.074/0.081 & 0.481 \\
2.2 & 0.10 & Spectral & 6.64 & 1.32 & 0.23 & 0.039 & 8/6/8 & 0.003/0.518/0.135 & 0.360 \\
2.2 & 0.35 & MCMC & 5.98 & 1.45 & 0.45 & 0.055 & 6/8/8 & 0.003/2.704/0.526 & 5.858 \\
2.2 & 0.35 & Known & 2.80 & 1.45 & 0.23 & 0.071 & 6/8/7 & 0.003/0.999/0.258 & 0.329 \\
2.2 & 0.35 & Refined & 33.78 & 1.72 & 5.74 & 0.285 & 6/0/0 & 0.003/0.193/0.048 & 0.447 \\
2.2 & 0.35 & Spectral & 9.84 & 1.44 & 0.21 & 0.216 & 6/7/0 & 0.003/0.637/0.210 & 0.327 \\
5.0 & 0.10 & MCMC & 3.90 & 1.32 & 0.34 & 0.037 & 7/8/7 & 0.003/0.837/0.087 & 5.267 \\
5.0 & 0.10 & Known & 2.52 & 1.33 & 0.11 & 0.016 & 7/8/8 & 0.003/0.527/0.053 & 0.333 \\
5.0 & 0.10 & Refined & 9.70 & 1.20 & 0.75 & 0.041 & 8/0/3 & 0.003/0.583/0.052 & 0.412 \\
5.0 & 0.10 & Spectral & 2.92 & 1.40 & 0.20 & 0.033 & 7/6/3 & 0.003/0.494/0.048 & 0.313 \\
5.0 & 0.55 & MCMC & 5.07 & 2.04 & 0.65 & 0.037 & 7/8/8 & 0.003/2.214/0.137 & 5.460 \\
5.0 & 0.55 & Known & 3.46 & 2.04 & 0.30 & 0.022 & 7/8/8 & 0.003/1.088/0.080 & 0.316 \\
5.0 & 0.55 & Refined & 20.26 & 2.06 & 2.92 & 0.041 & 7/0/2 & 0.003/0.228/0.049 & 0.411 \\
5.0 & 0.55 & Spectral & 12.57 & 2.04 & 2.24 & 0.306 & 7/0/0 & 0.003/0.717/0.157 & 0.321 \\
\bottomrule\end{tabular}
\end{table}

\paragraph{Decisions from the inferred connection rule.}
The following experiment scores nominations against fresh, independently redrawn graphs conditional on the same underlying ring and parameters. Each method nominates 100 dyads absent from the first graph. Five independent redraws reduce evaluation noise. We average within the original graph before graph-level resampling, so redraws do not increase the number of independent rings. Expected utility computed from the generating probabilities supplies an additional check. At $\eta=.7,f=.35$ the expected advantage over refinement was near zero in all four size/density cells. This is a fixed-ring simulation, and does not assume the same dynamics for the observed archives.
\paragraph{Forecasting new edges from a single observed adjacency.}
For each of the 200 graphs, we nominated exactly 100 previously absent unordered pairs. We simulated five new adjacencies with the same latent ring and edge probabilities, drawing each independently conditional on that ring. A hit is an edge present at a nominated pair in a new observation. MCMC ranked pairs by averaging their connection probabilities over 400 joint ring and parameter draws. Fixed-order methods ranked by inferred distance. The same random permutation broke all score ties within each graph. Known order is supplied only to the reference. The uniform policy's score averages over all eligible pairs. Expected hits sum the generating probabilities at the nominations, whereas verified hits count realized edges in the new draws. We weighted the 20 cells equally and resampled whole graphs within each cell for paired intervals. The five repeats reduce outcome noise on each graph. This design assumes a persistent connection law between observations.
\begin{table}[htbp]\centering\small
\caption{New edges found per 100 investigations on independent simulated repeat observations. Differences and 95\% pointwise intervals compare MCMC with the row method.}\label{tab:matchedforecast}
\begin{tabular}{lrrc}\toprule
Ranking & Expected hits & Verified hits & Additional verified hits with MCMC \\\midrule
Known order & 29.91 & 30.00 & -5.38 [-5.73, -5.04] \\
Integrated MCMC & 24.73 & 24.61 & --- \\
Refined order & 23.12 & 23.21 & +1.41 [+1.04, +1.76] \\
Spectral order & 22.55 & 22.35 & +2.27 [+1.96, +2.57] \\
Resource allocation & 20.21 & 20.16 & +4.45 [+4.11, +4.80] \\
Common neighbors & 20.20 & 20.12 & +4.49 [+4.13, +4.84] \\
Degree-weighted three-hop paths & 18.15 & 18.26 & +6.35 [+6.00, +6.70] \\
Uniform & 10.90 & 10.89 & +13.72 [+13.47, +13.97] \\
\bottomrule\end{tabular}\end{table}

\paragraph{Allocating a limited MCMC budget.}
Before examining comparative fit errors, we split the 200 graphs by replicate parity within each generating cell. On the 100 development graphs we selected a rule using only observed density and transitivity divided by observed density. We minimized mean squared relative profile error subject to sending at most half the development graphs to MCMC. The alternatives were thresholds on transitivity at development quintiles, optionally restricted to either side of the median development density, along with a density split alone or a single method. The default fit conditioned on the likelihood-refined spectral order. The selected rule sent graphs with observed density at most .1191 to MCMC.

On 100 held-out graphs from the same designs this rule referred 50 and obtained 13.40\% relative profile RMSE at 2.44 wall seconds per graph on average, including the feature calculation. Always running MCMC gave 6.13\% at 5.51 seconds. Always conditioning on the refined order gave 27.24\% at .43 seconds. Plain spectral conditioning achieved 13.77\% at .32 seconds. The paired 95\% graph-bootstrap interval for the referral rule's error minus the plain spectral error was $[-.76,.01]$ percentage points. Conditioning on the validation-selected order likewise gave 13.78\% error at 1.05 seconds, with a paired difference interval of $[-.77,.01]$ percentage points. Thus much of the apparent gain over always refining was accessible to a cheaper competitor. The thresholds were tested on fresh graphs at the same parameter settings, and deployment costs were unmeasured.

\subsection{Which four observed links should be inspected?}
\label{app:shortcut-audit}
An auditor receives one final graph and knows that a radius-one backbone was preserved. An inspection reveals whether an observed edge was added after the original ring was laid down. We generated 128 independent test graphs per combination of $n\in\{16,20\}$ and expected added degree $c\in\{1,2.5\}$, using independent shortcut probability $c/(n-3)$ per eligible dyad. All observed links were eligible for inspection. We chose the four links simultaneously and counted true additions discovered using only their hidden generation labels for scoring. We scored every test graph, even if it had fewer than four additions.

Conditional on the graph, every compatible undirected Hamiltonian cycle receives the same posterior mass. Each such cycle designates exactly $E-n$ additions among the same number of eligible pairs. If $N$ is the number of compatible cycles and $N_e$ counts those containing edge $e$, the probability that $e$ was added is $1-N_e/N$. Summing these probabilities over any four nominations gives their posterior expected number of discoveries. Choosing the four largest probabilities maximizes this expectation and does not require the shortcut rate. For computation, a subset dynamic program counts paths from a fixed root by their visited vertex set and last vertex. Joining a path to the reverse of a complementary path gives each edge's cycle count. We compared the counts with exhaustive cycle enumeration on ten independent eight-vertex graphs. The method uses $O(n2^n)$ storage and $O(n^2 2^n)$ time.

We compared random inspection, three individual graph features, a single uniformly drawn compatible ring, a gradient-boosted classifier of shortcut status, and two ways to help the classifier. Its training data were 128 additional independent graphs per setting, 512 in total. Inputs were endpoint degrees, degree product, shared-neighbor count, resource allocation, Jaccard similarity, shortest alternative path, edge betweenness, and length-three path count. One comparator gave priority to all edges logically excluded from the backbone by propagating degree-two constraints. The strongest comparator gave priority to every edge outside all compatible cycles, then used the same classifier among the remaining links. It therefore enjoyed the same exact feasibility information as the posterior method. Ties at the fourth nomination received their expected utility under uniform tie breaking. For the single-ring rule, we also averaged over a uniform draw of that single ring and uniform selection from its designated additions. Ground truth was inaccessible at nomination time.

\begin{table}[htbp]
\centering
\caption{Mean true shortcuts discovered with four inspections. Each cell has 128 independent test graphs. The last row equally weights the four cells.}
\label{tab:shortcut-audit}
\small
\begin{tabular}{rr rrrrr}
\toprule
$n$ & $c$ & Random & Single ring & Learned & Feasibility + learned & Exact posterior \\
\midrule
16 & 1.0 & 1.30 & 3.26 & 2.99 & 3.63 & 3.78 \\
16 & 2.5 & 2.22 & 2.68 & 3.26 & 3.34 & 3.55 \\
20 & 1.0 & 1.31 & 3.30 & 3.11 & 3.80 & 3.87 \\
20 & 2.5 & 2.22 & 2.69 & 3.33 & 3.39 & 3.61 \\
\midrule
\multicolumn{2}{l}{Overall} & 1.76 & 2.98 & 3.17 & 3.54 & 3.71 \\
\bottomrule
\end{tabular}
\end{table}

The exact rule gained .166 true shortcuts per four inspections over the feasibility-assisted classifier (paired 95\% graph-bootstrap interval [.109,.226]). This represents 41 additional discoveries per 1,000 inspections (interval 27--57). The mean number of inspections spent on original edges fell from .460 to .294 per graph, a 36.0\% reduction (25.7--45.4\%). The classifier alone found 3.17 shortcuts per four, and degree propagation followed by the classifier found 3.39. Across the 512 graphs the exact support alone certified 1,418 of 8,158 actual additions, compared with 842 certified by the local degree rule. These certificates follow from the assumed preserved ring and complete observation. Ten thousand bootstrap replicates resampled whole graphs within each cell and paired methods on the same resample. Median single-thread elapsed time for exact counting was .83 milliseconds at $n=16$ and 43.5 milliseconds at $n=20$. Computing features and applying the trained classifier took 1.80 and 2.70 milliseconds. The feasibility-assisted classifier requires both computations. These results measure inspection utility under a simulated, known formation mechanism. The computational cost grows exponentially with graph size.

\paragraph{Can the inspection rule work on larger graphs?}
A further 256 independent test graphs crossed $n=64,128$ with the same two expected added degrees, using 64 additional training graphs per cell. The simultaneous inspection budget was $n/4$. We counted cycles by branching at the vertex with the fewest choices of remaining neighbors, repeatedly enforcing the two required incidences at each vertex and rejecting premature subtours. We set a cap of 5,000 search states before examining this panel. On a completed search, we used exact edge marginals. On an incomplete search, we discarded partial counts and applied degree propagation followed by the classifier. The feasibility-assisted comparator used all globally certain additions on completion and the same fallback otherwise. All 256 graphs enter the results. Counts and edge marginals matched independent subset dynamic programming on 30 smaller test graphs.

\begin{table}[htbp]
\centering
\small
\caption{Out-of-sample true additions discovered at the fixed inspection budget. Complete is the number of graphs on which the capped search enumerated every compatible ring. The final column includes the common fallback for all incomplete searches.}
\label{tab:large-shortcut-audit}
\begin{tabular}{rrrrrrrr}
\toprule
$n$ & $c$ & Budget & Complete & Learned & Local + learned & Feasibility + learned & Posterior rule \\
\midrule
64 & 1.0 & 16 & 62/64 & 11.83 & 14.34 & 15.02 & 15.49 \\
64 & 2.5 & 16 & 0/64 & 13.00 & 13.13 & 13.13 & 13.13 \\
128 & 1.0 & 32 & 48/64 & 24.40 & 28.77 & 29.69 & 30.30 \\
128 & 2.5 & 32 & 0/64 & 26.27 & 26.59 & 26.59 & 26.59 \\
\bottomrule
\end{tabular}
\end{table}

At $n=128,c=1$, the posterior rule found 5.90 additional true shortcuts per 32 inspections compared with the unaided classifier (pointwise paired graph-bootstrap 95\% interval 5.35--6.44). Relative to the comparator supplied with feasibility certificates, the gain was .61 (.32--.93). At $n=64,c=1$ the corresponding gains were 3.66 (3.31--4.01) and .48 (.26--.71) per 16. Median search times for $c=1$ were .23 and 2.45 milliseconds respectively at 64 and 128 vertices. At $c=2.5$ all 128 searches reached the cap and the rules made identical choices after applying their common fallback. Median search times rose to 7.34 and 15.99 milliseconds. Computing classifier inputs and applying the classifier added medians of 16.50 and 71.35 milliseconds. This panel identifies an inspection benefit at low added degree together with the point at which the chosen computation stopped furnishing a posterior ranking.

\subsection{Inspecting Links When Cycle Enumeration Exhausts Its Budget}
\label{app:degree-audit}
With a preserved width-one backbone and a uniform prior on circular order, the posterior is uniform on the Hamiltonian cycles in the observed graph. Each vertex belongs to two original edges. We use sum-product updates \citep{kschischang2001ring} for this degree condition to continue scoring candidate shortcuts when the 5,000-branch search fails to finish. We first propagate forced and excluded edges until no further degree implication is available. If vertex $i$ has $b_i$ forced incident edges, its remaining demand is $k_i=2-b_i$. For every uncertain incident edge $e$, the sum-product update sends odds
\[
 m_{i\to e} =
 \frac{[z^{k_i-1}]\prod_{a\ni i,\,a\ne e}(1+z\,m_{j(a)\to a})}
      {[z^{k_i}]\prod_{a\ni i,\,a\ne e}(1+z\,m_{j(a)\to a})},
\]
where $j(a)$ is the other endpoint of $a$. The estimated shortcut probability of $e=ij$ is $(1+m_{i\to e}m_{j\to e})^{-1}$. Start at unit odds, clip the log update to $[-25,25]$ and average it with the previous log message using equal weights. Stop at 120 iterations or a maximum log-message change below $10^{-8}$. Exact completion takes precedence over the approximation. A spanning degree-two subgraph may contain several cycles, and on a graph with loops these messages need not give the degree-constrained marginals exactly. Against exact Hamiltonian-cycle enumeration on 160 independent small graphs ($n=12,16$, both densities), mean absolute errors of the approximate edge probabilities ranged from .032 to .049 across the four designs. Compared on the same graphs, every certificate from degree propagation agreed with exact enumeration.

We froze the new rule before generating 96 fresh test graphs per design. Each graph has a uniform cycle and independent nonbackbone edges with probability $c/(n-3)$. Each classifier was trained on 64 independent graphs per design. Test-time methods see the adjacency matrix. Planted labels are reserved for scoring after all $n/4$ inspections are selected. The certificate-assisted classifier uses the nine graph features in Appendix~\ref{app:shortcut-audit}. The stronger classifier also receives forced-edge indicators, residual demands, uncertain degrees and the ratios of demand to uncertain degree at both endpoints. All classifiers share the same proved exclusions and forced edges as the ranking rule. A third classifier additionally receives the message-based probability on each edge. All methods use fractional expected credit for ties at the budget. The intervals resample paired graphs 10,000 times within each design.

\begin{table}[htbp]
\centering\small
\caption{Shortcut discoveries per $n/4$ inspections, averaged over 96 independent graphs per row. The three classifier columns successively add the search certificates to a trained graph-feature classifier, residual degree features, and our message score. The interval compares the exact-or-message rule with the residual-degree classifier. Time is median single-thread elapsed search plus message computation when search was incomplete.}
\label{tab:degree-audit}
\resizebox{\linewidth}{!}{\begin{tabular}{rr r r rrr r r}
\toprule
$n$ & $c$ & Exact completions & Exact or messages & Certificates & + Degrees & + Messages & Gain (95\% interval) & ms \\
\midrule
128 & 1.0 & 75/96 & 31.36 & 30.21 & 30.55 & 31.25 & .81 (.55, 1.09) & 1.2 \\
128 & 2.5 & 0/96 & 28.90 & 27.00 & 27.90 & 28.84 & .99 (.64, 1.36) & 15.0 \\
256 & 1.0 & 18/96 & 62.28 & 59.40 & 60.33 & 62.08 & 1.95 (1.56, 2.38) & 28.6 \\
256 & 2.5 & 0/96 & 57.82 & 54.08 & 55.87 & 57.52 & 1.95 (1.43, 2.49) & 31.6 \\
\bottomrule
\end{tabular}}
\end{table}

At the higher shortcut density, the message rule cut inspections of original edges by 24.2\% at 128 vertices (paired 95\% interval 16.2--31.7\%) and 24.0\% at 256 vertices (18.2--29.6\%) relative to the classifier with degree features. Adding the message score to the classifier narrowed the difference to .06 ($-.16$ to .28) and .31 (.06 to .55) discoveries, respectively. These comparisons attribute much of the gain to information in the fractional edge scores. The decision concerns distinguishing added from original edges in a simulated preserved ring with known width one.

\subsection{An inspection lottery with a graph-specific yield guarantee}
\label{app:protectedyield}
An auditor of a complete width-one addition graph can protect against uncertainty about the starting ring. The target here is the smallest expected number of shortcuts found over all compatible rings. Expectation is over the auditor's random nominations, conditional on the observed graph and the actual ring. A graph may have few individually certain shortcuts while guaranteeing many discoveries jointly, because at most two edges incident on a vertex can belong to its starting ring.

First take any available certified shortcuts, up to the inspection budget. Suppose this leaves $k$ nominations among the uncertain edges $U$. Remove edges already certified as original, and let $r_i$ be the remaining backbone degree at vertex $i$. Write $A_U$ for the vertex--edge incidence matrix of $U$. For every compatible ring, its vector $x$ of original-edge indicators lies in
\[
  \mathcal X=\{x\in[0,1]^{|U|}: A_Ux=r\}.
\]
If the budget exceeds the number of uncertain edges, select them all and fill the remaining slots with known original edges. For the residual problem assume $k\le |U|$.

\begin{proposition}[Protected inspection yield]\label{prop:protectedyield}
For marginal nomination probabilities $s\in[0,1]^{|U|}$ with $\sum_es_e=k$, and any $y\in\mathbb R^n$, every compatible ring gives expected residual discoveries at least
\[
  k-r^\top y-\sum_{e=ij\in U}(s_e-y_i-y_j)_+.
\]
The largest such certificate over all size-$k$ lotteries is the solution of a linear program with $O(n+|U|)$ variables and constraints, and admits a polynomial-time algorithm for rational data.
\end{proposition}
\begin{proof}
A ring with indicator $x$ contributes $s^\top x$ expected original edges. Subtract and add $y^\top A_Ux$ and bound each remaining term by its positive part using $0\le x_e\le1$. For fixed $s$, minimizing this upper bound over $y$ is precisely the dual of $\max_{x\in\mathcal X}s^\top x$. Minimize the joint objective $r^\top y+\sum_e z_e$ subject to $0\le s\le1$, $\sum_e s_e=k$, $z_e\ge0$, and $y_i+y_j+z_e\ge s_e$ for $e=ij$. Every such $s$ can be implemented with exactly $k$ distinct nominations: partition $[0,k)$ into consecutive half-open intervals of lengths $s_e$, draw $V$ uniformly on $[0,1)$, and select the intervals containing $V,V+1,\ldots,V+k-1$. Each interval is selected with its specified probability. The fractional set $\mathcal X$ can strictly contain the convex hull of compatible rings, so its optimal bound can be conservative for a given graph.
\end{proof}

All competing policies use the same forced assignments from degree propagation, rejection of premature cycles, or completed search within 1,000 nodes, and receive the same per-policy certificate. Among allocations attaining the optimal linear-program value to solver tolerance $10^{-7}$, we maximize the degree-based belief-propagation score. We round nomination probabilities to multiples of $2^{-16}$ preserving their sum, round the dual vector to the same grid, and evaluate the displayed bound in integer arithmetic. The certificate for the implemented lottery therefore requires no assumption about solver accuracy. A direct heuristic selects stars with the most still-available edges per unit of residual backbone degree. Another baseline nominates uniformly from the top $t$ edges ranked by belief propagation, choosing $t$ by the same certificate from seven specified shortlist sizes between $k$ and $|U|$.

\begin{table}[htbp]\centering\small
\caption{Simultaneous nominations on 64 fresh width-one graphs per intensity, $n=128$. Each row reports the mean graph-specific lower bound, then the expected discoveries against the planted cycle, out of 32 inspections.}\label{tab:protectedyield}
\begin{tabular}{lrrrr}\toprule
&\multicolumn{2}{c}{$c=1$}&\multicolumn{2}{c}{$c=2.5$}\\
Policy & Bound & Planted & Bound & Planted\\\midrule
Degree-based ranking &29.61&31.27&18.57&28.73\\
Certificate-selected shortlist &29.91&30.98&22.28&26.43\\
Greedy stars &29.69&30.06&25.81&26.52\\
Optimized lottery &30.75&30.94&27.00&27.20\\\bottomrule
\end{tabular}
\end{table}
At $c=2.5$, the optimized lottery raised the guaranteed yield by 8.42 discoveries against the degree ranking (paired 95\% graph bootstrap interval 7.96--8.89). Against greedy stars, which directly target protection, the gain was 1.18 (1.02--1.35), with .69 more expected actual discoveries (.52--.86). The degree ranking achieved 1.53 more actual discoveries than the lottery (1.22--1.85). The optimized lottery's median computation time for its two optimization steps and final certificate was .025 seconds at $c=2.5$, after .006 seconds of shared preprocessing. All intervals are pointwise across 10,000 paired graph resamples. Small-graph checks enumerated every compatible starting ring at eight vertices for 64 policy--graph pairs and verified the bound on each ring.

We also tested whether a loose relaxation alone could explain the protection gain at $c=2.5$. For each of the four rules on all 64 graphs, we sought a compatible ring maximizing expected nominations of original edges. We solved binary degree constraints and added cuts for disjoint subtours, accepting a witness only after checking in integer arithmetic that its 128 edges formed a single cycle. All 256 cases supplied a witness. Each witness gives an upper bound on the rule's true worst-case yield; optimality of the auxiliary search is unnecessary. The mean worst-case yields thus lie in $[18.5703,18.6563]$ for degree ranking and $[26.99508,26.99510]$ for the optimized lottery. For greedy stars the upper and lower bounds coincide at $25.8125$. The protection gain against degree ranking is at least 8.33 discoveries per 32 inspections on this panel.

A further deterministic comparison reused the optimized lottery itself. On each high-intensity graph we evaluated every distinct slate generated by its systematic sampler, together with the degree ranking and greedy stars, and selected the largest certificate. The resulting average certificate was 26.36, compared with 27.00 for retaining the lottery (difference .64, paired 95\% interval .51--.77). This exploratory comparison does not enumerate every deterministic slate.

\subsection{Using labels as inspections proceed}\label{app:sequentialinspection}
For a separate prospective design we generated 64 fresh 128-vertex width-one graphs at each expected added degree $c=1$ and $2.5$. Each of 32 inspections revealed whether the selected edge belonged to the starting cycle. Each policy received only the outcomes of its own previous inspections. All shared the same initial classifier, trained on 64 separate graphs per setting, and the same method for obtaining feasibility certificates from the adjacency and previous outcomes. For a history of revealed labels the posterior is uniform on compatible cycles obeying them. A completed enumeration therefore gives the exact next-step discovery probabilities, and selecting a certified shortcut is always correct. Maximizing the next-step probability makes no claim to maximize cumulative utility under future feedback.

Each policy prioritized uninspected edges known to be outside all compatible cycles. We propagated residual degree and premature-subtour constraints and allowed 1,000 depth-first search nodes for exact counting. When that search reached its limit, the cycle policy expanded every feasible child at a depth and uniformly retained up to 128 states without replacement before advancing. Finished cycles remained absorbing. Approximate scores combine the surviving cycle fractions with four classifier pseudocounts. We retained only sampled cycles consistent with each new label and refitted when fewer than 32 remained. An edge absent from a sampled subset received no certificate from its absence. The matched classifier ranked ambiguous edges using its initial features. A third policy used damped sum--product messages enforcing the residual vertex degrees; the degree approximation omits the requirement that the selected edges form one cycle. The classifier and degree rule received all certificates from the same search routines on their respective histories. Exhaustive checks on six- and eight-vertex graphs verified 128 conditional posteriors.

At $c=1$, the cycle, degree and classifier policies found 31.64, 31.56 and 31.02 shortcuts per 32 inspections. The cycle policy's gain over the classifier was .63 (paired 95\% graph bootstrap interval .41--.86); its gain over the degree approximation was .08 ($-.06$--.22). At $c=2.5$, the degree approximation led with 29.50 discoveries, compared with 28.67 for the cycle policy and 27.63 for the classifier. Its advantage was .83 over the cycle policy (.56--1.09) and 1.88 over the classifier (1.55--2.20). For the degree rule, conditioning on inspection outcomes also gained .86 discoveries (.59--1.14) over committing to its initial nominations. The three policies' median times for sequential decisions at $c=2.5$ were .28, .27 and .36 seconds respectively, in addition to .06 seconds for the shared classifier features and initial predictions. The shared search costs are included in these timings. All graphwise comparisons used 10,000 paired bootstrap resamples.

\subsection{Retrieving omitted links in observed networks}
\label{app:observed}
We independently removed each recorded edge with probability $.25$ in each of 32 random masks of four public graphs: the Zachary karate club, Florentine family marriages, Doubtful Sound dolphin associations, and 2000 US college football games \citep{zacharyring,padgettring,lusseauring,girvanring}. We used binary adjacencies and retained isolates. Each method named ten distinct unobserved dyads per mask. We counted how many were recorded links withheld for evaluation. All fits received randomly relabeled training edges. No team conferences, animal groups, club labels, or family attributes entered the rankings.

For an underlying probability $q$, training edges have probability $.75q$. Among absent training dyads the conditional probability of a withheld edge is $.25q/(1-.75q)$. We integrated this probability over 400 joint order and parameter draws under the thinning-adjusted likelihood and the same prior as the simulation. Four chains used 1,000 warm-up and 2,400 sampling sweeps each. Ranking baselines received the same training graph. They used degree product, common neighbors, resource allocation, Katz paths, four leading adjacency eigenvectors, the spectral ring order, or smoothed edge densities between Louvain communities. The same independent priorities resolved ties for all methods. In the table, each entry counts recorded ties retrieved per ten inspections, averaged over masks.
\begin{center}\small\setlength{\tabcolsep}{4pt}
\begin{tabular}{lrrrrrrrrr}
\toprule
Network & MCMC & Spectral ring & Common neighbors & Resource alloc. & Katz & Degree & Blocks & Rank four & Random\\
\midrule
Karate club &1.09&.53&1.88&2.31&2.41&1.47&1.25&2.53&.47\\
Florentine &.62&.84&.72&.69&.59&.34&.59&.62&.50\\
Dolphins &2.62&.50&2.66&2.62&2.75&.47&.94&3.81&.19\\
Football &7.47&1.41&4.81&4.34&4.38&.00&9.41&3.12&.16\\
\bottomrule
\end{tabular}\end{center}
Community structure predicts football games especially well. MCMC improved on the simple spectral ring in three archives. Each archive had a higher-scoring alternative among the competitors. The 32 masks measure variation in which recorded edges are missing, conditional on a single network. The experiment provides no ground-truth latent order or rewiring history.

As a computational check we reran all 128 masks with fresh sampling seeds, 5,000 warm-up and 12,000 retained sweeps per chain. The masks and other scores were identical. The initial parameter diagnostic passed on 3 of 32 football masks; the longer budget passed on 2/32 and changed mean retrieval there from 7.47 to 7.16. Football results therefore describe these finite-budget algorithms. The corresponding longer-run means were 2.59 for dolphins, 1.31 for karate, and .72 for Florentine marriages. All conclusions about the best competitor persisted.

\paragraph{Can validation identify when to add the ring posterior?}
We used 32 new masks of each of the same four networks. In each mask we withheld 25\% of positive edges independently, retained isolates and ranked all unobserved dyads. The first selector chose among ten structural scores and their 45 equal-weight pairwise mixtures. The scores were resource allocation, common neighbors, Katz, degree product, Jaccard, rank-two, rank-four and rank-eight adjacency reconstructions, spectral circular distance and Louvain block rates. Each score was converted to fractional ranks on eligible dyads. We selected the rule that retrieved the most links across four additional masks generated exclusively from the observed training edges. A second selector used the same fitted rule and validation edges to choose the weight on the ring posterior from $0,.25,.5,.75,1$. Ties favored the smaller weight. Inner fits used retention probability $.75^2$, two chains and 160 warm-up plus 400 retained sweeps per chain. The outer posterior used $.75$, four chains and the original budget. All selections preceded scoring on the outer mask.

\begin{center}\small
\begin{tabular}{lrrrrl}
\toprule
Network & Structural selector & With posterior & Posterior alone & Best single & Single rule\\
\midrule
Karate club & 2.50 & 2.50 & 1.16 & 3.19 & Rank two\\
Florentine marriages & .53 & .56 & 1.03 & .91 & Rank eight\\
Dolphins & 2.84 & 2.88 & 2.72 & 3.75 & Rank four\\
College football & 7.16 & 7.25 & 7.63 & 9.22 & Blocks\\
\bottomrule
\end{tabular}
\end{center}
Entries give recorded links retrieved per ten inspections. The best single structural rule is identified retrospectively for each archive. Across 128 fresh masks, validation assigned the posterior positive weight on 23. With equally weighted archives the mean gain was $.039$ links (paired 95\% mask-bootstrap interval $[-.047,.133]$). The median elapsed time rose from $.037$ to $.087$ seconds. The posterior alone had the highest mean in the Florentine archive, by $.125$ discoveries over rank eight (descriptive paired interval $[-.16,.41]$). The three other archives favored a structural score. The intervals condition on the four networks and describe variation across new masks.

\paragraph{Independent confirmation in the Florentine archive.}
The lead on 32 masks prompted a separate test. We froze the same procedure and scored the posterior and eleven controls on 2,048 additional masks of this 15-vertex network. The posterior retrieved $.711$ links per ten inspections, ahead of the structural selector ($.557$) and the spectral order ($.640$). Rank-two and rank-eight adjacency fits retrieved $.797$ and $.793$. Against rank two the difference was $-.086$ (simultaneous 95\% interval $[-.140,-.033]$). We formed intervals from 10,000 shared mask bootstraps using the maximum absolute standardized deviation across the eleven comparisons. The initial advantage over the best fixed structural score did not replicate.

\subsection{Physical service rings in observed metro networks}
\label{app:metro}
We used all 62 city networks in the East Asian metro archive \citep{chengmetro,chengmetrothesis}. We retained each distinct service line that formed one simple cycle of 12--100 stations. Ten lines in nine cities qualified, with 18--45 stations. For each line we kept its stations and joined two whenever they could be connected on a single recorded route without encountering another selected station on the way. A path can include stations outside the selected line. This definition produced 2--10 connections outside the designated circular route per graph. Restricting the graph to physically consecutive stations instead left ten pure cycles. The recorded line membership supplies a ground-truth distinction between on-ring and off-ring connections. It supplies no historical order of construction.

\paragraph{Which observed connections lie outside the designated loop?}
The fit received the adjacency on randomly relabeled stations, without service labels and the width of one. In all ten graphs, degree constraints and search identified a unique compatible Hamiltonian cycle, which agreed exactly with the independent service labels. This identifies all 68 off-ring connections. With four inspections per line the exact method found the maximum attainable 38, including the two available on the Harbin line. A gradient-boosted classifier trained on independent simulated graphs found 26.5, averaging random tie breaks. Giving that classifier the same exclusion and inclusion certificates yielded 38. Degree-constrained messages also found 38. Thus the practical gain on complete metro records comes entirely from the constraint that the designated line visits every station once.

\paragraph{Which missing connections should be checked?}
We first applied the existing smooth-ring analysis to 24 random masks per line, each independently hiding a quarter of recorded connections in expectation. The smooth sampler retrieved .05 missing connections per ten nominations, compared with 1.39 for a rule prioritizing pairs of stations whose observed degrees fell below two. We subsequently froze a comparison of the thinned preserved-ring likelihood on 32 fresh masks per line. The vertex labels, masks and sampling seeds changed. Each fit used only the observed binary graph, the masking probability and the assumed model. Each method nominated ten previously unobserved pairs. Results give equal weight to cities, then to their lines.

Let $F$ be the candidate backbone, $s=|F\cap E_{\rm train}|$, $m=|E_{\rm train}|$, and $a=.75$. For a preserved ring or a spanning simple degree-two graph, $|F|=n$. With a uniform prior on $q$ and $t=aq$, the marginal likelihood of the training graph given $F$ equals
\[
 a^{s}(1-a)^{n-s}a^{-1}\int_0^a t^{m-s}(1-t)^{M-n-m+s}\,dt .
\]
An absent pair in $F$ is certainly a withheld edge. Outside $F$ its conditional probability of being withheld is $(1-a)t/[a(1-t)]$. We integrate this probability with the corresponding truncated beta conditional, then average over sampled backbones. One comparator imposes a uniform prior over all simple spanning degree-two graphs, allowing several cycles. Another uses a single connected cycle of highest marginal likelihood encountered by the same search. Both posterior samplers use two independent six-temperature ladders with $n$ symmetric two-edge proposals per sweep, replica exchange, 2,000 warm-up sweeps and 4,000 retained sweeps per ladder. We retain 200 predictive evaluations per ladder. On a seven-node check, enumerating all 360 cycles or all 465 spanning degree-two graphs gave maximum absolute discrepancies .0075 and .0178, respectively, against the mean over ten independent runs among absent pairs.

\begin{center}\small
\begin{tabular}{lrr}
\toprule
Ranking on the 320 fresh masks & Hits per ten & Gain from the single-cycle posterior (95\% interval)\\
\midrule
Single-cycle posterior & 1.470 & ---\\
Multiple cycles allowed & 1.417 & $.054\;[-.031,.139]$\\
Endpoint degree deficits & 1.363 & $.108\;[.000,.215]$\\
Inverse endpoint degrees & 1.345 & $.125\;[.016,.236]$\\
Single fitted cycle & .658 & $.812\;[.686,.934]$\\
Spectral order & .215 & $1.255\;[1.148,1.359]$\\
Random & .186 & $1.285\;[1.175,1.392]$\\
Smooth ring & .056 & $1.415\;[1.316,1.512]$\\
\bottomrule
\end{tabular}
\end{center}
For each of 10,000 bootstrap draws, we resampled masks within line, retaining the pairing across methods. The intervals condition on these ten physical lines. The single-cycle posterior beat the single fitted cycle in all nine cities. Its advantage over the multiple-cycle posterior remains uncertain. Median elapsed time per fit was .168 seconds with connectedness enforced and .077 seconds with multiple cycles allowed. The two independent connected ladders shared an average of 5.86 of their ten nominees. These results concern finite-budget prediction under known omission probability.

\subsection{Transitivity and Path Length at the Fitted Designs}
\label{app:unified-topology}

A model with local edges and long-range connections need not produce excess clustering at every parameter value. We checked this property on new draws from the four mechanisms. For each of 18 designs we generated 64 graphs. For every graph with $n$ vertices and $m$ realized edges, we drew one independent graph uniformly over all simple graphs with the same $n,m$. We computed transitivity as the fraction of closed wedges and averaged shortest-path lengths over reachable distinct vertex pairs. The largest-component fraction and probability of connectivity are recorded with these statistics. The benchmark includes disconnected graphs.

\begin{table}[htbp]
\centering
\caption{Topology of eight illustrative design cells. Each cell has 64 pairs. $T_0$ and $L_0$ are the mean transitivity and path length in the matched uniform graphs. LCC is the mean fraction of vertices in the largest component of the generated graph.}
\label{tab:unified-topology}
\begin{tabular}{lrrrrrr}
\toprule
Mechanism and setting & $n$ & $T$ & $T_0$ & $L$ & $L_0$ & LCC\\
\midrule
WS, $k=8$, $p=.47$ &201&.114&.040&2.85&2.77&1.000\\
WS, $k=8$, $p=.88$ &201&.035&.039&2.76&2.77&1.000\\
Addition, $h=2$, mean degree five &32&.343&.161&2.50&2.25&1.000\\
Addition, $h=2$, density .55 &32&.547&.550&1.45&1.45&1.000\\
Soft, mean degree four, $(\eta,f)=(.4,.6)$ &128&.031&.032&3.58&3.58&.982\\
Soft, density .20, $(\eta,f)=(3,0)$ &128&.260&.199&1.82&1.80&1.000\\
Step, $h=2$, $u=.85$, $v=2/43$ &48&.207&.110&2.55&2.44&1.000\\
Step, $h=5$, $u=.85$, $v=.10$ &48&.380&.258&1.81&1.77&1.000\\
\bottomrule
\end{tabular}
\end{table}

At 128 vertices, the soft kernel with mean degree four, slow decay and floor fraction .6 gave similar transitivity and path length to its matched controls. Only five of its 64 graphs were connected. By comparison, the step kernel with $h=2$, $u=.85$ and $v=2/123$ gave transitivity .164 against .042, with mean path length 3.25 against 3.04. All 64 step graphs were connected. These finite-size comparisons measure clustering and distance under the inference settings. They do not determine their rates of change with network size.

\subsection{Evidence From Archived Rewiring Settings}
\citet{you2020} recorded seeds and rates for a neural-architecture generator with a source-major rewiring sweep conditioned on connectivity. We reconstructed all 240 graphs in the two lowest edge-count groups at 16 vertices. Mean local clustering and mean path length matched the archived summaries to $10^{-10}$. No original adjacency checksum was available. Each group contained 30 seeds at each of four rates, with seeds shared across rates.

Under the addition model with the simulation priors, no graph admitted a width-two backbone. A width-one ring was compatible with 115/120 graphs at 32 edges and 120/120 at 40 edges. Within those two groups the exact shortcut-rate posteriors were $\mathrm{Beta}(17,89)$ and $\mathrm{Beta}(25,81)$, with means .1604 and .2358. Each group included recorded rewiring rates near .25, .75, .85, and .90. A compatible starting ring permits an addition history, but its fitted rate depends only on the excess edge count once the width is known.

In a separate masked audit, fixed and adaptive two-summary rules issued the same 158 correct decisions on 720 eligible records, compared with 120 for triangles alone. The fixed rule cost .170 fewer CPU-seconds than the adaptive rule across the panel (Appendix~\ref{app:costextra}).

\subsection{External Audit Design}
\paragraph{Pricing a prospective verification.}
For a paired audit let $D$ be the number of additional answers issued by a candidate over a baseline, $F$ the change in the number of incorrect answers, $w$ the charge per error, $a$ the charge per abstention, and $K$ the candidate's additional compute or processing cost in the same units. If correct answers have zero loss, the candidate saves $aD-wF-K$. Compared with triangles, the primary archived rule had $(D,F)=(38,0)$ and took an additional .181 CPU-seconds across the panel, including calibration. If one CPU-second costs $c$, the archive breaks even at $38a=.181c$. Compared with the fixed two-summary rule, $(D,F)=(0,0)$ and the additional time was .170 CPU-seconds. These are measured times on one host. With the two additional calibration banks, the adaptive rule gave 29 and 36 more answers than triangles, and 29 and zero more than the fixed two-summary rule. There were no recorded errors for these three rules in either bank. The extra 38 decisions used 26 source seeds. Under independent draws of whole seed blocks, zero blocks with any extra error gives a one-sided 95\% upper bound $1-.05^{1/26}=.109$ for the chance of any such error in a new block that receives an extra decision. The bound concerns blocks, each of which can yield multiple decisions.
For a prospective test, the operator specifies the meaningful competing settings and charges in advance, retains the assignment key for fresh graph realizations, and releases only randomly relabeled final graphs for fitting. Both rules and their predictions are frozen before unmasking. Report paired savings per eligible graph, resampling independent generation blocks, and enumerate incompatibilities separately. An interval for operator-priced savings wholly above zero would support an operational advantage for that specified setting and comparator.

\end{document}